\documentclass{article}
\usepackage{lmodern}
\usepackage{microtype,graphicx,booktabs,array}
\usepackage[hyperfootnotes=false]{hyperref}
\usepackage[preprint]{icml2027}
\usepackage{mathtools,amssymb,amsthm}
\newtheorem{theorem}{Theorem}
\newtheorem{lemma}{Lemma}
\newtheorem{proposition}[theorem]{Proposition}
\newcommand{\EE}{\mathbb E}
\newcommand{\PP}{\mathbb P}
\newcommand{\one}{\mathbf 1}

\makeatletter
\AddToHook{env/tabular/begin}{\let\input\@@input}
\makeatother
\icmltitlerunning{How Wrong Can the Standard Error of Cross-Validation Be?}
\renewcommand{\today}{December 25, 2026}
\hypersetup{pdfauthor={Honghui Du, Zhiguang Liu, Xin Li, Binyao Guo},pdfsubject={}}
\begin{document}
\twocolumn[
\icmltitle{How Wrong Can the Standard Error of Cross-Validation Be?\texorpdfstring{\\}{ }Sharp Bounds for Fitting, Choosing, and Testing on the Same Labels}
\begin{icmlauthorlist}
\icmlauthor{Honghui Du}{umn}
\icmlauthor{Zhiguang Liu}{ind}
\icmlauthor{Xin Li}{ind}
\icmlauthor{Binyao Guo}{umn}
\end{icmlauthorlist}
\icmlaffiliation{umn}{University of Minnesota, Minneapolis, MN, USA}
\icmlaffiliation{ind}{Independent Researcher}
\icmlcorrespondingauthor{Honghui Du}{du000211@umn.edu}
\icmlkeywords{cross-validation, standard errors, model selection, model updates, distribution-free bounds}
\vskip 0.2in
]
\printAffiliationsAndNotice{}
\hypersetup{pdftitle={How Wrong Can the Standard Error of Cross-Validation Be? Sharp Bounds for Fitting, Choosing, and Testing on the Same Labels}}

\begin{abstract}
The same few labels are often used to fit an update of a deployed model, to choose among its versions, and to show that the result is better than the old model. \(K\)-fold cross-validation (CV) allows this, but the errors of its folds are correlated, which the naive standard error ignores. How far can CV be from the true performance of the models it tests? We determine the largest possible ratio of its root mean squared error to the naive standard error, over all distributions and all learning algorithms that do not know the folds, including any choices they make, for every number and size of folds and every number of repetitions. Used as a factor, it insures an error bar against the worst learner, cheaply for few folds and many repetitions: it is \(1.18\) for three large folds and ten repetitions. The popular corrected \(t\)-test has no such guarantee: its standard error can be zero where the naive one is right, and with ten folds it fails after choosing the best of 300 trained models. But an error bar is not a test. For three or more large folds, the interval with this factor exceeds its level for some learners at every level, and every factor below \(\sqrt K\) fails at small enough levels, however often CV is repeated, because a version that is lucky on the whole sample wins in every fold. This failure is the price of ignoring the order of the labels. If each fold tests a model fitted to earlier folds, the usual quantile suffices for every learner in the limit, and we give a test whose level holds in finite samples. If updates are deployed only when this test, with five folds, confirms their gain, the average gain over 187 settings is a fifth larger than with one test on half of the labels, for about three times as many fits.
\end{abstract}

\section{Introduction}
\begin{figure}[t]
\centering
\includegraphics[width=\columnwidth]{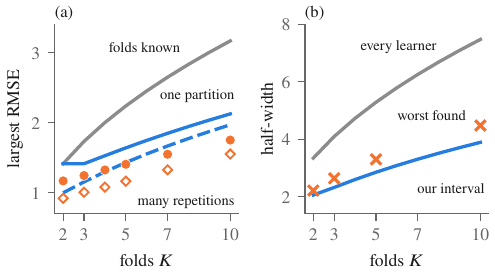}
\caption{Error bars and tests need different widths (in naive standard errors). (a) Largest possible root mean squared error (RMSE) of \(K\)-fold CV if the learner does not know the folds (blue, solid for one partition and dashed for many repetitions), and if it does (gray, one partition). Points: simulated best of up to 3,000 options without real gains, for one partition (dots) and many repetitions (diamonds). (b) Half-width of an interval at the one-sided level \(2.5\%\), for ten repetitions and large folds. Blue: our interval, \(1.96\) times the largest RMSE. Crosses: what the worst learners found by a search need (Table~\ref{tab:worst}). Gray: enough for every learner (Theorem~\ref{th:tail}(i)).}\label{fig:factor}
\end{figure}
Deployed models are often corrected with few labels. These labels fit a probe or an adapter, fine-tune the model, or select a new prompt, and they should also show whether the new model is better than the old one. A test on held-out labels can do this, but takes scarce labels away from the fit. \(K\)-fold cross-validation (CV) uses all labels for both purposes, because it tests each model on the fold left out of its fit. If the labels also choose a prompt, a penalty, or a threshold, each fold repeats this choice without its own labels.

How precisely does CV estimate the true performance of these models? The naive answer is the standard error of the \(n\) scores, as if they were independent. However, every label helps to test one model and to fit all others, so the errors of different folds are correlated. No unbiased estimate of the variance of CV exists \citep{bg}. The naive standard error is right in the limit for stable algorithms \citep{bayle,az}, but much too small for others \citep{nachum,majority}. For the best of 60 prompts, or a language model fine-tuned on 160 labels, stability cannot be verified. We therefore ask how wrong the naive standard error can be for an arbitrary algorithm. The answer differs for an \emph{error bar}, which bounds the mean squared error, and for a \emph{test}, which bounds the probability of a false claim (Figure~\ref{fig:factor}).

As an example, let 160 labels choose the best of 60 prompts with which a language model classifies questions (TREC in Section~\ref{sec:howwrong}, means over 1,000 samples of labels). In ten-fold CV the best prompt looks better than the deployed one by 6.4 percentage points (pp), but the real gain of this choice is 2.6~pp. CV with the choice inside each fold is right on average, but its root mean squared error (RMSE) of 4.5~pp is 1.3 times the naive standard error of 3.5~pp. With three folds and ten repetitions the RMSE is only 3.3~pp, and the naive standard error, again 3.5~pp, is large enough. The price is a real gain of only 2.1~pp, as fewer labels choose.

\paragraph{Contributions.}
\begin{itemize}
\item \emph{The sharp factor.} For every distribution and every learner that does not know the folds, the mean squared error of \(K\)-fold CV is at most a constant times its naive estimate. The order of this constant was known for symmetric algorithms \citep{nachum}. We find the smallest such constant for any number and size of folds and any number of repetitions (Theorem~\ref{th:factor}). It is lowest for few folds with many repetitions.
\item \emph{What fails.} The corrected \(t\)-test of \citet{nadeau}, the standard remedy, can exceed its level for every number of folds and repetitions. Its standard error can even be zero where the naive one is right, because all folds can have the same mean score although it is wrong (Proposition~\ref{prop:ttest}). Nor is the worst case exotic: for the best of many similar options, the squared error is of order \(K\) times its naive estimate (Proposition~\ref{prop:best}).
\item \emph{Error bars are not tests.} For large folds and scores that vary, an interval of order \(\sqrt K\) naive standard errors covers for every learner. The sharp factor is too small for this at every level (except for one partition into two folds), because a learner can react to its own luck. At small levels every factor below \(\sqrt K\) fails, even with many repetitions (Theorem~\ref{th:tail}). If each fold tests a model made from earlier ones, the usual quantile suffices, and there is an exact test (Algorithm~\ref{alg:test}).
\item \emph{Experiments.} We study eight standard classifiers, the choice among 300 trained models, and 187 settings in which a deployed model is updated, from probes and prompts to fine-tuned language models. The corrected \(t\)-test fails for some standard classifiers and for the best of the 300 models. An exact test with ordered folds realizes larger gains than one on half of the labels, and almost as large ones as \(10\times3\) CV with our factor.
\end{itemize}

\section{Setup}\label{sec:setup}
Let \(Z_1,\dots,Z_n\) be independent labeled examples from a distribution \(P\). A random partition divides them into \(K\) folds \(I_1,\dots,I_K\) of \(m=n/K\) examples each. A \emph{learner} is everything that turns labeled examples into a model: fitting, tuning, and any choice. It may use random numbers. Let \(M_q\) be its model from the examples outside fold \(q\).

A model \(M\) gets a \emph{score} \(g(M,z)\) on an example \(z\). This can be a loss or, if CV compares two learning algorithms, the difference between the losses of two models. Our main application is an \emph{update} of a deployed model, where the score is \(1\) if the new model corrects an error of the old one, \(-1\) if it creates an error, and \(0\) otherwise. The mean score is then the gain in accuracy. For \(i\in I_q\) let \(g_i=g(M_q,Z_i)\). CV reports \(\widehat G\) as an estimate of \(G\), where
\begin{equation}\label{eq:cv}
 \widehat G=\frac1n\sum_{i=1}^ng_i,\qquad G=\frac1K\sum_{q=1}^K\EE\big[g(M_q,Z)\mid M_q\big].
\end{equation}
The target \(G\) is the mean score of the \(K\) fitted models on new examples, and also the score of the \emph{cross-fitted} model, which answers every new input with one of them at random. One often fits a \emph{final} model to all labels afterwards, which has seen more examples and is usually better (Section~\ref{sec:exp}). The expected score \(\EE G\) of the learner is a different target. If the labels can make all \(K\) models good or all bad, \(G\) differs from it by a constant, which no error bar of order \(n^{-1/2}\) covers. Without assumptions, one sample cannot test a learner \citep{luo}.

The naive squared standard error treats the scores as independent. For numbers \(x_1,\dots,x_n\) with mean \(\bar x_q\) in fold \(q\), let
\begin{equation}\label{eq:usual}
 \widehat V(x)=\frac1{n^2}\sum_{q=1}^K\frac m{m-1}\sum_{i\in I_q}(x_i-\bar x_q)^2 .
\end{equation}
We write \(\widehat V=\widehat V(g)\) for the scores and call \(\widehat V^{1/2}\) the \emph{naive standard error}; in ratios we use \((\EE\widehat V)^{1/2}\). If the errors of different folds were uncorrelated, \(\EE\widehat V\) would be exactly the mean squared error \(\EE(\widehat G-G)^2\).

If more fits are affordable, one can \emph{repeat} CV with \(R\) independent random partitions and average \(\widehat G\), \(G\), and \(\widehat V\) over the repetitions. The cross-fitted model, whose score CV estimates, then answers every new input with a random one of all \(KR\) fitted models. We write \(R\times K\) for this design, so that \(10\times3\) means ten repetitions of three-fold CV. The naive standard error does not shrink with \(R\), because there are still only \(n\) labels.

\paragraph{Choosing.}
Many updates come in versions that differ in the penalty, the prompt, or the model. Moreover, an update that is fitted to few labels changes many predictions at once, and only some of these changes help. Every change has a \emph{margin}, for example the difference between the model outputs for the new and the old class, and we may keep only the changes whose margin exceeds a threshold. The simplest way to choose is to take the version, or the threshold, with the best CV estimate. This estimate is then too high on average, because it was selected. \emph{Nested} CV avoids this by making the choice a part of the learner: \(M_q\) is chosen by CV within the examples outside fold \(q\).

\paragraph{Fold-blind learners.}
We call a learner \emph{fold-blind} if it sees only the examples from which it makes the model, and not how they are divided into folds. This holds for \(K\)-fold CV of every training algorithm. It also holds for nested CV if the inner folds are drawn anew, or come from a second partition that is independent of the first. It fails if the other \(K-1\) outer folds are reused as the inner folds, a common shortcut that saves fits.

\section{How Wrong Can the Standard Error Be?}\label{sec:factor}
How large can the squared error \(\EE(\widehat G-G)^2\) be, relative to its naive estimate \(\EE\widehat V\)? The worst learners react to groups of \(s\) examples: they make the same error in every fold that contains exactly one of these examples. Let \(N_s\) be the number of such folds in a random partition, for any \(s\) of the \(n\) examples. Then the squared error grows with \(N_s^2\), but its naive estimate only with \(N_s\). For \(R\) partitions, let
\begin{equation}\label{eq:c}
 c_{K,m}(R)=\max_{1\le s\le n-m+1}\Big\{\frac1R\,\frac{\EE N_s^2}{\EE N_s}+\Big(1-\frac1R\Big)\EE N_s\Big\}.
\end{equation}
Both means have closed forms; see \eqref{eq:alone} and \eqref{eq:wb}.
\begin{theorem}[Sharp factor]\label{th:factor}
Let the scores have finite second moments, and let \(K,m\ge2\) and \(R\ge1\).

(i) For every distribution and every fold-blind learner,
\[
 \EE(\widehat G-G)^2\ \le\ c_{K,m}(R)\,\EE\widehat V .
\]
(ii) If the learner also knows the folds of its partition, the same holds with \(\frac KR+(1-\frac1R)\max_s\EE N_s\) in place of \(c_{K,m}(R)\).

(iii) No smaller constant is possible, in (i) for any \(K\), \(m\), and \(R\), and in (ii) for \(R=1\) and as \(R\to\infty\), even for the error rate of a classifier. As \(m\to\infty\), the constant in (i) tends to \(c_K(R)=\frac1Rc_K+(1-\frac1R)\,c_K^\infty\), where \(0^0=1\) and
\[
 c_K=1+(K-1)\big(1-\tfrac1{K-1}\big)^{K-2},\quad c_K^\infty=K\big(1-\tfrac1K\big)^{K-1}.
\]
\end{theorem}
Nothing is assumed about the learner: it may overfit, jump between solutions, or pick the best of any number of models. We call \(\sqrt{c_{K,m}(R)}\) the \emph{factor}, because it multiplies the naive standard error. Table~\ref{tab:factor} lists it for large folds. For small ones it is slightly larger: for \(10\times3\) CV it is \(1.24\) with \(m=5\) and \(1.20\) with \(m=20\) instead of \(1.18\).

\begin{table}[t]
\centering
\caption{Top: largest possible root mean squared error of \(K\)-fold CV in naive standard errors (Theorem~\ref{th:factor}, \(m\to\infty\)). Bottom: lower bounds on how often (\%) the corrected \(t\)-test at the nominal level \(2.5\%\) can find the first of two equally accurate classifiers better (Appendix~\ref{app:ttest}).}\label{tab:factor}
\small\setlength{\tabcolsep}{3.7pt}
\begin{tabular}{@{}lrrrrrr@{}}
\toprule
Folds \(K\)&2&3&4&5&10&20\\
\midrule
One partition, \(\sqrt{c_K}\)&1.41&1.41&1.53&1.64&2.12&2.86\\
Ten repetitions, \(\sqrt{c_K(10)}\)&1.05&1.18&1.32&1.45&1.98&2.76\\
Many repetitions, \(\sqrt{c_K^\infty}\)&1.00&1.15&1.30&1.43&1.97&2.75\\
One, folds known, \(\sqrt K\)&1.41&1.73&2.00&2.24&3.16&4.47\\
\midrule
Level (\%), one partition&50&3.8&4.9&6.3&12.9&20.9\\
Level (\%), ten repetitions&3.9&5.8&8.6&11.2&19.6&27.3\\
\bottomrule
\end{tabular}
\end{table}

\paragraph{Where the constant comes from.}
We sketch the proof of Appendix~\ref{app:factor}. For an example \(i\) in fold \(q\), let \(e_i=g_i-\EE[g(M_q,Z)\mid M_q]\) be the error of its score, so that \(\widehat G-G=\frac1n\sum_ie_i\). Errors in the same fold are uncorrelated. Now let \(j\) lie in another fold \(r\), and let \(e_{ij}\) be the part of \(e_i\) that depends on \(Z_j\), that is, \(e_i\) minus its mean over \(Z_j\). Since \(e_i\) has mean zero over \(Z_i\), whatever the other examples are, only the parts of each error that depend on the other example can be correlated:
\begin{equation}\label{eq:pair}
 \EE e_ie_j=\EE e_{ij}e_{ji}=\EE a_{ij}a_{ji}\le\tfrac12\EE a_{ij}^2+\tfrac12\EE a_{ji}^2 .
\end{equation}
Here \(a_{ij}\) is the mean of \(e_{ij}\) over all other examples of the folds \(q\) and \(r\). It may replace \(e_{ij}\), because \(e_{ij}\) does not see the others in fold \(q\), and \(e_{ji}\) does not see those in fold \(r\).

Next, expand \(e_i\) into interactions, the parts that depend jointly on \(Z_i\) and on a set of fitting examples. Averaging over the rest of fold \(r\) removes every interaction that contains a second example of this fold. So \(a_{ij}\) keeps only the interactions in which \(j\) is the only example from fold \(r\), and in \(\EE(\sum_ie_i)^2\) an interaction of \(s\) examples counts once for each fold that contains exactly one of them. The fold of \(i\) is one of these. Given this, their mean number is \(\EE N_s^2/\EE N_s\), the constant for one partition. For the covariance of two repetitions, a similar argument gives \(\EE N_s\). The bound is attained if the errors in all these folds have the same sign. One such learner is a classifier that predicts from the product of the labels of \(s-1\) similar examples, with \(s\) close to \(K\).

\emph{For \(K\le3\) the worst case is ordinary.} A linear score without signal, such as \(y\langle w,x\rangle\) for \(w=\sum_ly_lx_l\) and labels \(y=\pm1\) that do not depend on \(x\), has only interactions of two examples, and attains \(c_K(R)\) for large folds. With more folds, such scores still need no factor above \(\sqrt2\).

\paragraph{Repetitions help for every learner.}
A test on a single fold has the mean squared error \(K\,\EE\widehat V\), averaged over the folds, and \citet{blum} showed that CV is never worse than this. For large folds and many repetitions, CV divides this error by at least \(K/c_K^\infty=(1-\frac1K)^{-(K-1)}\) for every learner. \emph{This number grows from \(2\) for two folds to \(e\) for many.} A few repetitions suffice for most of it. For three folds, the factor falls from \(1.41\) to \(1.21\) with five repetitions and to \(1.18\) with ten.

Few folds have the smallest factor, whereas many folds leave more labels for the fit. For two folds and many repetitions it is \(\sqrt{n/(n-1)}\), so for every learner the naive standard error is essentially right or too large. The popular \(5\times2\) design \citep{dietterich} has \(\sqrt{c_2(5)}=1.10\). A good compromise is \(10\times3\). Its models are fitted to two thirds of the labels, and for large folds and every fold-blind learner, CV is at least as precise as a test of the cross-fitted model on \(n/c_3(10)=0.71\,n\) new labels. The variance must be computed within each repetition: if the scores of each example are averaged first, the factor grows with \(n\) (Appendix~\ref{app:factor}).

\paragraph{The corrected \(t\)-test can fail for every design.}
The standard remedy for overlapping training sets is the corrected \(t\)-test of \citet{nadeau}. For repeated CV \citep{bouckaert} it uses the sample variance \(S^2\) of the mean scores of all \(KR\) folds, and the squared standard error
\begin{equation}\label{eq:ttest}
 \widehat V_t=\Big(\frac1{KR}+\frac1{K-1}\Big)S^2 .
\end{equation}
This is right on average if the errors of two folds have the mean correlation \(1/K\). For a mean correlation \(\rho\), the second term would have to be \(\rho/(1-\rho)\).
\begin{proposition}[Corrected \(t\)-test]\label{prop:ttest}
(i) For all \(K,m\ge2\) and \(R\ge1\) there are a distribution and a fold-blind classifier with \(\EE(\widehat G-G)^2>\EE\widehat V_t\) for the error rate. There are also two fold-blind classifiers that are always equally accurate, for which the one-sided test at any level \(\alpha<\frac12\) finds the first one better with a limiting probability above \(\alpha\) as \(m\to\infty\).

(ii) For all \(K,m\ge2\) and \(R\ge1\) there are a distribution and a fold-blind learner with bounded scores for which \(\widehat V_t\) is always zero, although \(\EE(\widehat G-G)^2=\EE\widehat V>0\). For the error rate of classifiers, \(\EE\widehat V_t/\EE(\widehat G-G)^2\) can tend to zero as \(m\to\infty\), and then \(\widehat G-t\,\widehat V_t^{1/2}\) lies above \(G\) with the limiting probability \(\frac12\) for every \(t>0\).
\end{proposition}
So no number of folds and repetitions makes this test safe. For the widely used \(10\times10\) design, the mean correlation can be \(0.39\) instead of the assumed \(0.1\), and a test at the level \(2.5\%\) then finds a gain in \(19.6\%\) of the samples although there is none (Table~\ref{tab:factor}). For \(10\times3\), the linear score above suffices: the test finds a gain in about \(6\%\) of the samples.

An interval for a gain can even have zero width. For a bounded function \(f\ne0\) with \(\EE f(Z)=0\), let the model \(M_q\) have the scores \(f(z)+\frac1m\sum_{l\notin I_q}f(Z_l)\), so that it is better if its fitting examples scored well. Then every fold of every repetition has the same mean score \(\frac1m\sum_{l=1}^nf(Z_l)\), and \(S^2=0\). But the errors \(f(Z_i)\) are independent, and the naive standard error is right. No correction of \(S^2\) helps. \emph{The variance must come from within the folds, not from between them.}

\paragraph{Choosing causes an error of the worst order.}
Which learners come close to the worst case in practice? If fits are stable, the naive standard error is right in the limit \citep{bayle,az}. Choosing is different, because a small change of the labels can change the choice, and with it many scores.
\begin{proposition}[Best of given options]\label{prop:best}
Let \(J\) options, such as prompts, with scores in \([-1,1]\) be given. Let \(M_q\) be the option with the largest sum of scores on the examples outside fold \(q\), or the old model with score zero if no sum is positive. Let \(K\) and \(J\) be fixed, let \(m\to\infty\), and let \(n\,\EE\widehat V\) stay above a positive number. The distribution and the options may change with \(m\). Then for one partition
\[
 \EE(\widehat G-G)^2=\big(1+(K-1)\kappa_m+o(1)\big)\,\EE\widehat V
\]
with \(0\le\kappa_m\le(c_K-1)/(K-1)\). For one option with mean score zero, \(\kappa_m=1/(\pi\sqrt{2K-3})\). There is a constant \(\delta>0\) such that for every \(K\) one can find a set of at most \(e^{K/2}\) options for which the limit of \(\EE(\widehat G-G)^2/\EE\widehat V\) is at least \(\delta K\), for any number of repetitions.
\end{proposition}
If the labels only decide whether to use one given option without a real gain, the squared error is of order \(\sqrt K\) times its naive estimate, as \citet{majority} found for majority votes. With many options that are about equally good, it is of order \(K\) times this estimate, the largest possible order, even with many repetitions. In simulations of such options, the RMSE reaches about four fifths of its largest possible value for five and ten folds (Figure~\ref{fig:factor}a).

\paragraph{Extensions.}
If \(K\) does not divide \(n\), the constant for the actual sizes of the folds is, by computation, at most \(c_{K,\lfloor n/K\rfloor}(R)\) for all \(K\le20\) with \(n<12K\), and in our experiments (Appendix~\ref{app:factor}). A similar bound holds for nested CV that reuses the outer folds as inner folds, if the options are given or the fits are smooth (Appendix~\ref{app:shared}). For \emph{stratified} folds, Theorem~\ref{th:factor}(i) holds and is sharp with the smallest class size per fold in place of \(m\), if \(G\) is defined with the class frequencies of the sample. With those of the population no constant suffices, because a learner can react to unusual class counts (Appendix~\ref{app:strata}). With more fits, one can estimate the error from the labels instead of bounding it (Proposition~\ref{prop:folds}).

\section{Error Bars Are Not Tests}\label{sec:estimate}
What does Theorem~\ref{th:factor} imply for intervals? We report
\begin{equation}\label{eq:ci}
 \widehat G\ \pm\ z\big(c_{K,m}(R)\,\widehat V+z^2/n^2\big)^{1/2},\qquad z=1.96.
\end{equation}
We say that an interval is \emph{too high} if the true value lies below it, which should happen in at most \(2.5\%\) of the samples, and that it \emph{misses} the true value if this lies outside, nominally in \(5\%\). The term \(z^2/n^2\) protects against samples with few nonzero scores; in our experiments, the other intervals, such as the \emph{naive} one, which omits \(c_{K,m}(R)\), have it too.

If the error is asymptotically normal and \(\widehat V/\EE\widehat V\to1\), a bound on the mean squared error implies that the coverage is at least nominal in the limit. Selection can violate both conditions. So what holds for every learner?
\begin{theorem}[Coverage]\label{th:tail}
Fix \(K\) and \(R\), and let \(m\to\infty\). Let the scores be bounded, and with probability tending to one let their variance given each model be zero or at least \(v_m\), where \(mv_m\to\infty\). Let \(z_\alpha\) be the upper \(\alpha\)-quantile of the standard normal distribution with density \(\varphi\).

(i) For every learner, whether it knows the folds or not, and every \(\alpha\le\frac12\),
\[
 \PP\Big(\widehat G-G>\sqrt{1+z_\alpha\varphi(z_\alpha)/\alpha}\;\sqrt{K\widehat V}\Big)\le\alpha+o(1).
\]
(ii) For \(b>0\) let \(L_b(\alpha)\) be the largest limit of \(\PP\big({\widehat G-G}>z_\alpha\sqrt{b\widehat V}\big)\) over all such sequences of distributions and \emph{fold-blind} learners. For the factor of Theorem~\ref{th:factor}, that is, \(b=c_K(R)\), we have \(L_b(\alpha)>\alpha\) for every \(\alpha\le\frac12\), unless \(K=2\) and \(R=1\). For every fixed \(b\),
\[
 L_b(\alpha)=\alpha^{\,b/K+o(1)}\quad\text{as }\alpha\to0,
\]
which is attained by taking the best of \(\alpha^{-b(1-1/K)+o(1)}\) given options, for every \(R\).

(iii) Let the folds be \emph{ordered}: for \(q\ge2\), fold \(q\) tests a model with mean score \(G_q\) that is made from the folds before \(q\) only. Let \(T_q=(\hat g_q-G_q)/\hat s_q\), where \(\hat g_q\) is the mean of its scores in fold \(q\) and \(\hat s_q\) the standard error of this mean, or an independent standard normal number if \(\hat s_q=0\). Then \(\PP\big(\sum_{q=2}^KT_q>z_\alpha\sqrt{K-1}\big)\to\alpha\) for every learner and \(\alpha\).
\end{theorem}

By (i) and symmetry, \(\widehat G\pm2.363\sqrt{K\widehat V}\) has at least \(95\%\) coverage in the limit for every learner. \emph{By (ii) the mean squared error and the coverage need different factors}, for all \(\alpha\le\frac12\) and all designs but \(1\times2\) CV. Repetitions lower the first (Section~\ref{sec:factor}), but at small levels not the order \(\sqrt K\) of the second.

Two effects make the factor too small. \emph{A learner can react to its luck}, like a gambler who lowers the stakes when ahead. Let it make its scores smaller if its own labels look lucky, and larger otherwise. Then \(\widehat V\) is small when the error is large. For the linear score of Section~\ref{sec:factor} and \(10\times3\) CV, this makes \eqref{eq:ci} too high in \(3.8\%\) of samples. The opposite, to act only if the labels speak for it, gives about \(1\%\).

\emph{And among many options, one is lucky on the whole sample.} It looks good in every part of the sample, wins in every fold and every repetition, and CV reports its luck. Nothing in the folds reveals this, because all \(KR\) choices agree. The proof of (i) therefore allows any dependence between the errors of the folds \citep{embrechts,vovkp}.

\paragraph{The usual level.}
At the level \(\alpha=2.5\%\), \eqref{eq:ci} is about wide enough for the best of given options (too high in at most \(2.3\%\) of the samples for \(10\times3\) CV, Table~\ref{tab:pick}), but not for every learner (Figure~\ref{fig:factor}b). The worst ones found by a search, with neural networks that turn the evidence in the other folds into a model (Appendix~\ref{app:pick}), make \eqref{eq:ci} too high in up to \(5.6\%\) of the samples for \(10\times3\) CV. They need a half-width of up to \(2.64\) naive standard errors instead of \(2.32\) (Table~\ref{tab:worst}), whereas the \(4.1\) of part (i) suffice for every learner. The exponent in (ii) shows up only at much smaller levels (Appendix~\ref{app:tail}). So \eqref{eq:ci} is an error bar, not a test.

\begin{algorithm}[t]
\caption{Exact test of a gain with ordered folds}\label{alg:test}
\begin{algorithmic}
\STATE {\bfseries Input:} labeled examples in \(K\ge3\) random folds; a learner, including all its choices; a score \(g\in[-1,1]\); a level \(\alpha\); \(r\) orders of the folds, such as all rotations of one
\FOR{each order \(o\), in a random sequence}
\STATE \(E_o\leftarrow1\)
\FOR{each fold \(I\) from the third on, in this order}
\STATE let the learner make \(M\) from the folds before \(I\); skip \(I\) if CV on these folds shows no gain; \(\Lambda_M\leftarrow0\)
\FOR{\(i\in I\)}
\STATE \(p\leftarrow\alpha E_o/r\); \(\lambda\leftarrow\min\{0.9,\varphi(z_p)/(p\sqrt v)\}\) if \(p<1\), else \(0\), with \(v\) as in App.~\ref{app:procedures}
\STATE \(E_o\leftarrow E_o\,(1+\lambda\,g(M,Z_i))\); \(\Lambda_M\leftarrow\Lambda_M+\lambda\)
\ENDFOR
\ENDFOR
\STATE {\bfseries If} the mean of \(E_o\) over the orders so far is at least \(1/\alpha\), {\bfseries return} ``gain confirmed'' for the mixture that uses each \(M\) with probability proportional to \(E_o\Lambda_M\)
\ENDFOR
\STATE {\bfseries Return} ``not confirmed''
\end{algorithmic}
\end{algorithm}
\begin{figure*}[t]
\centering
\includegraphics[width=\textwidth]{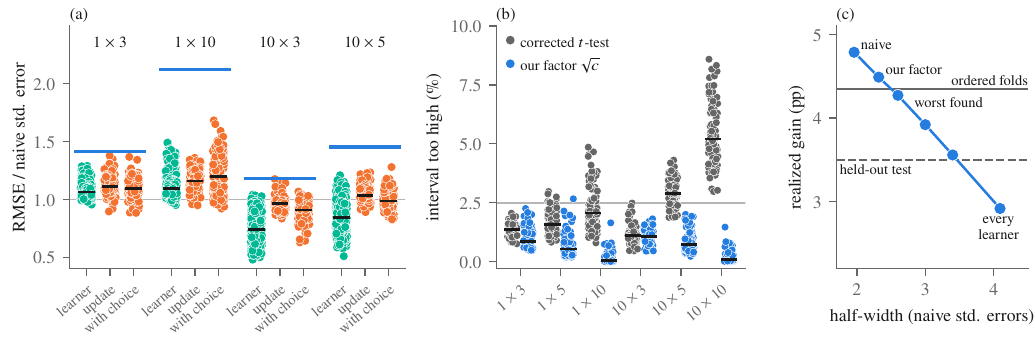}
\caption{(a) RMSE of CV in naive standard errors, for standard learners (green) and for updates of deployed models that keep all changes (``update'') or choose among them (``with choice'', both orange). Each point is one setting (with an RMSE above 0.3~pp, Appendix~\ref{app:complete}); black bars are medians, and blue lines the largest possible values. LoRA has three repetitions instead of ten. (b) Best of 300 trained models: how often the interval for the accuracy or gain of the chosen model is above the truth, for all 84 settings. The gray line is the nominal value of \(2.5\%\). (c) What a wider interval costs: realized gain (column ``six'' of Table~\ref{tab:confirm}) of nested \(10\times3\) CV against the half-width of the interval. ``Worst found'' is \(2.6\) naive standard errors, and the unnamed points are \(3\) and \(3.4\). Lines: exact tests, with ten ordered folds.}\label{fig:main}
\end{figure*}
\paragraph{The price of ignoring the order.}
If the folds are ordered, as in progressive validation \citep{blum}, the error of each fold has mean zero given the earlier folds, whatever the learner did. By (iii), the usual quantile suffices at every level, as in the tests of \citet{luedtke}. For equal variances, the interval is only \(\sqrt{K/(K-1)}\) times as wide as the naive one. So \(\sqrt K\) is not the price of using labels for both a fit and a test, but of ignoring their order. In return, (iii) is about the mean of the \(G_q\) with the weights \(1/\hat s_q\), and all models but the last see fewer labels than in CV.

The order also allows an \emph{exact} test, whose level holds for every learner and sample size (Algorithm~\ref{alg:test}). It multiplies the evidence \(E\) by \(1+\lambda g_i\) for one score \(g_i\ge-1\) after the other, with a rate \(\lambda\in[0,1)\) that depends only on earlier examples \citep{zhang,wsr}. We choose \(\lambda\) such that \(E\) becomes large if a \(z\)-test would reject at the end \citep{starbets}. This is repeated for several orders of the folds in a random sequence, until the mean evidence reaches \(1/\alpha\) \citep{universal,vovk,emi}. Then a mixture of the tested models has a positive gain, with confidence \(1-\alpha\) (Theorem~\ref{th:ordered} in Appendix~\ref{app:ordered}).

\section{Experiments}\label{sec:exp}
We ask how wrong the naive standard error is for real learners, whether choosing the best of many models is the dangerous case, and whether the same labels can both make an update and confirm its gain. Details are in Appendix~\ref{app:exp}.
\begin{table*}[t]
\centering
\caption{Realized gain (pp): the mean real gain of the model in use. ``Fits'' counts the models per sample of labels; the \(1\times10\) rows reuse the outer folds as inner folds. ``Six'' is the mean over the kinds of updates shown here except LoRA, and ``all'' over all 187 settings. ``Guarantee'' is what holds for every fold-blind learner: an exact test, coverage in the limit of large folds (Theorem~\ref{th:tail}(i)), or a bound on the mean squared error (MSE, Theorem~\ref{th:factor}). ``Too high'': how often the interval (for ordered folds, the lower limit of Theorem~\ref{th:ordered}) lies above the real gain in the worst setting, nominally 2.5\%, and in how many settings significantly too often (level 1\%). ``Not nested'' uses the estimate that made the choice. LoRA has five folds instead of ten, and three repetitions (Appendix~\ref{app:setup}). \(\sqrt c\): our factor. Table~\ref{tab:confirm-all} has more methods.}\label{tab:confirm}
\small\setlength{\tabcolsep}{2.7pt}
\begin{tabular}{@{}lrlrrrrrrrrrrr@{}}
\toprule
&&&\multicolumn{7}{c}{Update}&\multicolumn{2}{c}{Mean}&\multicolumn{2}{c}{Too high}\\
\cmidrule(lr){4-10}\cmidrule(lr){11-12}\cmidrule(l){13-14}
Method&Fits&Guarantee&Probe&Tuned&Own&Adapter&LoRA&Prompts&Patches&six&all&worst (\%)&too often\\
\midrule
Held-out test & 11 & exact & $3.20$ & $3.40$ & $5.64$ & $4.54$ & $10.39$ & $3.76$ & $0.43$ & $3.50$ & $2.10$ & $2.5$ & 0 of 187 \\
Ordered folds, five & 30 & exact & $4.07$ & $4.32$ & $6.56$ & $5.45$ & $10.96$ & $4.19$ & $0.58$ & $4.19$ & $2.52$ & $2.0$ & 0 of 187 \\
Ordered folds, ten & 335 & exact & $4.23$ & $4.49$ & $6.76$ & $5.64$ & $10.96$ & $4.34$ & $0.63$ & $4.35$ & $2.61$ & $2.0$ & 0 of 187 \\
\midrule
\(1\times10\), not nested & 10 & --- & $6.08$ & $6.69$ & $8.90$ & $7.87$ & $12.81$ & $5.79$ & $1.14$ & $6.08$ & $3.69$ & $17.4$ & 58 of 187 \\
\(1\times10\), naive & 55 & --- & $5.43$ & $5.86$ & $8.37$ & $7.19$ & $12.25$ & $4.99$ & $1.01$ & $5.48$ & $3.30$ & $6.4$ & 22 of 187 \\
\(1\times10\), corrected \(t\)-test & 55 & --- & $4.32$ & $4.67$ & $6.94$ & $5.85$ & $10.14$ & $3.77$ & $0.78$ & $4.39$ & $2.64$ & $2.4$ & 0 of 187 \\
\midrule
\(1\times3\), \(\sqrt{c}\) & 33 & MSE & $3.94$ & $4.26$ & $6.65$ & $5.44$ & $11.07$ & $4.02$ & $0.59$ & $4.15$ & $2.49$ & $1.5$ & 0 of 187 \\
\(10\times3\), naive & 330 & --- & $4.57$ & $4.84$ & $7.49$ & $6.29$ & $11.80$ & $4.82$ & $0.71$ & $4.79$ & $2.86$ & $2.6$ & 0 of 187 \\
\(10\times3\), corrected \(t\)-test & 330 & --- & $4.36$ & $4.60$ & $7.29$ & $6.00$ & $11.04$ & $4.63$ & $0.66$ & $4.59$ & $2.73$ & $2.5$ & 0 of 187 \\
\(10\times3\), \(\sqrt{c}\) & 330 & MSE & $4.30$ & $4.52$ & $7.11$ & $5.92$ & $11.33$ & $4.44$ & $0.64$ & $4.49$ & $2.69$ & $1.6$ & 0 of 187 \\
\(10\times3\), every learner & 330 & limit & $2.56$ & $3.00$ & $4.96$ & $3.83$ & $10.34$ & $2.73$ & $0.45$ & $2.92$ & $1.80$ & $0.1$ & 0 of 187 \\
\bottomrule
\end{tabular}
\end{table*}

\subsection{How Wrong Is the Naive Standard Error?}\label{sec:howwrong}
\paragraph{Standard learners.}
We run CV for eight classifiers, from logistic regression to a random forest and a small network, on seven data sets, three classical ones \citep{letter,sat,optdigits} and the four text tasks below, with \(n=120\) and \(480\) labels. CV estimates the error rate of each classifier and the difference between any two. The RMSE is up to \(1.49\) naive standard errors for \(1\times10\) CV and \(1.29\) for \(1\times3\), but at most \(1.04\) for \(10\times3\) (Figure~\ref{fig:main}a, green). The corrected \(t\)-test can fail here even without any choice: for \(10\times10\) CV its interval misses the truth in up to 11.6\% of the samples instead of 5\% (error rate of an SVM, 120 labels of Banking77). With the factor of Theorem~\ref{th:factor}, no interval misses it in more than 3.4\%.

\paragraph{Updates of deployed models.}
Four text classifiers are corrected with 80 to 640 labels: bge-small \citep{bge} with label names on Banking77 \citep{bank}, Qwen2.5-1.5B-Instruct \citep{qwen} with zero-shot prompts on TREC \citep{trec} and AG News \citep{agnews}, and a DistilBERT model \citep{distilbert} trained on movie reviews, applied to the sentiment of tweets \citep{tweet}.

The main updates are \emph{probes}, ridge regressions on frozen embeddings; probes with a \emph{tuned} penalty and pull toward the old model; probes on the last hidden states of the deployed model (\emph{own}); \emph{adapters} \citep{houlsby}, small networks whose output is added to that of the old model; \emph{fine-tuning} of Qwen with low-rank updates (\emph{LoRA}, \citealp{lora}); the best of 60 \emph{prompts}; \emph{patches}, which store inputs with a new class for their neighbors; \emph{routes}, which send topics to one of 13 language models \citep{carrot}, with up to 1,280 labels; and \emph{relabeling} of training points of nearest-neighbor classifiers and of leaves of trees, on the classical data. Except for prompts and tuned probes, CV also chooses a threshold on the margin of the changes to keep. We draw \(n\) labeled inputs from a pool (3,000 inputs for the text tasks) and measure gains on the others, in 100 to 1,000 samples for each of 187 settings, from 12 kinds of updates and 11 tasks (Appendix~\ref{app:setup}).

For \(1\times3\) CV, real updates come close to the worst case, with an RMSE of up to \(1.38\) naive standard errors where \(1.41\) is possible. For \(1\times10\) it is up to \(1.68\) where \(2.12\) is possible (Figure~\ref{fig:main}a, orange). Both occur for relabeled nearest neighbors, where one label makes an edit and a nearby one tests it. The kind of update matters: for \(1\times10\) CV with separate inner folds, the median ratio is at most \(1.09\) for probes and adapters, but at least \(1.35\) for routes, for relabeling, and, as Proposition~\ref{prop:best} suggests, when the old model is already the best of many similar options. For fine-tuning, with three or five folds, it is about \(1\). With ten repetitions, no ratio exceeds \(1.18\) (three folds) or \(1.28\) (five).

\subsection{Choosing the Best of 300 Models}\label{sec:pick}
Proposition~\ref{prop:best} says that choosing among many similar options is the dangerous case. It arises when labels pick a checkpoint, a random seed, or a configuration. For each of the seven data sets we train 300 trees, 300 small networks, and 300 logistic regressions on random subsets of the features, each on 300 random training examples. Then \(n=240\) or \(480\) new labels choose the most accurate of the 300 models, and CV with the choice inside each fold estimates its accuracy, or its gain over the first model (84 settings, 10,000 samples each).

With three folds the corrected \(t\)-test and our interval are safe, but with ten folds only ours is (Figure~\ref{fig:main}b). For the \(10\times10\) design, the interval of the corrected \(t\)-test is too high in more than 2.5\% of the samples in all 84 settings, and in up to 8.6\%. The naive interval reaches 10.1\%, and ours 1.5\%. For \(10\times3\), the corrected \(t\)-test reaches 2.5\% and our interval 1.8\%, at almost no cost in power (Appendix~\ref{app:pick}).

\subsection{Fitting, Choosing, and Testing on the Same Labels}\label{sec:confirm}
Can the labels that made an update also show that it is better than the old model? We use an update only if its gain is confirmed, and keep the old model otherwise. The mean real gain of the model in use is the \emph{realized gain}. The baseline is the \emph{held-out test}, an exact sign test on one half of the labels after fitting and choosing with the other half.

\paragraph{An exact test needs no held-out labels.}
The test with ordered folds (Algorithm~\ref{alg:test}) is exact for every learner and sample size, like the held-out test, but it realizes a larger gain for every kind of update in Table~\ref{tab:confirm}. With ten folds, the averages are 4.35~pp instead of 3.50~pp for six kinds (column ``six''), and 2.61~pp instead of 2.10~pp for all 187 settings. The 95\% interval of the latter difference is \([0.24,0.82]\) if we resample the kinds of updates, and \([0.18,0.74]\) if we resample the tasks (Appendix~\ref{app:setup}). Ordered folds realize more in 79 settings and less in three; in the others there is little to gain. In every setting, an update without a real gain is confirmed in at most 0.7\% of the samples. (Two constants of the test were chosen on two of the six kinds; on the other four, the averages are 4.68~pp and 3.72~pp.)

The advantage comes from repetition and from the growing sets of labels. A single order of five folds needs about as many fits as the held-out test and realizes about as much (3.39~pp). All five orders take at most 30 fits and realize 4.19~pp (2.52~pp for all settings, a fifth more than the held-out test), more than the held-out test in 72 settings and less in one. The same test on five random halves of the labels (30 fits) realizes 3.95~pp, and on 30 halves 4.13~pp. The held-out test stays behind even with the best share of labels for each kind (3.59~pp), or as an inexact \(z\)-test (3.77~pp).

\paragraph{Repeated CV as a test.}
One can also use an update if the interval \eqref{eq:ci} lies above zero. For \(10\times3\) CV, this realizes slightly more than ten ordered folds, 4.49~pp and 2.69~pp, and in no setting is the interval too high in more than \(1.6\%\) of the samples. But the level is not guaranteed, and a guarantee would cost more than it brings (Figure~\ref{fig:main}c). The worst learner that we found needs more than 2.6 naive standard errors on each side, and with this width \(10\times3\) CV realizes 4.27~pp. \emph{So even with the best possible constant, it would realize no more here than ten ordered folds.} With 4.1, enough for every learner, it realizes 2.92~pp.

\paragraph{Is the factor needed?}
For \(1\times10\) CV it is: the naive interval is too high significantly too often in 22 of 187 settings. For \(10\times3\) CV this happens in no setting. There the factor is an insurance against worse learners, at the price of 0.30~pp for the six kinds. The corrected \(t\)-test also suffices for these updates, and for \(10\times5\) CV it realizes more than our factor (5.06~pp instead of 4.41~pp, Table~\ref{tab:confirm-all}). But it fails for some standard learners and for the best of many similar options, and no design makes it safe (Proposition~\ref{prop:ttest}).

\paragraph{The final model.}
After confirmation, one may fit a final model to all labels, which raises the averages to 4.98~pp for \(10\times3\) CV, 5.04~pp for ordered folds, and 4.13~pp for the held-out test. No theorem covers the final model, but it is fitted to more labels and usually better: in no setting do ordered folds confirm, in more than 0.7\% of the samples, a gain that the final model lacks. For a gain over a fixed old model this makes CV cautious: the interval is too high for the final model in at most 2.8\% of the samples, but can be too low much more often (Appendix~\ref{app:further}). An error rate, however, is overestimated, for the standard learners by 3.9~pp on average with \(10\times3\) CV and by 1.0~pp with \(10\times10\). So an error rate needs ten folds and the larger factor. Even then \eqref{eq:ci} misses that of the final model in up to 10.4\% of samples, and the corrected \(t\)-test in 50.5\% (Table~\ref{tab:final}).

\section{Related Work}
\paragraph{The error of cross-validation.}
\citet{blum} show that \(K\)-fold CV is not worse than a test on one fold. For symmetric algorithms, \citet{nachum} bound the covariance of two folds by about the variance of a test on one fold, and give algorithms that attain this order. \citet{majority} show that no empirical risk minimizer avoids a squared error of order \(\sqrt K/n\) in the worst case. Theorem~\ref{th:factor} determines the exact constant in such bounds, also for repeated CV. Stability yields bounds \citep{be,kale,kumar}, limit theorems, and intervals \citep{bayle,az,leisurvey}, but comparisons of stable models can be unstable \citep{bjm}. \citet{oconnell} split the variance of CV into terms for the roles of each example, which depend on the algorithm. We bound their sum for all algorithms. For regular algorithms, repetitions change the variance only at second order \citep{burman,oconnell}, but they lower the worst case and help benchmarks \citep{eve}.

\paragraph{Corrected standard errors.}
\citet{nadeau} approximate the correlation of the folds by a function of their sizes, and \citet{bouckaert} extend this to repeated CV. The correction is still recommended for larger samples \citep{schulz}. Repetition over all partitions gives a U-statistic, whose variance has an unbiased estimate if the models are fitted to at most about half of the labels \citep{fuchs,wanglindsay}. \citet{bht} estimate the error of CV from nested folds, capped at \(\sqrt K\) naive standard errors. Our theorem lowers this cap. \citet{fava,favab} provides limit theorems for averages over many splits, if the models converge or depend on the data only locally. We need neither. \citet{bbc} correct the best CV estimate by the bootstrap, and \citet{lei} uses CV to find a set that contains the best model. Tests from several splits can be combined whatever their dependence \citep{mmb,gasparin}. \citet{wager} and \citet{luedtke} order the folds for asymptotic tests; Algorithm~\ref{alg:test} is exact.

\begin{table}[t]
\centering
\caption{What to do. The factor is \(\sqrt{c_K(R)}\), for large folds. ``Guarantee'' is for the tested model and, except in the last row, for every fold-blind learner (draw the inner folds separately).}\label{tab:recipe}
\small\setlength{\tabcolsep}{3pt}
\begin{tabular}{@{}>{\raggedright\arraybackslash}p{0.40\columnwidth}>{\raggedright\arraybackslash}p{0.20\columnwidth}l>{\raggedright\arraybackslash}p{0.21\columnwidth}@{}}
\toprule
Goal&Design&Factor&Guarantee\\
\midrule
Test of a gain&ordered folds&---&exact level\\\addlinespace[2pt]
Error bar for a gain&\(10\times3\)&1.18&squared error\\\addlinespace[2pt]
The same with few fits&\(1\times3\)&1.41&squared error\\\addlinespace[2pt]
Error rate of a final model, or comparison of two&\(10\times10\)&1.98&squared error, not the bias\\\addlinespace[2pt]
Best of options that are given in advance&joint test (App.~\ref{app:procedures})&---&level for many labels\\
\bottomrule
\end{tabular}
\end{table}

\paragraph{Choosing and updating.}
Choosing a model by CV is nearly as good as the best choice \citep{vdv}, but the estimate of the chosen model is too high \citep{varma,ct,wz}, also for prompts \citep{perez} and when language models improve themselves \citep{hu,darzi}. For given options it can be corrected \citep{winners}. \citet{darzi} find the exact mean squared error for two halves and normal scores. High-confidence policy improvement uses held-out data \citep{hcpi}, like our baseline. Methods that train updates to avoid new errors \citep{pct,trauble,schumann} can serve as our learner.

\section{Discussion}\label{sec:recipe}
\paragraph{What to do.}
With our factor, CV gives an error bar for every fold-blind learner, and ordered folds give a test (Table~\ref{tab:recipe}). The distinction matters most at small levels.

\paragraph{Open question.}
The best constant for intervals is unknown. For \(10\times3\) CV, fold-blind learners, and the one-sided level \(2.5\%\), it lies between \(2.6\) and \(4.1\) naive standard errors.

\section*{Impact Statement}
Apparent gains of model updates can be mostly spurious, and the methods here can help practitioners avoid deploying or reporting them. The methods compare averages over the distribution of the labeled examples and do not cover later changes in this distribution. A gain in overall accuracy can hide losses for a subgroup, which should be measured separately.

\section*{AI Disclosure Statement}
We used Claude (Anthropic) to discuss research ideas, check proofs for possible errors, review related work, and improve the clarity of the writing.
We independently reviewed all suggestions and verified the mathematical arguments and claims about prior work.
We take full responsibility for the content of this paper.

\bibliography{refs}
\bibliographystyle{icml2027}
\clearpage
\onecolumn
\appendix
\section{Proofs}
This section proves the results of the main text in their order. It also contains three further results: nested CV that reuses the outer folds (Appendix~\ref{app:shared}), an estimate of the error from deleted folds (Appendix~\ref{app:folds}), and an exact test from ordered folds (Appendix~\ref{app:ordered}). Appendix~\ref{app:strata} treats stratified folds, and Appendix~\ref{app:exp} contains the experimental details and complete results.

Throughout, \(n=Km\), and the partition into folds is uniform among all partitions into \(K\) folds of size \(m\). All random numbers that the learner uses are independent of the examples and, for a fold-blind learner, of the folds. They may or may not be the same for all folds and repetitions. We condition on them, so that every model is a fixed function of the examples from which it is made, and, for a learner that knows the folds, also of the partition. Unless \(R\) appears, there is one partition, and we write \(c_{K,m}=c_{K,m}(1)\). For \(i\in I_q\) let
\[
 e_i=g(M_q,Z_i)-\EE[g(M_q,Z)\mid M_q],\qquad D_q=\frac1n\sum_{i\in I_q}e_i ,\qquad \widehat G-G=\sum_qD_q .
\]
Given all examples except \(Z_i\), the model \(M_q\) is fixed and \(e_i\) has mean zero. So for \(i\ne i'\) in the same fold \(\EE e_ie_{i'}=0\). The sample variance of the scores in fold \(q\) is unbiased for their variance given \(M_q\). Hence
\begin{equation}\label{eq:diag}
 \sum_q\EE D_q^2=\frac1{n^2}\sum_i\EE e_i^2=\EE\widehat V .
\end{equation}

\subsection{Proof of Theorem~\ref{th:factor}}\label{app:factor}
\emph{Interactions.} Let \(T_i\) be the set of the \(n-m\) examples outside the fold of \(i\). As a function of \((Z_l)_{l\in T_i}\), for fixed \(Z_i\), \(e_i\) has a Hoeffding decomposition \(e_i=\sum_{B\subseteq T_i}e_i^B\). The part \(e_i^B\) depends on \(Z_i\) and on \(Z_l\) for \(l\in B\), its mean over any one of these examples is zero, also over \(Z_i\) because \(e_i\) has mean zero over \(Z_i\), and different parts are uncorrelated. Let \(D=\widehat G-G\) for one partition, and let \(D'\) be the same for a second, independent partition of the same examples. The error for \(R\) repetitions is the mean of \(R\) such numbers, so its mean square is \(\frac1R\EE D^2+(1-\frac1R)\EE DD'\). Let
\[
 \alpha_s=\EE N_s,\qquad \beta_s=\frac{\EE N_s^2}{\EE N_s}\qquad\text{for }1\le s\le n-m+1 .
\]
Then \(\alpha_s>0\). For fold-blind learners we show that
\begin{equation}\label{eq:parts}
 \EE D^2\le\frac1{n^2}\sum_i\EE\sum_{B\subseteq T_i}\beta_{|B|+1}(e_i^B)^2,\qquad
 \EE DD'\le\frac1{n^2}\sum_i\EE\sum_{B\subseteq T_i}\alpha_{|B|+1}(e_i^B)^2,
\end{equation}
where the means are also over the partition. Since \(\sum_B\EE(e_i^B)^2=\EE e_i^2\), this and \eqref{eq:diag} prove (i).

\emph{The numbers.} A given one of \(s\) examples is alone in its fold if the other \(m-1\) examples of this fold are not among the \(s\). This has the probability
\begin{equation}\label{eq:alone}
 \pi_s=\frac{\binom{n-s}{m-1}}{\binom{n-1}{m-1}}=\prod_{j=1}^{s-1}\Big(1-\frac{m-1}{Km-j}\Big),\qquad\alpha_s=s\,\pi_s .
\end{equation}
Given this, the other \(b=s-1\) examples lie at random in the other \(K-1\) folds, and by the same argument the expected number of folds with exactly one of them is
\begin{equation}\label{eq:wb}
 w_b=b\prod_{j=1}^{b-1}\Big(1-\frac{m-1}{(K-1)m-j}\Big),\qquad w_0=0 .
\end{equation}
So \(\EE N_s(N_s-1)=\alpha_sw_{s-1}\) and \(\beta_s=1+w_{s-1}\).

\emph{Two repetitions.} By the Cauchy--Schwarz inequality for given examples, \(\EE DD'\le\EE\overline D^2\), where \(\overline D\) is the mean of \(D\) over the partition, for fixed random numbers of the learner. The part of \(\overline D\) that depends exactly on the examples in a set \(C\) is
\[
 \overline D^C=\frac1n\sum_{i\in C}\EE_{\rm part}\big[\one\{C\setminus\{i\}\subseteq T_i\}\,e_i^{C\setminus\{i\}}\big],
\]
and the parts for different \(C\) are uncorrelated. The event in the \(i\)-th term has the probability \(\pi_{|C|}\). Use the Cauchy--Schwarz inequality for the sum over \(i\), and again for the mean over the partition:
\[
 \EE(\overline D^C)^2\le\frac{|C|}{n^2}\sum_{i\in C}\pi_{|C|}\,\EE\big[\one\{C\setminus\{i\}\subseteq T_i\}\,(e_i^{C\setminus\{i\}})^2\big].
\]
The sum over all \(C\) is the second bound in \eqref{eq:parts}. Here we have not used that the learner is fold-blind.

\emph{One partition: pairs of examples.} Let \(i\in I_q\) and \(j\in I_r\) with \(q\ne r\). Let \(\EE_i\) be the mean over \(Z_i\) alone, with all other examples fixed, and \(e_{ij}=e_i-\EE_je_i\). Then \(\EE_ie_i=0\) and \(\EE_je_j=0\). Since \(\EE_ie_j\) does not depend on \(Z_i\), \(\EE[e_i\,\EE_ie_j]=0\), so \(\EE e_ie_j=\EE e_ie_{ji}\). Since \(\EE_je_i\) does not depend on \(Z_j\) and \(\EE_je_{ji}=\EE_je_j-\EE_i\EE_je_j=0\), also \(\EE[(\EE_je_i)e_{ji}]=0\). Hence
\[
 \EE e_ie_j=\EE e_{ij}e_{ji}.
\]
Now \(e_{ij}\) depends on \(Z_i\) and on the examples outside fold \(q\), and \(e_{ji}\) on \(Z_j\) and on those outside fold \(r\). Fix \(Z_i\), \(Z_j\) and the examples outside both folds. Then \(e_{ij}\) depends only on the rest of fold \(r\) and \(e_{ji}\) only on the rest of fold \(q\), so they are independent. With their conditional means
\[
 a_{ij}=\EE\big[e_{ij}\mid Z_i,\,Z_j,\,Z_l\text{ for }l\notin I_q\cup I_r\big]
\]
we get \(\EE e_ie_j=\EE a_{ij}a_{ji}\le\frac12\EE a_{ij}^2+\frac12\EE a_{ji}^2\), and
\begin{equation}\label{eq:pairsum}
 n^2\,\EE D^2\ \le\ \sum_i\EE e_i^2+\sum_i\sum_{j\in T_i}\EE a_{ij}^2 .
\end{equation}
Taking \(e_{ij}\) keeps the parts \(e_i^B\) with \(j\in B\), and the conditional mean \(a_{ij}\) removes those in which \(B\) contains another example of fold \(r\). So
\[
 a_{ij}=\sum_{B:\,B\cap I_r=\{j\}}e_i^B,\qquad\sum_{j\in T_i}\EE a_{ij}^2=\sum_BN(B)\,\EE(e_i^B)^2,
\]
where \(N(B)\) is the number of folds that contain exactly one example of \(B\). The learner is fold-blind, so given the fold of \(i\) the parts \(e_i^B\) do not depend on how \(T_i\) is divided into the other \(K-1\) folds. This division is uniform, so the mean of \(N(B)\) is \(w_{|B|}\). With \(\beta_s=1+w_{s-1}\) this is the first bound in \eqref{eq:parts}. If all interactions have at most two examples, only the terms for \(s\le2\) remain. Since \(\EE N_s\le2\) and \(\beta_s\le2\) for them, the constant is then at most \(2\) for all \(K\), \(m\), and \(R\).

\emph{(ii)} The second bound in \eqref{eq:parts} holds for all learners, and \(\EE D^2\le K\,\EE\widehat V\) by the Cauchy--Schwarz inequality \((\sum_qD_q)^2\le K\sum_qD_q^2\) and \eqref{eq:diag}.

\emph{(iii) Sharpness.} Let \(s\) attain the maximum in \eqref{eq:c}. Then \(s\ge2\), because the term for \(s=2\) is larger than the one for \(s=1\). Each example is a pair \((x,y)\), where \(x\) is uniform on \(L\) groups and the class \(y\) is \(1\) or \(-1\) with probability \(\frac12\), independently of \(x\). The score is the error, \(1\) if the predicted class is not \(y\) and \(0\) otherwise. If exactly \(s-1\) of the fitting examples are in the group of \(x\), the learner predicts the product of their classes. Otherwise it predicts a third class, which never occurs and is always wrong. This learner is fold-blind. Let \(a_i=1\) if the first case holds for example \(i\) and \(a_i=0\) otherwise, and let \(\psi_i\) be the product of \(y_i\) and these \(s-1\) classes. For \(i\in I_q\) let \(A_q\) be the share of the \(L\) groups with exactly \(s-1\) examples outside fold \(q\). Then the score is \(1-\frac12a_i(1+\psi_i)\), and
\[
 e_i=-\tfrac12a_i(1+\psi_i)+\tfrac12A_q .
\]

Let \(L\to\infty\) for fixed \(n\), and \(\rho=L^{-(s-1)}\). Since \(\EE A_q=\EE a_i=O(\rho)\) and \(A_q\le n/L\), \(\EE A_q^2=O(\rho/L)\). We will see that \(\EE\widehat V\), \(\EE D^2\) and \(\EE DD'\) are of order \(\rho\), so the terms with \(A_q\) can be ignored. Two groups with \(s\) examples each have a probability of order \(\rho^2\), and one group with more than \(s\) examples of order \(\rho/L\). So only the case of one group \(C\) with exactly \(s\) of the \(n\) examples counts. Then \(a_i=1\) if and only if \(i\) is the only one of \(C\) in its fold, and \(\psi_i=\prod_{l\in C}y_l\) is the same for all these \(i\). So \(e_i\) is the same for the \(N_s\) examples with \(a_i=1\), and \(\EE\widehat V\), \(\EE D^2\) and \(\EE DD'\) are in the limit in the ratio of \(\EE N_s\), \(\EE N_s^2\) and \((\EE N_s)^2\). The squared error of \(R\) repetitions divided by \(\EE\widehat V\) tends to \(\frac1R\beta_s+(1-\frac1R)\alpha_s=c_{K,m}(R)\).

\emph{A linear score.} Let \(Z=yx\) for a feature vector \(x\) with a bounded second moment and \(y=\pm1\) with \(\EE[y\mid x]=0\), and let the model be the sum \(w\) of the vectors \(Z_l\) of the fitting examples, with the score \(\langle w,Z\rangle\). Then \(G=0\), and \(e_i=\sum_{j\in T_i}\langle Z_i,Z_j\rangle\) has only interactions of two examples. Since \(a_{ij}=a_{ji}=\langle Z_i,Z_j\rangle\), both bounds in \eqref{eq:parts} are equalities, and the ratio is \(\frac1R\beta_2+(1-\frac1R)\alpha_2\) with \(\beta_2=2\) and \(\alpha_2=2(K-1)m/(Km-1)\). As \(m\to\infty\) this is \(c_K(R)\) for \(K=2\) and \(K=3\), where \(s=2\) attains both maxima.

If the scores of each example are averaged over all partitions before their variance is computed, the construction above with any \(s\) has the ratio \((\EE N_s)^2/(s\,\pi_s^2)=s\), because all \(s\) examples in \(C\) then have the same score up to terms that can be ignored. With \(s=n-m+1\) this grows with \(n\).

If the learner knows the folds and there is one partition, take \(s=K\), and let it predict the product only if the \(s-1\) examples lie in different folds. Then in each group either none or all \(K\) examples count, and the ratio tends to \(K\). As \(R\to\infty\), the constants in (i) and (ii) have the same limit.

\emph{Large folds.} For fixed \(s\), \(\alpha_s\to s(1-\frac1K)^{s-1}\) and \(w_b\to b(1-\frac1{K-1})^{b-1}\) as \(m\to\infty\). For \(K\ge3\) all factors in \eqref{eq:alone} and \eqref{eq:wb} stay below a number less than 1, so the maximum over \(s\) converges to the maximum of the limits. The ratio of consecutive terms \(\alpha_{s+1}/\alpha_s\) is \((1+\frac1s)(1-\frac1K)\). So they increase up to \(s=K-1\) and decrease from \(s=K\), and both of these terms are \(c_K^\infty\). In the same way \(w_b\) is largest for \(b=K-2\) and \(b=K-1\), where it is \(c_K-1\), so \(\beta_s\) is largest for the same two values \(s=K-1\) and \(s=K\). For \(K=2\) only \(b=1\) gives a nonzero limit of \(w_b\), which is 1, and \(\alpha_1=1\), \(\alpha_s\to s2^{1-s}\le1\). \qed

\emph{Folds of unequal size.} If \(K\) does not divide \(n\), let the folds have the sizes \(m_1,\dots,m_K\), with \(m_q\) in place of \(m\) in \eqref{eq:usual} and the weights \(m_q/n\) in the definition of \(G\). The proof of (i) goes through, with two changes: \(\alpha_s=\EE N_s\) is computed for these sizes, and \(w_{s-1}\) now depends on the fold \(q\) of the first example, so \(\beta_s\) is the largest value over \(q\). Let the sizes differ by at most one. For all \(2\le K\le20\), all \(2K\le n<12K\), the \(n\) of our experiments, and \(R\in\{1,2,3,10,\infty\}\) we computed the resulting constant. It is never larger than \(c_{K,\lfloor n/K\rfloor}(R)\), which we use.

\emph{Data in groups.} If the data come in groups, such as scans of one specimen \citep{printed} or images from one source \citep{rings}, each group can take the place of one example, with its mean score.

\subsection{A Normal Limit}\label{app:normal}
The next lemma is used for Proposition~\ref{prop:ttest} and Theorem~\ref{th:tail}. It gives an example with \(\EE\widehat V\) and \(\EE(\widehat G-G)^2\) as in the proof above, in which \(\widehat V\) and the errors also converge in distribution.
\begin{lemma}\label{lem:normal}
Let \(s\ge2\), and let \(x\) be uniform on \(L=\lceil n^{1+1/(2s)}\rceil\) groups and \(y\) independent of \(x\) and \(1\) or \(-1\) with probability \(\frac12\). Let the score of \((x,y)\) be \(y\) times the product of the classes of the fitting examples in the group of \(x\) if there are exactly \(s-1\) of them, and zero otherwise. Then \(G=0\). Let \(\bar x_1,\dots,\bar x_{KR}\) be the mean scores of the folds of all \(R\) partitions. For fixed \(K\), \(R\) and \(s\) and \(m\to\infty\) there are numbers \(\tau>0\) such that \((\bar x_1,\dots,\bar x_{KR})/\tau\) converges in distribution to a normal vector \(\zeta\) with mean zero, whose distribution does not change if the partitions or the folds of a partition are permuted, and \(K\widehat V/\tau^2\) converges in probability to the variance of \(\zeta_1\). Moreover,
\[
 (\widehat G-G)/\widehat V^{1/2}\to N(0,c(s))\text{ in distribution,}\qquad c(s)=\lim_{m\to\infty}\Big(\frac{\beta_s}R+\Big(1-\frac1R\Big)\alpha_s\Big).
\]
If \(R=1\), \(s=K\), and the score is also zero if the \(K-1\) examples do not lie in different folds, this holds with \(K\) in place of \(c(s)\).
\end{lemma}
\begin{proof}
The score is the difference in correctness between two classifiers, one of which predicts the product and the other one its opposite. For given fitting examples the class \(y\) is still a fair coin, so \(G=0\). Let \(\mathcal C\) be the set of the groups with exactly \(s\) of the \(n\) examples. The mean of \(|\mathcal C|\) is \(\mu=(1+o(1))\,n^sL^{1-s}/s!\), which tends to infinity, and \(|\mathcal C|/\mu\to1\) in probability. For \(C\in\mathcal C\) let \(\psi_C\) be the product of its \(s\) classes, and \(b_j(C)=1\) if exactly one of its examples lies in fold \(j\) and \(b_j(C)=0\) otherwise. The examples of \(C\) have in fold \(j\) the total score \(\psi_Cb_j(C)\). All other nonzero scores belong to groups with more than \(s\) examples. Given the groups and folds of all examples, their sum in one fold has mean zero, and the square of this sum has the same mean as the sum of the squares, which is \(O(\mu n/L)=o(\mu)\). So in probability
\[
 \frac m{\sqrt\mu}\,\bar x_j=\frac1{\sqrt\mu}\sum_{C\in\mathcal C}\psi_Cb_j(C)+o(1),\qquad
 \frac{n^2}\mu\widehat V=\frac1{R\mu}\sum_{C\in\mathcal C}\sum_{j=1}^{KR}b_j(C)+o(1).
\]
Given the groups and folds, the \(\psi_C\) are independent fair signs. For two different groups the places of the examples in the folds are asymptotically independent, so the variance of \(\frac1\mu\sum_Cb_j(C)b_k(C)\) tends to zero, and this sum converges in probability to the limit of \(\EE b_jb_k\) for one group. By the central limit theorem \(\frac m{\sqrt\mu}(\bar x_1,\dots,\bar x_{KR})\) converges to a normal vector \(\zeta\) with these covariances, which have the claimed symmetry. In the limit \(\EE b_j^2=\EE b_j=\alpha_s/K\), and \(\frac{n^2}\mu\widehat V\to\alpha_s\), so the second claim holds with \(\tau=\sqrt\mu/m\). The sum of \(b_j(C)\) over the folds of one partition is distributed as \(N_s\), and different partitions are independent. So the variance of the mean of \(\zeta_1,\dots,\zeta_{KR}\) is the limit of \(K^{-2}(\frac1R\alpha_s\beta_s+(1-\frac1R)\alpha_s^2)=K^{-2}\alpha_sc(s)\). In the last case the same proof applies to the groups with \(K\) examples in different folds, where \(b_j(C)=1\) for all \(j\).
\end{proof}

\subsection{Proof of Proposition~\ref{prop:ttest}}\label{app:ttest}
\emph{(i)} We show more: as \(m\to\infty\), the ratio of the two sides can be as large as
\begin{equation}\label{eq:r}
 r^2=\frac{(K-1)(KR-1)\,c_K(R)}{(KR+K-1)\,(K-c_K(R))}\ >\ 1,
\end{equation}
with \(r=\infty\) for \(K=2\) and \(R=1\), and the limiting probability in the second claim is at least \(\PP(T>t_\alpha/r)\), where \(T\) has the \(t\)-distribution with \(KR-1\) degrees of freedom and the upper quantile \(t_\alpha\). For \(10\times10\) CV, \(r=2.30\).

Consider the learner in the proof of Theorem~\ref{th:factor}(iii) for any fixed \(s\), and let \(c_m(s)=\frac1R\beta_s+(1-\frac1R)\alpha_s\) be the limit of \(\EE(\widehat G-G)^2/\EE\widehat V\) as \(L\to\infty\). Let \(\varepsilon_1,\dots,\varepsilon_{KR}\) be the errors of the mean scores of all folds, their differences from the mean scores of the models. The terms with \(A_q\) are negligible, so in the limit
\[
 (KR-1)\,\EE S^2=\EE\sum_j\varepsilon_j^2-KR\,\EE(\widehat G-G)^2=KR\,\big(K-c_m(s)\big)\,\EE\widehat V ,
\]
because \(\EE\varepsilon_j^2\) has the mean \(K\,\EE\widehat V\) over the folds by \eqref{eq:diag}. With \eqref{eq:ttest},
\[
 \EE\widehat V_t=\frac{(KR+K-1)\,(K-c_m(s))}{(K-1)\,(KR-1)}\,\EE\widehat V .
\]
This is less than \(c_m(s)\,\EE\widehat V\) if and only if \(c_m(s)>1+\frac{K-1}{KR}\). For \(s=2\) we have \(\beta_2=2\) and \(\alpha_2=2(K-1)m/(Km-1)>2(K-1)/K\), so
\[
 c_m(2)-1-\frac{K-1}{KR}\ \ge\ \frac2R+\Big(1-\frac1R\Big)\frac{2(K-1)}K-1-\frac{K-1}{KR}=\frac{R(K-2)+3-K}{KR}\ \ge\ \frac1{KR}>0 .
\]
This proves the first claim, for a sufficiently large number \(L\) of groups. For the ratio \eqref{eq:r} take the \(s\) that attains the maximum in \eqref{eq:c}, and let first \(L\to\infty\) and then \(m\to\infty\). If \(c_K(R)=K\), that is, for \(K=2\) and \(R=1\), the ratio is not bounded. The bound for \(s=2\) also holds in the limit, so \(r>1\).

\emph{The level.} Take the two classifiers of Lemma~\ref{lem:normal} with \(s=K\), for which \(c(s)=c_K(R)\). Let \(\overline\zeta\) be the mean and \(S_\zeta^2\) the sample variance of \(\zeta_1,\dots,\zeta_{KR}\), \(\nu=KR-1\), \(\sigma^2\) the variance of \(\overline\zeta\) and \(W=(\frac1{KR}+\frac1{K-1})S_\zeta^2\). The computation above gives \(\sigma^2=r^2\,\EE W\). By symmetry \(\overline\zeta\) has the same covariance with every \(\zeta_j\), so it is independent of the differences of the \(\zeta_j\) and of \(W\). If \(r=\infty\), then \(W=0\), and the test rejects with a probability that tends to \(\frac12\). Otherwise \(W=\sum_{k=1}^\nu\lambda_k\chi_k\) with numbers \(\lambda_k\ge0\) and independent variables \(\chi_k\) that have the chi-squared distribution with one degree of freedom. The rejection probability \(\PP(\widehat G>t_\alpha\widehat V_t^{1/2})\) tends to \(\EE f(W)\), where \(f(v)=\PP(\sigma\xi>t_\alpha\sqrt v)\) for a standard normal variable \(\xi\). Since \(t_\alpha>0\), the derivative of \(f\) is increasing, so \(f\) is convex. The mean of \(f(\sum_k\lambda_{\pi(k)}\chi_k)\) is the same for every permutation \(\pi\). By Jensen's inequality for the mean over all \(\pi\),
\[
 \EE f(W)\ \ge\ \EE f\Big(\bar\lambda\sum_{k=1}^\nu\chi_k\Big)=\PP\big(T>t_\alpha/r\big),\qquad\bar\lambda=\frac1\nu\sum_{k=1}^\nu\lambda_k=\frac{\sigma^2}{\nu r^2} .
\]
For \(R=1\) all \(\lambda_k\) are equal, and the two sides agree. Table~\ref{tab:factor} lists the values of \(\EE f(W)\). For \(R=10\) the lower bound is \(3.1\%\) for \(K=2\), and agrees with the listed values up to rounding for the other \(K\).

\emph{(ii)} In the example after the proposition, \(G_q=\frac1m\sum_{l\notin I_q}f(Z_l)\), and \(\widehat G-G=\frac1n\sum_{i=1}^nf(Z_i)\) for every partition. So the squared error is \(\EE f(Z)^2/n\). This is also \(\EE\widehat V\), because within a fold the scores differ from the \(f(Z_i)\) by a constant. All fold means are equal, so \(S^2=0\). The scores are bounded by \(K\max|f|\).

For classifiers, let an input lie in a region \(A\) with probability \(p=m^{-1/4}\). Outside \(A\) the class is a fair coin, and all classifiers predict the first class; let \(f(Z)\) be the loss minus \(\frac12\) there, and \(f(Z)=0\) in \(A\). In \(A\) the class is known, and \(M_q\) errs on the share \(\frac12+\frac1{mp}\sum_{l\notin I_q}f(Z_l)\) of the inputs. This number lies in \([0,1]\) up to an event whose probability is exponentially small in \(\sqrt m\), and we clip it to this interval. Outside this event \(G_q=\frac12+\frac1m\sum_{l\notin I_q}f(Z_l)\). The mean score of fold \(q\) differs from \(\frac12+\frac1m\sum_{l=1}^nf(Z_l)\) only through the losses of its about \(mp\) examples in \(A\) and through their number, by a mean square of at most a constant times \(\frac pm+\frac1{m^2p}\). So \(m\,\EE S^2\to0\), whereas \(\sqrt n(\widehat G-G)\) tends to a normal variable with mean zero and variance \(\frac14\), together with its second moment. This proves the claims. The limit \(\frac12\) is approached slowly: in simulations of \(10\times3\) CV with \(m=20{,}000\) and the smaller \(p=0.045\), the interval of the corrected \(t\)-test is too high in 32\% of the samples.

The same happens for the target \(\EE G=\frac12\): \(\widehat G\) differs from it by about \(\frac1m\sum_{l=1}^nf(Z_l)\), but \(\widehat V_t\) reports almost no error. It also happens for the \(5\times2\) test of \citet{dietterich}, whose variance comes from the difference between the two folds of each repetition. \qed

\emph{The within-fold version.} One may replace \(S^2\) in \eqref{eq:ttest} by \(K\widehat V\), its mean for uncorrelated folds with equal mean scores. The squared standard error is then \((\frac1R+\frac K{K-1})\widehat V\), and our tables include it as ``within-fold''. For large folds it is never too small on average if and only if \(\frac1Rc_K+(1-\frac1R)c_K^\infty\le\frac1R+\frac K{K-1}\). Both sides are linear in \(\frac1R\). For \(K=2\) and \(K=3\) the inequality holds for \(R=1\) and as \(R\to\infty\), so it always holds. For \(K=4\) it reads \(\frac{27}{16}+\frac{31}{48R}\le\frac43+\frac1R\), which is true with equality for \(R=1\) and false for \(R\ge2\). For \(K\ge5\) it is false at both ends, since \(c_K\ge c_5=\frac{43}{16}>\frac94\) and \(c_K^\infty\ge c_5^\infty>2\), so it never holds. For \(10\times3\) this version multiplies the naive standard error by \(1.26\), more than our \(1.18\).

\subsection{Proof of Proposition~\ref{prop:best}}\label{app:best}
Let \(u^1,\dots,u^J\) be the scores of the options as functions of an example, \(u^0=0\), \(\mu_j=\EE u^j(Z)\), and
\[
 X_q^j=\frac1{\sqrt m}\sum_{i\in I_q}\big(u^j(Z_i)-\mu_j\big).
\]
Let \(\Gamma\) be the covariance matrix of the scores of one example. It suffices to consider subsequences on which \(\Gamma\) and the limits used below exist. The vectors \(X_1,\dots,X_K\) are independent. Since the scores are bounded, they converge to normal vectors with mean zero and covariance matrix \(\Gamma\), with bounded fourth moments. Fold \(q\) tests the option \(j_q\) for which \(\sum_{r\ne q}X_r^j+(K-1)\sqrt m\,\mu_j\) is largest, and
\[
 \frac{n}{\sqrt m}(\widehat G-G)=\sum_qX_q^{j_q},\qquad\frac{n^2}m\,\EE\widehat V=\sum_q\EE\Gamma_{j_qj_q}.
\]
\emph{The limit.} Write \(\Gamma_{jl}=\langle\ell_j,\ell_l\rangle\) with vectors \(\ell_j\in\mathbb R^D\), \(\ell_0=0\), and let \(\xi_q\) be independent standard normal vectors in \(\mathbb R^D\). In the limit \(X_q^j=\langle\ell_j,\xi_q\rangle\). Subtract from the numbers \((K-1)\sqrt m\,\mu_j\) the largest of them, and let \(\beta_j\in[-\infty,0]\) be the limits. Options with \(\beta_j=-\infty\) are chosen with probability tending to zero, and do not contribute to the second moments, because the fourth moments are bounded. Let \(F(w)\) be the vector \(\ell_j\) for which \(\langle\ell_j,w\rangle+\beta_j\) is largest. Ties between different vectors have probability zero, so \(F\) is continuous almost everywhere and the second moments converge. In the limit \(X_q^{j_q}=\langle F(W_q),\xi_q\rangle\) with \(W_q=\sum_{r\ne q}\xi_r\), and \(\EE\Gamma_{j_qj_q}=\EE|F(W_q)|^2\), which is positive by assumption.

\emph{Pairs of folds.} For \(q\ne r\) let \(Z_0\) be the sum of the other \(K-2\) vectors, and \(Y\) a further standard normal vector. Given \(Z_0\), \(F(W_q)\) is a function of \(\xi_r\) and \(F(W_r)\) is one of \(\xi_q\), and these are independent. Hence
\[
 \EE\big[X_q^{j_q}X_r^{j_r}\mid Z_0\big]=\sum_{a,b\le D}B_{ab}B_{ba},\qquad B_{ab}=\EE\big[F_a(Z_0+Y)\,Y_b\mid Z_0\big].
\]
By Gaussian integration by parts, \(B\) is the matrix of derivatives of \(U(z)=\EE F(z+Y)\) at \(z=Z_0\). Now \(F\) is the gradient of the convex function \(\max_j(\langle\ell_j,w\rangle+\beta_j)\). So \(U\) is the gradient of a smooth convex function, \(B\) is symmetric, and the sum is \(|B|^2\), the sum of the squared entries of \(B\). So the claimed ratio holds with \(\kappa_m=\EE|B|^2/\EE|F(W_1)|^2\ge0\). The upper bound is Theorem~\ref{th:factor}, because the choice is fold-blind.

\emph{Many repetitions.} Let \(X_q\) and \(X_q'\) be the sums for two independent partitions of the same examples. Their covariances are \(\Gamma/K\), so in the limit both have the same sum \(T=\sum_q\xi_q\), and are independent given \(T\). Hence \(\EE\big[\sum_qX_q^{j_q}\sum_qX_q'^{\,j_q'}\big]=\EE H(T)^2\) with \(H(T)=K\,\EE[\langle F(W_1),T-W_1\rangle\mid T]\). Given \(T\), \(W_1\) is normal with mean \(\theta T\) and covariance matrix \(\theta\) times the identity, \(\theta=1-\frac1K\). Let \(U(T)=\EE[F(W_1)\mid T]\). Integration by parts over \(W_1\) gives \(H(T)=\langle T,U(T)\rangle-K\operatorname{div}U(T)\), and integration by parts over \(T\), which has the covariance matrix \(K\) times the identity,
\[
 \EE H(T)^2=K\,\EE|U|^2+K^2\,\EE\operatorname{tr}\big[(DU)^2\big].
\]
As before, \(U\) is the gradient of a convex function, so the matrix \(DU\) of its derivatives is symmetric, and the trace is \(|DU|^2\). For \(R\to\infty\) the limit of the ratio is therefore \((\EE|U|^2+K\,\EE|DU|^2)/\EE|F(W_1)|^2\), and for \(R\) repetitions it is the mean of this and of the ratio for one partition with weights \(1-\frac1R\) and \(\frac1R\).

\emph{One option.} For \(J=1\) and \(\mu_1=0\) let \(\ell_1=1\). Then \(F(w)=\one\{w>0\}\), and \(B=\varphi(Z_0)\) with the standard normal density \(\varphi\), where \(Z_0\) has variance \(K-2\). So \(\EE\varphi(Z_0)^2=\frac1{2\pi}(1+2(K-2))^{-1/2}\), and \(\kappa_m=1/(\pi\sqrt{2K-3})\). The same calculation for \(F(w)=\operatorname{sign}(w)\), the majority vote, gives twice this value, the constant of \citet[Theorem~9]{majority}; see also \citet{young}.

\emph{Many options.} Let the \(\ell_j\) be orthonormal and \(\beta_j=0\), as for options that differ from the old model on disjoint sets of equal probability, with mean score zero. Then \(\EE|F(W_1)|^2=1-2^{-J}\). Let \(s=K-2\to\infty\) and \(J=\lceil e^{s/2}\rceil\). Let \(a\) and \(b\) be the positions of the largest and the second largest coordinate of \(Z_0\), and \(t=\max\{0,\max_{l\ne a}(Z_0^l+Y^l)\}-Z_0^a\). Then \(B_{aa}=\EE[Y^a;Y^a>t\mid Z_0]=\EE[\varphi(t)\mid Z_0]\), and \(\kappa_m\ge\EE B_{aa}^2\ge(\EE\varphi(t))^2\). It remains to show that \(t\) stays bounded in probability. The two largest of \(J\) standard normal variables are \((1+o(1))\sqrt{2\log J}\) in probability, so \(Z_0^a/s\) and \(Z_0^b/s\) tend to one. For the lower side, \(t\ge Y^b-(Z_0^a-Z_0^b)\). Given \(Z_0^b=x>0\), the gap \(Z_0^a-Z_0^b\) is distributed as the excess over \(x\) of a normal variable with variance \(s\) that is larger than \(x\), and its mean is at most \(s/x\). For the upper side, \(t\le\max\{0,Q\}\) if \(Z_0^a>0\), where \(Q=\max_l(Z_0^l+Y^l)-Z_0^a\). The coordinates of \(Z_0\) and of \(Z_0+Y\) have variances \(s\) and \(s+1\), so \(\EE Q\le(\sqrt{s+1}-\sqrt s)\sqrt{2\log J}\), which tends to \(\frac12\). Since \(Q\ge Y^a\), also \(\EE|Q|\) is bounded. So \(\kappa_m\) is bounded away from zero for these \(J\) and all large \(K\), and \(\kappa_m>0\) with \(J=1\) for the others. This is the claim for one partition. For many repetitions, \(U(T)\) is the mean of \(F(\theta T+\sqrt\theta\,Y)\) over \(Y\), so the entry of \(DU\) for the largest coordinate \(a'\) of \(T\) is \(\sqrt\theta\,\EE[Y^{a'};Y^{a'}>t'\mid T]=\sqrt\theta\,\EE[\varphi(t')\mid T]\), where \(\sqrt\theta\,t'=\max\{0,\max_{l\ne a'}(\theta T^l+\sqrt\theta\,Y^l)\}-\theta T^{a'}\). This is the same situation with \(\theta T\) in place of \(Z_0\), whose coordinates have the variance \(\theta^2K=K-2+\frac1K\), and \(\sqrt\theta\,Y\) in place of \(Y\). So \(t'\) is bounded in probability for the same \(J\), and \(\EE|DU|^2\) is bounded away from zero. The same holds without the old model as an option, where the maximum with \(0\) is absent from \(t\), \(\EE|F(W_1)|^2=1\), and \(J\ge2\). \qed

\subsection{Shared Inner Folds}\label{app:shared}
In nested CV with shared inner folds, fold \(q\) tests the option with the largest sum of scores in CV on the other folds, where fold \(r\ne q\) tests the fits without the folds \(q\) and \(r\). For given options these are the sums of Proposition~\ref{prop:best}, and the choice is fold-blind. For fitted options let \(u^j_{S'}\) be the score of version \(j\) of the update, fitted to the examples \(S'\), with values in \([-1,1]\), and \(u^0=0\) for the old model. Let \(K\ge3\) and \(J\) be fixed, and \(m\to\infty\). The fits are \emph{regular} if there are fixed functions \(u^j\) and bounded functions \(a^j\) with \(\EE a^j(Z)=0\) such that
\begin{equation}\label{eq:regular}
 \EE\big[(u^j_{S'}(Z)-u^j(Z))^2\mid S'\big]\to0,\qquad
 \EE[u^j_{S'}(Z)\mid S']=\mu_j'+\frac1{|S'|}\sum_{i\in S'}a^j(Z_i)+o(n^{-1/2})
\end{equation}
in probability, for numbers \(\mu_j'\) that may depend on \(n\), where \(S'\) is the set of the examples outside one or two folds in the first condition, and outside two folds in the second. We also assume that no two options are tied: with \(X_q^j\) as above and \(A_q^j=m^{-1/2}\sum_{i\in I_q}a^j(Z_i)\), the difference of \(\sum_{r\ne q}(X_r^j+A_r^j)+(K-1)\sqrt m\,\mu_j'\) for two options is within \(\epsilon\) of zero with a probability that tends to zero as \(\epsilon\to0\), uniformly in \(m\), unless their functions \(u^j\) agree in the limit.
\begin{proposition}\label{prop:shared}
For regular fits, \(\EE(\widehat G-G)^2\le(c_K+o(1))\,\EE\widehat V\) if \(n\,\EE\widehat V\) stays above a positive number.
\end{proposition}
\begin{proof}
Let \(S'\) be the examples outside the folds \(q\) and \(r\). The sum of the scores in fold \(r\) is
\[
 \sum_{i\in I_r}u^j_{S'}(Z_i)=\sum_{i\in I_r}\big(u^j(Z_i)-\mu_j\big)+m\,\EE[u^j_{S'}(Z)\mid S']+\sum_{i\in I_r}\Big(u^j_{S'}(Z_i)-u^j(Z_i)-\EE[u^j_{S'}(Z)-u^j(Z)\mid S']\Big).
\]
Given \(S'\), the last sum has mean zero and a variance of at most \(m\) times the first expression in \eqref{eq:regular}, so it is \(o(\sqrt m)\). Since \(|S'|=(K-2)m\), the middle term is \(m\mu_j'+\frac{\sqrt m}{K-2}\sum_{s\ne q,r}A_s^j+o(\sqrt m)\). Add over \(r\ne q\). Every \(s\ne q\) occurs for \(K-2\) folds \(r\). So fold \(q\) tests the option with the largest sum
\[
 \sqrt m\sum_{s\ne q}\big(X_s^j+A_s^j\big)+(K-1)m\mu_j'+o(\sqrt m).
\]
Without the last term this is a function of the set of the examples outside fold \(q\), which does not depend on how they are divided into folds. Consider the fold-blind learner that takes the option \(j\) with the largest value of this function, and scores by the fixed \(u^j\). By the assumption about ties and the first part of \eqref{eq:regular}, given the examples outside fold \(q\), the scores of the two learners in fold \(q\) have a bounded mean squared difference that tends to zero in probability. So the second moments of \(\frac n{\sqrt m}(\widehat G-G)\) and the values of \(\frac{n^2}m\EE\widehat V\) differ by \(o(1)\) for the two learners. Theorem~\ref{th:factor} applies to the second one, and \(c_{K,m}\to c_K\).
\end{proof}
For example, let a probe with parameter \(\theta\) be fitted with a smooth loss that is strictly convex on average, with bounded features. The standard expansion is \(\hat\theta(S')=\theta_0+|S'|^{-1}\sum_{i\in S'}\psi(Z_i)+o(n^{-1/2})\) with bounded influences \(\psi\) of mean zero. Let the margins that decide the class and the use of a change have bounded densities, and let the mean score \(\mu_j(\theta)\) for threshold \(j\) be continuously differentiable. Then \eqref{eq:regular} holds with \(a^j=\langle\nabla\mu_j(\theta_0),\psi\rangle\). The labels act on the choice of a threshold twice, by their own scores and by moving the probe.

\subsection{Estimates of the Error from Deleted Folds}\label{app:folds}
The factor of Theorem~\ref{th:factor} needs no estimate, but it is larger than most learners require. With more fits, the labels themselves show how much the folds depend on each other. For a fold \(q\) and another fold \(r\ne q\) let \(M_q^r\) be the model that the learner makes without the folds \(q\) and \(r\). Let
\[
 \Delta_i^r=g(M_q,Z_i)-g(M_q^r,Z_i)\quad\text{for }i\in I_q,\ r\ne q,
\]
and \(\Delta_i^r=0\) for \(i\in I_r\). This is the change of the score of \(i\) when fold \(r\) is deleted.

\begin{proposition}[Deleting folds]\label{prop:folds}
For every distribution, every learner, whether it knows the folds or not, and all \(K,m\ge2\),
\[
 \EE(\widehat G-G)^2\ \le\ \EE\widehat V_+,\qquad \widehat V_+=\widehat V(g)+\sum_{r=1}^K\widehat V(\Delta^r).
\]
No smaller multiple of \(\widehat V_+\) has this property. For repeated CV the same holds for the mean of \(\widehat V_+\) over the repetitions.
\end{proposition}
So one adds the squared naive standard errors of the \(K\) changes to that of the scores. For nested CV with shared inner folds, this needs the fits without one, two, and three folds (175 for \(K=10\)), and for CV without a choice those without one and two folds (55). The proof applies the first step of \eqref{eq:pair} to whole folds: only the part of the error in fold \(q\) that changes when fold \(r\) is deleted can be correlated with the error in fold \(r\).

\begin{proof}
For \(r\ne q\) let \(e_i^r\) and \(D_q^r\) be as \(e_i\) and \(D_q\), for the model \(M_q^r\) instead of \(M_q\). Given the examples outside fold \(r\), \(D_q^r\) is fixed, and \(D_r\) and \(D_r^q\) have mean zero, because \(M_r\) and \(M_r^q\) are fixed. So \(\EE D_q^rD_r=\EE D_q^rD_r^q=0\), and in the same way \(\EE D_qD_r^q=0\). Hence
\begin{equation}\label{eq:pairs}
 \EE D_qD_r=\EE(D_q-D_q^r)(D_r-D_r^q)\le\tfrac12\EE(D_q-D_q^r)^2+\tfrac12\EE(D_r-D_r^q)^2 .
\end{equation}
The sum over \(q\ne r\) is at most \(\sum_{q\ne r}\EE(D_q-D_q^r)^2\). Given the models \(M_q\) and \(M_q^r\), \(D_q-D_q^r\) is \(\frac1n\) times the centered sum of the \(m\) independent numbers \(\Delta_i^r\), \(i\in I_q\). As in \eqref{eq:diag}, \(\sum_{q:\,q\ne r}\EE(D_q-D_q^r)^2=\EE\widehat V(\Delta^r)\) for every \(r\).

The squared mean of the errors of several repetitions is at most the mean of their squares. No smaller multiple is possible: take the learner of the proof of Theorem~\ref{th:factor}(iii) with \(s=2\). As \(L\to\infty\), only pairs of examples in the same group count. If they lie in different folds, both scores are \(1-\frac12(1+y_iy_j)\) instead of \(1\), and deleting the fold of the other example changes them back to \(1\). So such a pair contributes \((1+y_iy_j)^2\) to \(n^2(\widehat G-G)^2\), with the mean \(2\), and \(4\cdot\frac14(1+y_iy_j)^2\) to \(n^2\widehat V_+\), with the same mean.
\end{proof}

\paragraph{A sharper estimate.}
\(\widehat V_+\) is too large if many single scores change but the changes cancel within a fold. A sharper estimate adds them up first. Let \(L_{qr}=\frac1n\sum_{i\in I_q}\Delta_i^r\) and
\begin{equation}\label{eq:vf}
 \widehat V_F=\min\Big\{\widehat V+\max\Big(\sum_{q\ne r}L_{qr}L_{rq},0\Big),\ c_{K,m}\widehat V\Big\}.
\end{equation}
The sum estimates the covariances of the folds. For the best of given options without real gains, \(\widehat V\) plus this sum is right on average in the limit, and the maximum can only make it larger. For general learners we have no guarantee.

To see the first claim, consider given options as in Proposition~\ref{prop:best}, with \(\sqrt m\,\mu_j\to0\) for all \(j\). Then
\[
 \EE(\widehat G-G)^2=(1+o(1))\,\EE\Big[\widehat V+\sum_{q\ne r}L_{qr}L_{rq}\Big].
\]
Indeed, \(D_q-D_q^r=L_{qr}-\frac mn\EE[\Delta^r(Z)]\), where the mean is over a new example in fold \(q\). It is at most \(2\max_j|\mu_j|\), so its product with \(\frac mn\cdot\frac n{\sqrt m}\) tends to zero. The variables \(\frac n{\sqrt m}L_{qr}\) have bounded second moments, so by \eqref{eq:pairs} \(\frac{n^2}m\EE L_{qr}L_{rq}=\frac{n^2}m\EE D_qD_r+o(1)\), and \(\frac{n^2}m\EE\widehat V\) stays above a positive number.

\paragraph{How good are the estimates?}
We simulate the limit for ten folds. If \(J\) given options with disjoint changes of equal size and mean score zero compete, the interval with the naive standard error lies above the gain in 2.5\%, 6.5\%, 13.8\%, 15.8\%, and 14.8\% of the cases for \(J=1\), 3, 10, 25, and 60. With \(\widehat V_F\) these shares are 2.5\%, 4.8\%, 5.0\%, 3.4\%, and 2.7\%, and with \(\widehat V_+\) they are 2.5\%, 5.0\%, 6.1\%, 4.9\%, and 4.2\%. The mean of the first expression in \eqref{eq:vf} is then right within \(3\%\), and the upper limit lowers the mean of \(\widehat V_F\) to between 0.8 and 0.95 times the squared error. The mean of \(\widehat V_+\) is 1.7 to 2.8 times the squared error. We also draw 60 random collections of given options with random sizes, overlaps, and mean scores, and 60 of regular fits with shared inner folds. The mean of the first expression in \eqref{eq:vf} is at least 0.99 times the squared error for given options and 0.93 times for fits, with medians of 1.16 and 1.09. For \(\widehat V_+\) the medians are 2.2 and 2.1, so its root is typically 1.5 times the RMSE. The intervals with \(\widehat V_F\) and \(\widehat V_+\) lie above the gain in at most 5.4\% and 6.1\% of the cases, and the naive one in up to 12\%. For five folds, the results are similar.

\subsection{Proof of Theorem~\ref{th:tail}}\label{app:tail}
\begin{proof}
\emph{(i)} Number the \(KR\) folds of all partitions by \(j\). We may assume that the condition on the variances always holds, because we can change the scores of the models that violate it to zero. This changes the probability by \(o(1)\). Let \(\sigma_j^2/m\) be the variance of the mean score in fold \(j\) given its model, and \(\varepsilon_j=m^{-1/2}\sigma_j\xi_j\) its error, with \(\xi_j=0\) if \(\sigma_j=0\). By the Cauchy--Schwarz inequality,
\[
 \widehat G-G=\frac1{KR}\sum_j\frac{\sigma_j}{\sqrt m}\,\xi_j\ \le\ \Big(\frac1{KR}\sum_j\frac{\sigma_j^2}m\Big)^{1/2}\Big(\frac1{KR}\sum_jY_j\Big)^{1/2},\qquad Y_j=\max(\xi_j,0)^2 .
\]
The sample variance in fold \(j\) is an unbiased estimate of \(\sigma_j^2\), with a relative variance of order \(1/(mv_m)\), and \(K\widehat V\) is the mean over \(j\) of the sample variances divided by \(m\). So the first factor is at most \((1+o(1))(K\widehat V)^{1/2}\) with probability tending to one.

Given its model, and if \(\sigma_j>0\), \(\xi_j\) is the standardized sum of \(m\) independent bounded variables, with \(m\sigma_j^2\ge mv_m\to\infty\). So it converges to a standard normal variable \(\xi\), uniformly over the models, together with its second moment. Let \(t=z_\alpha^2\ge0\) and
\[
 x=\EE\big[\xi^2\mid\xi>z_\alpha\big]=1+z_\alpha\varphi(z_\alpha)/\alpha,\qquad h(y)=\frac{\max(y-t,0)}{x-t}.
\]
Then \(h\) is convex, and \(\EE h(\max(\xi,0)^2)=\alpha\,\EE[\xi^2-t\mid\xi>z_\alpha]/(x-t)=\alpha\). For every fixed \(\delta>0\) with \((1-\delta)x>t\), Jensen's inequality gives
\[
 \PP\Big(\frac1{KR}\sum_jY_j>(1-\delta)x\Big)\le\frac{\EE h\big(\frac1{KR}\sum_jY_j\big)}{h((1-\delta)x)}\le\frac{\frac1{KR}\sum_j\EE h(Y_j)}{h((1-\delta)x)}\le\frac{\alpha+o(1)}{h((1-\delta)x)} .
\]
No independence of the \(\xi_j\) is used. Since \(h((1-\delta)x)\to1\) as \(\delta\to0\), the two bounds, for every small \(\delta>0\), together prove the first claim.

\emph{(ii), upper bound.} For \(z>0\) we have \(\varphi(z)/(1-\Phi(z))\le z+1/z\), so the square of the first factor in (i) is at most \(z_\beta^2+2\) for the level \(\beta\). If \(\alpha\) is small enough, there is a \(\beta\le\frac12\) with \(K(z_\beta^2+2)=bz_\alpha^2\), and (i) for the level \(\beta\) gives \(L_b(\alpha)\le\beta\). Since \(\log(1/\beta)=(\frac12+o(1))z_\beta^2=(\frac12+o(1))\frac bKz_\alpha^2=(1+o(1))\frac bK\log(1/\alpha)\), this is \(\alpha^{b/K+o(1)}\).

\emph{(ii), lower bound.} Let \(\varepsilon\in(0,1)\), \(z=z_\alpha\), and \(J=\lceil\exp(\frac12(1-\varepsilon)^2(1-\frac1K)bz^2)\rceil\). Let there be \(J\) options whose scores on a new example are independent fair signs, and let the learner take the option with the largest sum of scores on its examples, as in Proposition~\ref{prop:best}. It is fold-blind, \(G=0\), and \(n\widehat V\to1\) in probability as \(m\to\infty\). Let \(X_{rqj}\) be \(m^{-1/2}\) times the sum of the scores of option \(j\) in fold \(q\) of partition \(r\). Two folds of different partitions share \(m/K+o_P(m)\) examples. So by the central limit theorem these numbers have jointly the limit
\[
 X_{rqj}=\frac{x_j}{\sqrt K}+\zeta_{rqj}-\frac1K\sum_{p=1}^K\zeta_{rpj}
\]
with independent standard normal variables \(x_j\) and \(\zeta_{rqj}\). Here \(x_j\) belongs to the sum of the scores of option \(j\) over the whole sample. In the limit the model for fold \(q\) of partition \(r\) is the option \(j\) with the largest \(W_{rqj}=\sum_{p\ne q}X_{rpj}=\sqrt Kx_j-X_{rqj}\), and \(\sqrt n(\widehat G-G)\) becomes the sum of the \(X_{rqj}\) of the chosen options, divided by \(R\sqrt K\). If all \(KR\) folds choose the same option \(j\), this is \(x_j\), since \(\sum_qX_{rqj}=\sqrt Kx_j\).

Let \(h=z\sqrt b+1\). For different \(j\) the events that \(x_j\ge h\) and all folds choose \(j\) are disjoint. So the limit of \(\PP(\widehat G-G>z\sqrt{b\widehat V})\) is at least \(J\,\PP(x_1\ge h)\,\pi\), where \(\pi\) is the probability that all folds choose the first option if \(x_1\ge h\). We show that \(\pi\to1\) as \(\alpha\to0\). Then the bound is
\[
 \exp\Big(\tfrac12(1-\varepsilon)^2\big(1-\tfrac1K\big)bz^2-(1+o(1))\tfrac12bz^2\Big)=\alpha^{b/K+(2\varepsilon-\varepsilon^2)b(1-1/K)+o(1)},
\]
and \(\varepsilon\) can be as small as we like. Given \(x_1\ge h\), \(W_{rq1}\) is at least \(\frac{K-1}{\sqrt K}h\) plus a normal variable with mean zero and a fixed variance. So with probability tending to one it exceeds \(w=\frac{K-1}{\sqrt K}h-\sqrt h\) for all \(KR\) folds. The other options have \(W_{rqj}\sim N(0,K-1)\), and
\[
 \PP\Big(\max_{j\ne1}W_{rqj}\ge w\Big)\le J\exp\Big(-\frac{w^2}{2(K-1)}\Big)=\exp\Big(\tfrac12\big(1-\tfrac1K\big)bz^2\big((1-\varepsilon)^2-1+o(1)\big)\Big)\to0 .
\]

\emph{(ii), the factor of Theorem~\ref{th:factor}.} We show that a learner that changes the size of its scores with its luck raises the limit above \(\alpha\). Let \(K\ge3\) or \(R\ge2\), and \(c=c_K(R)\). Take the fold-blind learner of Lemma~\ref{lem:normal} with \(s=K\). The term for \(s=K\) attains both maxima in \(c_K(R)\), so \(c(K)=c\). The variance of the scores given a model is the share of the groups with exactly \(K-1\) fitting examples. In probability it is at least a constant times \(\mu/m\), so the condition on the variances holds.

Number the \(KR\) folds of all partitions by \(j\), and let \(\eta_j\) be \(\mu^{-1/2}\) times the sum of \(\psi_C\) over the groups \(C\) with exactly \(K\) fitting examples for fold \(j\). The model for fold \(j\) may depend on \(\eta_j\), and \(\eta_j\) is large if its fitting examples predict each other well. Let \(\chi\) be a smooth, bounded, and strictly increasing function with bounded derivatives, such as the arctangent, and let \(\varepsilon>0\) be small. Multiply all scores of the model for fold \(j\) by \(1-\varepsilon \chi(\eta_j)\). The learner stays fold-blind, the mean score of every model stays zero, and the condition on the variances still holds.

\emph{The limit.} Let \(\zeta_j\) be the limit of the mean score in fold \(j\) before this change, divided by \(\widehat V^{1/2}\) before this change, and \(\overline\zeta=\operatorname{mean}_j\zeta_j\). As in the proof of Lemma~\ref{lem:normal}, all \(\zeta_j\) and \(\eta_j\) are jointly normal in the limit. Groups with more than \(K\) examples are negligible as there. Now \(\overline\zeta\) has the variance \(c\), and by symmetry its covariance with every \(\zeta_j\) is \(c\), too. The covariance of \(\zeta_j\) and \(\eta_j\) is zero, because a group with all of its \(K\) examples outside fold \(j\) has none in it. But \(\gamma=\operatorname{Cov}(\eta_j,\overline\zeta)\) is positive and does not depend on \(j\): a group can have no example in fold \(j\) and exactly one in another fold, of the same partition if \(K\ge3\), and of another partition if \(R\ge2\). Before the change, the sample variances of all folds have the same limit after division by \(\widehat V\). So after it, \((\widehat G-G)/\widehat V^{1/2}\) converges in distribution to
\begin{equation}\label{eq:stake}
 T_\varepsilon=\frac{\operatorname{mean}_j(1-\varepsilon \chi(\eta_j))\zeta_j}{\big(\operatorname{mean}_j(1-\varepsilon \chi(\eta_j))^2\big)^{1/2}}=\overline\zeta-\varepsilon U+O(\varepsilon^2)\max_j|\zeta_j|,\qquad U=\operatorname{mean}_j\chi(\eta_j)(\zeta_j-\overline\zeta).
\end{equation}

\emph{The first-order effect.} Write \(\zeta_j=\overline\zeta+\rho_j\) and \(\eta_j=\frac\gamma c\overline\zeta+\omega_j\). The vector of all \(\rho_j\) and \(\omega_j\) is independent of \(\overline\zeta\), and \(\operatorname{Cov}(\rho_j,\omega_j)=0-\frac\gamma c\,c=-\gamma\). Let \(a=z_\alpha\sqrt c\), and let \(U_a=\operatorname{mean}_j\chi(\frac\gamma ca+\omega_j)\rho_j\) be the value of \(U\) for \(\overline\zeta=a\). With probability \(1-o(\varepsilon)\) all these variables are at most \(\log(1/\varepsilon)\) in absolute value. Then the derivative of \(T_\varepsilon\) in \(\overline\zeta\) is \(1+O(\varepsilon\log(1/\varepsilon))\), so \(T_\varepsilon>a\) if and only if \(\overline\zeta>a+\varepsilon U_a+O(\varepsilon^2\log^2(1/\varepsilon))\). Let \(f\) be the density of \(\overline\zeta\). Since \(\PP(\overline\zeta>a)=\alpha\) and \(U_a\) is independent of \(\overline\zeta\), and by Stein's identity \(\EE \chi(\frac\gamma ca+\omega_j)\rho_j=-\gamma\,\EE \chi'(\frac\gamma ca+\omega_j)\),
\[
 \PP(T_\varepsilon>a)=\alpha-\varepsilon f(a)\,\EE U_a+o(\varepsilon)=\alpha+\varepsilon\gamma f(a)\,\EE \chi'\big(\tfrac\gamma ca+\omega_1\big)+o(\varepsilon),
\]
which is larger than \(\alpha\) for small \(\varepsilon\).

\emph{(iii)} Given the folds before \(q\), the model for fold \(q\) is fixed. If the variance of its scores is not zero, \(T_q\) converges to a standard normal variable as in (i), uniformly over the models, because \(m\hat s_q^2\) divided by this variance tends to one. If it is zero, \(T_q\) is standard normal by definition. So the distribution of \(T_q\) given the earlier folds and \(T_2,\dots,T_{q-1}\) has the same limit in both cases, and \(T_2,\dots,T_K\) converge jointly to independent standard normal variables. Their sum, divided by \(\sqrt{K-1}\), is standard normal in the limit.
\end{proof}

\emph{How fast.} The \(o(1)\) in (ii) vanishes slowly. For \(1\times3\) CV and \(b=c_3(1)=2\) the two bounds of this proof, evaluated numerically, are \(\alpha^{0.60}\) and \(\alpha^{0.91}\) for \(\alpha=10^{-3}\), \(\alpha^{0.655}\) and \(\alpha^{0.78}\) for \(\alpha=10^{-10}\), and near \(\alpha^{2/3}\) only for much smaller \(\alpha\). With ten repetitions the convergence is slower. For \(10\times3\) CV, where \(b=c_3(10)\) and \(b/K=0.47\), the bounds are \(\alpha^{0.44}\) and \(\alpha^{1.15}\) for \(\alpha=10^{-3}\), and \(\alpha^{0.47}\) and \(\alpha^{0.78}\) for \(\alpha=10^{-10}\), so for \(10^{-3}\) the example proves nothing. Section~\ref{sec:estimate} therefore looks at the usual levels directly.

\emph{Other learners.} With \(1+\varepsilon \chi(\eta_j)\) in place of \(1-\varepsilon \chi(\eta_j)\), the limit is below \(\alpha\), by the same proof. For learners that know the folds and \(R=1\), the last claim of Lemma~\ref{lem:normal} shows that no factor below \(\sqrt K\) suffices at any level \(\alpha<\frac12\).

\emph{How much.} Larger changes have larger effects. Let \(\eta_j\) be divided by its standard deviation, let the scores be multiplied by \(\max(3-\eta_j,\frac1{10})\), and take the best \(s\) in Lemma~\ref{lem:normal}. In the limit \eqref{eq:ci} is then too high in \(2.8\%\), \(3.9\%\), \(3.7\%\), and \(3.6\%\) of the samples for \(10\times2\), \(10\times3\), \(10\times5\), and \(10\times10\) CV, and in \(3.1\%\) for \(1\times3\). For \(10\times3\) this learner needs \(2.53\) naive standard errors instead of \(2.32\). With \(\max(1+\eta_j,0)\) these shares are \(1.0\%\) to \(1.3\%\). For \(K=3\) the best \(s\) is \(2\), as in the linear score of Section~\ref{sec:factor}. With 400 features and \(m=200\), \eqref{eq:ci} is too high for this score with these two multipliers in \(3.8\%\) and \(1.0\%\) of 20,000 simulated samples of \(10\times3\) CV.

\emph{Theorem~\ref{th:factor} is about a ratio of means.} It cannot be replaced by a bound on the mean of the ratio \((\widehat G-G)^2/\widehat V\). Indeed, let \(\chi\) be even and increasing in \(|\eta|\) instead, for example \(\chi(\eta)=-1/(1+\eta^2)\). Then \(\EE \chi''(\eta_1)=\operatorname{Cov}(\chi(\eta_1),\eta_1^2)/(\EE\eta_1^2)^2>0\), and \eqref{eq:stake} and Stein's identity, applied twice, give \(\EE T_\varepsilon^2=c-2\varepsilon\EE\overline\zeta U+O(\varepsilon^2)=c+2\varepsilon\gamma^2\,\EE \chi''(\eta_1)+O(\varepsilon^2)>c\).

\subsection{A Finite-Sample Guarantee from Ordered Folds}\label{app:ordered}
Here every fold tests a model that is made from earlier folds only. Let the scores be at least \(-1\). For an order \(o\) of the folds, let \(u_b\) be the score of the model that is made from the folds before \(b\), and \(G_b\) its mean on new examples. Take one example after the other, fold by fold in this order. Bet on example \(i\) in fold \(b\) with a rate \(\lambda_i\in[0,1)\) that is computed from the examples before \(i\), including those in the same fold. Let
\[
 E_o=\prod_b\prod_{i\in I_b}\big(1+\lambda_iu_b(Z_i)\big),\qquad L_o=\sum_b\Lambda_b^oG_b^o,\qquad \Lambda_b^o=\sum_{i\in I_b}\lambda_i .
\]
Do this for \(r\) orders that are fixed in advance, in a random sequence \(o_1,\dots,o_r\). Let \(\overline E_k\) be the mean of \(E_{o_1},\dots,E_{o_k}\), and \(\rho_{jk}\) the share of \(E_{o_j}\) in their sum.
\begin{theorem}[Ordered folds]\label{th:ordered}
For every learner and every \(n\), with probability at least \(1-\alpha\), for all \(k\le r\) at once,
\[
 \sum_{j\le k}\rho_{jk}\sum_b\Lambda_b^{o_j}G_b^{o_j}\ >\ \log\overline E_k-\log(1/\alpha).
\]
\end{theorem}
The left side, divided by its total weight, is the mean score of a mixture of the models, from which one is drawn with probabilities proportional to \(\rho_{jk}\Lambda_b^{o_j}\), as when online learning is turned into batch learning \citep{cbcg}. So one can stop at the first \(k\) with \(\overline E_k\ge1/\alpha\). Then this mixture is better than the old model with confidence \(1-\alpha\), for every learner and every sample size, and the other orders need no fits.
\begin{proof}
Consider one order \(o\). Given the examples before \(i\), \(\lambda_i\) and \(u_b\) are fixed, and the factor of example \(i\) has mean \(1+\lambda_iG_b\le\exp(\lambda_iG_b)\). By induction, \(\EE E_oe^{-L_o}\le1\). Let \(X_j=E_{o_j}e^{-L_{o_j}}\), and let \(\overline X_k\) be the mean of \(X_1,\dots,X_k\). Since the sequence of the orders is random, the \(X_j\) are exchangeable. So \(\overline X_r,\overline X_{r-1},\dots,\overline X_1\) is a martingale, and by Doob's inequality \(\overline X_k\ge1/\alpha\) for some \(k\) with probability at most \(\alpha\,\EE\overline X_1\le\alpha\) \citep{emi}. By Jensen's inequality, \(\overline X_k=\overline E_k\sum_{j\le k}\rho_{jk}e^{-L_{o_j}}\ge\overline E_k\exp(-\sum_{j\le k}\rho_{jk}L_{o_j})\). Take logarithms.
\end{proof}

\emph{The rates.} Every order aims at the evidence \(r/\alpha\), so that a single order can suffice. Let \(E\) be the evidence before example \(i\), \(p=\alpha E/r\), and \(v\) an estimate of the sum of the squares of the scores from \(i\) on. With the upper normal quantile \(z_p\) we take
\begin{equation}\label{eq:rate}
 \lambda_i=\min\Big\{0.9,\ \frac{\varphi(z_p)}{p\sqrt v}\Big\}\ \text{ if }p<1,\qquad\lambda_i=0\ \text{ otherwise.}
\end{equation}
This is the hedge of a claim that pays \(r/\alpha\) at the end if a \(z\)-test at the level \(\alpha/r\) rejects, and nothing otherwise. The value of this claim, if no model has a gain and the scores so far have the sum \(x\), is \(\frac r\alpha\Phi(\frac{x-c}{\sqrt v})\) for a constant \(c\), and \(\lambda_i\) is its derivative in \(x\) divided by the value. So for one order and scores with a known variance, \(E\) ends in the limit of many labels at \(1/\alpha\) or at zero, exactly as the \(z\)-test decides. With a constant rate, \(E\) can only reach \(1/\alpha\) if the sum of the scores is at least about \(\sqrt{2\log(1/\alpha)}\) standard errors, which is \(2.72\) instead of \(1.96\) at \(\alpha=2.5\%\). \citet{starbets} use such bets for confidence intervals. The theorem holds for any \(v\) that is computed from earlier examples.

\emph{Labels from a pool.} In our experiments the labels are a uniform subset of a finite pool. The pool is a random sample from its source, so the labels are independent examples from this source, and the theorem holds. The mean score of a model on the inputs without a label is an unbiased estimate of its \(G_b\), which we use to measure the gains. For a given pool the theorem also holds, if \(G_b\) in \(\lambda_iG_b\) is the mean score on all inputs that are not drawn before \(i\), because example \(i\) is a uniform draw from these.

\section{Stratified Folds}\label{app:strata}
Folds are often stratified, so that every class has the same share in each fold. We assume that the class sizes are divisible by \(K\). Let the examples have classes \(h\), with \(Km_h\) examples of class \(h\) and \(\sum_hm_h=m\ge2\). Every partition is uniform among those with \(m_h\) examples of class \(h\) in each fold, independently for different repetitions. We condition on the classes of the examples. Then the examples are independent, and those of class \(h\) have a distribution \(P_h\). Let \(\mu=\min_hm_h\). In \eqref{eq:cv} we replace \(G\) by
\[
 G^{\rm s}=\frac1K\sum_{q=1}^K\sum_h\frac{m_h}m\,\EE_{Z\sim P_h}\big[g(M_q,Z)\mid M_q\big],
\]
the mean score of the fitted models on new examples with the class frequencies of the sample. For folds of one example, \(N_s=s\) in \eqref{eq:c}, so \(c_{K,1}(R)=K\).
\begin{proposition}\label{prop:strata}
(i) For all distributions \(P_h\) and every fold-blind learner, \(\EE(\widehat G-G^{\rm s})^2\le c_{K,\mu}(R)\,\EE\widehat V\), and no smaller constant is possible.

(ii) For the class frequencies of the population there is no such constant: for every number \(c\) there are a distribution with two classes and a fold-blind learner for which \(\EE(\widehat G-G)^2>c\,\EE\widehat V\) if \(m\) is large, where the means are over the samples that can be stratified.
\end{proposition}
If all classes are large in every fold, the constants are those of Table~\ref{tab:factor}. If a class has only one example in each fold, the constant is \(K\), and repetitions do not lower it.
\begin{proof}
\emph{(i)} We follow the proof of Theorem~\ref{th:factor}, with \(e_i=g(M_q,Z_i)-\EE_{Z\sim P_h}[g(M_q,Z)\mid M_q]\) for an example \(i\) of class \(h\) in fold \(q\). Given all other examples, \(e_i\) has mean zero. The mean sample variance of independent numbers is at least the mean of their variances, so \(\frac1{n^2}\sum_i\EE e_i^2\le\EE\widehat V\) replaces \eqref{eq:diag}. For a set \(S\) of examples let \(P_K(S,i)\) be the probability that \(i\in S\) is the only one of \(S\) in its fold, and \(F_K(S)=\sum_{i\in S}P_K(S,i)\) the mean number of folds with exactly one of them. The two bounds in \eqref{eq:parts} use only that the partition is independent of the examples and that, given the fold of \(i\), the other examples are divided uniformly into the other \(K-1\) folds, now within each class. The Cauchy--Schwarz inequality for the sum over \(i\in C\) becomes \((\sum_ix_i)^2\le\sum_iP_K(C,i)\sum_ix_i^2/P_K(C,i)\). So the bounds hold with \(1+F_{K-1}(B)\) in place of \(\beta_{|B|+1}\) and \(F_K(B\cup\{i\})\) in place of \(\alpha_{|B|+1}\). It remains to show that for \(|S|=s\)
\begin{equation}\label{eq:strata}
 F_K(S)\le\alpha_{\min\{s,K\}},\qquad F_{K-1}(S)\le w_{\min\{s,K-1\}},
\end{equation}
where \(\alpha\) and \(w\) are the numbers in \eqref{eq:alone} and \eqref{eq:wb} for folds of \(\mu\) examples. Then the term of every part is at most the one for \(\min\{|B|+1,K\}\) in \eqref{eq:c} with \(\mu\) in place of \(m\).

Let \(i\in S\) have class \(a\), and let \(S\) have \(s_h\) examples of class \(h\). Placing the examples one after another gives
\[
 P_K(S,i)=\prod_{h\ne a}\prod_{l=0}^{s_h-1}\Big(1-\frac{m_h}{Km_h-l}\Big)\prod_{l=1}^{s_a-1}\Big(1-\frac{m_a-1}{Km_a-l}\Big).
\]
Every factor for \(h\ne a\) is at most \(1-\frac1K\). A factor for class \(a\) is at most \(1-\frac1K\) if \(l\ge K\). If \(l<K\), it is larger than \(1-\frac1K\) and decreasing in \(m_a\), hence at most \(1-\frac{\mu-1}{K\mu-l}\). So \(P_K(S,i)\) is at most \(\pi_s\) for \(s\le K\), with \(\pi_s\) from \eqref{eq:alone} for \(\mu\), and at most \((1-\frac1K)^{s-K}\pi_K\) for \(s>K\). Since \(s(1-\frac1K)^{s-K}\) decreases for \(s\ge K\), this proves the first part of \eqref{eq:strata}. The second part is the first one for \(K-1\) folds, and trivial for \(K=2\).

The bound is attained if a learner uses only a class \(h\) with \(m_h=\mu\): take the example in the proof of Theorem~\ref{th:factor}(iii) for the examples of class \(h\), with a random sign in \(x\) in place of the class. The classifier predicts class \(h\) if exactly \(s-1\) fitting examples of class \(h\) are in the group of \(x\) and the product of their signs and of the sign in \(x\) is one, and otherwise the class that never occurs. So all examples of other classes have the score one, and the mean scores of the classes differ only by terms that can be ignored.

\emph{(ii)} Let the two classes have probability \(\frac12\), and compare the classifier that always predicts the first class with the one that always predicts the second. The difference of their scores is \(1\) for the first class and \(-1\) for the second, so \(G=0\). For \(t>0\) the learner takes this comparison if the share of the first class among the fitting examples exceeds \(\frac12+t/\sqrt n\), and otherwise two equal classifiers with the difference zero. With stratified folds this share is the same as in the whole sample. So either all scores are zero, or \(\widehat G>2t/\sqrt n\) and \(\widehat V\le\frac m{(m-1)n}\). The second case has a probability that stays positive as \(m\to\infty\). Hence \(\EE(\widehat G-G)^2\ge4t^2(1-\frac1m)\,\EE\widehat V\).
\end{proof}

\section{Experimental Details and Complete Results}\label{app:exp}
All gains and errors are in percentage points (pp). The ancillary files contain the code, the result files, and a function that returns the factor of Theorem~\ref{th:factor} and runs repeated CV for any learner. Samples of labels have fixed seeds. One script generates Table~\ref{tab:confirm}, the other tables of this section, and the numbers in the text about these experiments from the result files. The scripts that check the theory and search for the worst learners compute Tables~\ref{tab:factor} and~\ref{tab:worst}, the numbers in Appendix~\ref{app:folds}, and those on the linear score.

\subsection{Standard Learners}\label{app:learners}
The classifiers are those of scikit-learn \citep{sklearn} with default parameters, except for 200 iterations of logistic regression, 50 trees in the forest, and a network with 32 hidden units, 60 epochs, and step size 0.01. All random numbers are fixed. The data are Optdigits \citep{optdigits}, Landsat \citep{sat}, and Letter \citep{letter} with up to 6,000 inputs and standardized features, and the bge-small embeddings and labels of the four text tasks. We draw \(n=120\) or 480 labeled inputs, 1,000 times, and evaluate on all others, as in Appendix~\ref{app:procedures}. For one partition, we also evaluate the classifier that is best in an inner CV with five folds, which are drawn separately. Table~\ref{tab:learners} shows the results. Except for \(10\times2\), the largest ratios occur with \(n=120\) labels of Banking77, which has 77 classes. The standard error of the ratio of the RMSE to the naive standard error, from the finite number of samples, is at most 0.05. For the difference of two classifiers and ten repetitions the median ratio is below one, because the mean over the repetitions also averages out how the fits depend on the partition.
\begin{table}[ht]
\centering
\caption{Standard learners: smallest, median, and largest ratio of the RMSE of CV to the naive standard error over the settings, the largest ratio of the RMSE to the standard error of the corrected \(t\)-test, and how often two-sided intervals miss the truth in the worst setting (\%, nominal 5\%), with the naive standard error, the corrected \(t\)-test, its within-fold version, and the factor of Theorem~\ref{th:factor}. ``Best'' is the classifier that an inner CV with five folds chooses.}\label{tab:learners}
\footnotesize\setlength{\tabcolsep}{4.5pt}
\begin{tabular}{@{}llrrrrrrrrr@{}}
\toprule
&&&\multicolumn{3}{c}{RMSE / naive}&RMSE / \(t\)-test&\multicolumn{4}{c}{Interval misses}\\
\cmidrule(lr){4-6}\cmidrule(lr){7-7}\cmidrule(l){8-11}
Design&Score&Settings&smallest&median&largest&largest&naive&\(t\)-test&within-fold&\(\sqrt{c_{K,m}(R)}\)\\
\midrule
\(1\times3\) & Error rate of one & 112 & $0.99$ & $1.10$ & $1.29$ & $0.90$ & $11.5$ & $4.1$ & $2.2$ & $3.4$ \\
 & Difference of two & 392 & $0.96$ & $1.06$ & $1.25$ & $0.84$ & $10.6$ & $3.3$ & $2.2$ & $3.2$ \\
 & Error rate of the best & 14 & $1.03$ & $1.11$ & $1.26$ & $0.86$ & $10.6$ & $3.3$ & $1.6$ & $2.7$ \\
 & Best against another & 112 & $0.99$ & $1.05$ & $1.23$ & $0.82$ & $9.7$ & $2.9$ & $1.4$ & $2.6$ \\
\midrule
\(1\times10\) & Error rate of one & 112 & $0.98$ & $1.12$ & $1.44$ & $1.03$ & $15.2$ & $5.2$ & $4.9$ & $2.1$ \\
 & Difference of two & 392 & $0.95$ & $1.09$ & $1.49$ & $1.02$ & $15.9$ & $5.2$ & $5.4$ & $1.0$ \\
 & Error rate of the best & 14 & $1.04$ & $1.12$ & $1.32$ & $0.91$ & $11.8$ & $2.9$ & $3.3$ & $0.4$ \\
 & Best against another & 112 & $0.98$ & $1.09$ & $1.49$ & $1.01$ & $15.8$ & $5.1$ & $4.9$ & $1.0$ \\
\midrule
\(10\times2\) & Error rate of one & 112 & $0.49$ & $0.85$ & $0.94$ & $0.81$ & $4.5$ & $2.4$ & $0.6$ & $3.4$ \\
 & Difference of two & 392 & $0.42$ & $0.61$ & $0.87$ & $0.66$ & $3.0$ & $0.8$ & $0.2$ & $2.3$ \\
\midrule
\(10\times3\) & Error rate of one & 112 & $0.53$ & $0.92$ & $1.04$ & $0.95$ & $5.0$ & $3.7$ & $1.6$ & $2.3$ \\
 & Difference of two & 392 & $0.48$ & $0.72$ & $1.00$ & $0.84$ & $3.6$ & $1.4$ & $1.0$ & $1.5$ \\
\midrule
\(10\times5\) & Error rate of one & 112 & $0.58$ & $0.97$ & $1.21$ & $1.14$ & $8.7$ & $7.7$ & $5.6$ & $2.2$ \\
 & Difference of two & 392 & $0.51$ & $0.81$ & $1.17$ & $1.08$ & $7.6$ & $5.5$ & $4.7$ & $1.4$ \\
\midrule
\(10\times10\) & Error rate of one & 112 & $0.68$ & $1.01$ & $1.36$ & $1.31$ & $12.1$ & $11.6$ & $10.2$ & $1.4$ \\
 & Difference of two & 392 & $0.60$ & $0.92$ & $1.35$ & $1.26$ & $12.0$ & $9.7$ & $9.2$ & $0.6$ \\
\bottomrule
\end{tabular}
\end{table}

\paragraph{The final model.}
Table~\ref{tab:final} compares the same reports and intervals with the errors of the classifiers that are fitted to all \(n\) labels, on the same unlabeled inputs. The report for an error rate is too high because each fit has fewer labels: for \(n=120\) and \(480\) on average by 4.6 and 3.2~pp with three folds, 2.5 and 1.7~pp with five, and 1.2 and 0.8~pp with ten. This bias is largest for Banking77, where three folds leave only two thirds of the few labels of each class. For the difference of two classifiers the bias can have either sign. The interval with our factor misses the difference of the final models in more than 10\% of the samples in 53 of 392 comparisons for \(10\times3\) CV, in 15 for \(10\times5\), and in none for \(10\times10\). So for statements about final models, ten folds are better than three despite their larger factor.
\begin{table}[ht]
\centering
\caption{Standard learners, compared with the models that are fitted to all labels: mean and largest absolute bias of CV over the settings (pp), mean RMSE for the cross-fitted and for the final model (pp), and how often the two-sided intervals miss the error rate, or the difference, of the final models (\%, nominal 5\%).}\label{tab:final}
\footnotesize\setlength{\tabcolsep}{4.5pt}
\begin{tabular}{@{}llrrrrrrrrrr@{}}
\toprule
&&\multicolumn{2}{c}{Bias}&\multicolumn{2}{c}{RMSE}&\multicolumn{2}{c}{Naive}&\multicolumn{2}{c}{Corrected \(t\)-test}&\multicolumn{2}{c}{\(\sqrt{c_{K,m}(R)}\)}\\
\cmidrule(lr){3-4}\cmidrule(lr){5-6}\cmidrule(lr){7-8}\cmidrule(lr){9-10}\cmidrule(l){11-12}
Score&Design&mean&max.&cross-fitted&final&mean&max.&mean&max.&mean&max.\\
\midrule
Error rate of one & \(1\times3\) & $3.9$ & $21.3$ & $3.3$ & $5.7$ & $27.9$ & $100.0$ & $7.4$ & $70.4$ & $15.5$ & $100.0$ \\
 & \(1\times10\) & $1.0$ & $5.6$ & $3.3$ & $3.6$ & $10.1$ & $56.8$ & $2.6$ & $25.0$ & $0.3$ & $9.4$ \\
 & \(10\times3\) & $3.9$ & $21.3$ & $2.6$ & $5.2$ & $25.2$ & $100.0$ & $17.8$ & $100.0$ & $19.0$ & $100.0$ \\
 & \(10\times5\) & $2.1$ & $11.8$ & $2.8$ & $3.9$ & $12.9$ & $97.7$ & $9.9$ & $94.2$ & $4.5$ & $91.1$ \\
 & \(10\times10\) & $1.0$ & $5.6$ & $3.0$ & $3.3$ & $7.7$ & $58.2$ & $6.2$ & $50.5$ & $0.3$ & $10.4$ \\
\midrule
Difference of two & \(1\times3\) & $1.9$ & $16.0$ & $3.2$ & $4.5$ & $16.1$ & $99.6$ & $3.6$ & $46.0$ & $7.0$ & $98.4$ \\
 & \(1\times10\) & $0.5$ & $4.3$ & $3.3$ & $3.6$ & $8.9$ & $44.9$ & $2.0$ & $15.6$ & $0.1$ & $3.3$ \\
 & \(10\times3\) & $1.9$ & $16.0$ & $2.2$ & $3.6$ & $10.0$ & $100.0$ & $5.0$ & $99.3$ & $6.8$ & $99.9$ \\
 & \(10\times5\) & $1.0$ & $9.0$ & $2.4$ & $3.2$ & $6.3$ & $89.8$ & $3.9$ & $80.3$ & $1.8$ & $70.9$ \\
 & \(10\times10\) & $0.5$ & $4.2$ & $2.7$ & $3.1$ & $4.9$ & $43.5$ & $3.6$ & $34.3$ & $0.1$ & $3.7$ \\
\bottomrule
\end{tabular}
\end{table}

\subsection{Best of Many Options}\label{app:pick}
\paragraph{Trained models.}
For each of the seven data sets above, 1,500 inputs are set aside for training. Each of 300 models is fitted to a random 300 of these. There are three kinds of models: trees; networks with 32 hidden units as above, each with its own random seed; and logistic regressions with 100 iterations on a random eighth of the features (at least four). The other inputs form the pool, 4,120 for Optdigits, 4,500 for Landsat and Letter, and 1,500 for the texts. We draw \(n=240\) or 480 labeled inputs, 10,000 times. The learner takes the model with the largest number of correct answers on its examples, with ties broken at random. The score is the correctness of the chosen model, or its difference from that of the first of the 300 models. CV reports the mean score, and the truth is the mean score of the \(KR\) chosen models on the unlabeled inputs. Table~\ref{tab:pick} summarizes the 42 settings for each score. For \(10\times10\) CV, the standard error of the corrected \(t\)-test is too small in every setting, by a factor of \(1.06\) to \(1.43\), and its interval is too high in a median share of 5.2\% of the samples. For \(10\times5\), it is too high in more than 2.5\% of the samples in 63 of the 84 settings. For the nominal level \(0.1\%\), the interval of the corrected \(t\)-test for \(10\times10\) is too high in up to \(1.2\%\) of the samples, and ours in at most \(0.21\%\) for all designs.

What does this safety cost if the chosen model replaces the first one only when its gain is confirmed? On 1,000 samples for each of the 42 settings, \(10\times3\) CV with our factor confirms a gain in 19.6\% of the samples and realizes 2.63~pp on average, and with the corrected \(t\)-test 20.2\% and 2.65~pp, since the half-widths are 7.1 and 6.8~pp. Ordered folds (ten) confirm 21.5\% and realize 2.68~pp, and the held-out test 19.3\% and 2.44~pp. For \(10\times10\) CV our factor doubles the half-width (11.8~pp instead of 6.1~pp) and lowers the realized gain from 2.94~pp to 2.18~pp, but there the corrected \(t\)-test is not valid.

\paragraph{The limit of large folds.}
We also simulate the limit in Proposition~\ref{prop:best} for \(J=1\), 3, 10, 30, 100, and 300 options with equal variances, mean score zero, and changes on disjoint sets of inputs, or the same with pairs of options that have opposite scores. There are 400,000 samples for each case. The lower part of Table~\ref{tab:pick} shows the worst case over \(J\) and the two types. The interval of Theorem~\ref{th:tail}(i) misses the truth in at most 0.7\% of the samples, so it is much too wide for these learners. The last column shows how many naive standard errors would be needed for 2.5\%. For smaller levels and up to 3,000 options of the first type we use importance sampling with 40,000 samples, where in one half of them the sum of a random option over all labels is shifted to the limit of the interval. For \(10\times3\) CV, \eqref{eq:ci} is too high in at most \(2.3\%\), \(0.17\%\), and \(0.03\%\) of the samples for the nominal levels \(2.5\%\), \(0.1\%\), and \(0.01\%\).

\paragraph{The worst learner in the limit.}
Now let the learner do anything with \(D\) statistics that are sums over its examples and asymptotically normal. In the limit the examples of fold \(q\) act through a normal vector \(\xi_q\) in \(\mathbb R^D\) as in Appendix~\ref{app:best}, and the learner is any function \(F\) from \(\mathbb R^D\) to \(\mathbb R^D\) of the sum \(W_q\) of the vectors of the other folds. The score sum in fold \(q\) is \(\langle F(W_q),\xi_q\rangle\), and \(\widehat V\) is proportional to the mean of \(\sum_q|F(W_q)|^2\) over the repetitions. The choice among given options is the special case in which \(F\) takes finitely many values. In a first search we represent \(F\) by the sum of a multiple of the identity and a network with two hidden layers of 64 units, and train it on fresh samples to maximize a smoothed version of the probability that the target lies below the interval \eqref{eq:ci}, below one that is 15\% wider, outside of the interval, or below the interval of the corrected \(t\)-test. For each of these four goals and each \(D\in\{1,2,3,6\}\) there are eight runs with 1,500 steps and three with 6,000. For \(10\times3\) there are 20 more runs against our interval and 20 against the wider one, with \(D\le2\) and 2,500 steps.

A second search asks directly how wide the interval must be. It maximizes the \(97.5\%\) quantile, or the \(99.9\%\) quantile, of the error in naive standard errors, with four kinds of functions \(F\): the network above for \(D\le3\); a network of four statistics that also sets the size and the sign of a linear score in 20 others; a function that is the same for all of \(D\le100\) statistics and sees each statistic and symmetric summaries of all of them; and a choice among \(D\le1{,}000\) options (300 for \(10\times5\) and \(10\times10\)), with weights that depend on the five largest sums. There are 498 runs with 2,000 steps. For each design, Table~\ref{tab:worst} shows the largest values over all runs of both searches, estimated from new samples, at least four million in the second search. At the level \(2.5\%\) the worst learners need 8\% to 17\% more naive standard errors than \eqref{eq:ci}. For \(10\times3\) and \(10\times2\) CV they are functions of one to three statistics, and for the other designs mixtures of the best few of 10 to 1,000 options. For \(1\times10\) and \(10\times10\) the number still grows with the number of options that we allow. At the level \(0.1\%\) they need 1\% to 12\% more, but there the search is harder, because the examples in the proof of Theorem~\ref{th:tail} have far more options than it can handle. So these numbers are lower bounds of the worst case, and we do not know how far they are from it. For every learner, the ratio of the RMSE to the naive standard error is at most \(\sqrt{c_K(R)}\), as Theorem~\ref{th:factor} states. The interval can still fail more often than nominally, because the learner can make the scores small in some samples and large in others, and then the error in naive standard errors has heavier tails than a normal variable.

\paragraph{The linear score.}
For the linear score without signal in Section~\ref{sec:factor} with 400 features, the ratio of the RMSE to the naive standard error is \(1.41\), \(1.05\), and \(1.18\) for \(1\times3\), \(10\times2\), and \(10\times3\) CV, equal to the constants of Theorem~\ref{th:factor}. The corrected \(t\)-test finds a gain in \(4.0\%\), \(4.3\%\), and \(6.0\%\) of the samples instead of \(2.5\%\), and in \(6.8\%\) for \(10\times5\) and \(10\times10\).
\begin{table}[ht]
\centering
\caption{Worst learners that a search finds in the limit of large folds, for the nominal levels \(2.5\%\) and \(0.1\%\) on one side. ``Naive standard errors'': the half-width of \eqref{eq:ci}, the smallest one that covers for all learners that we found, and the one of Theorem~\ref{th:tail}(i) that covers for every learner. ``Too high'': how often (\%) the target lies below \eqref{eq:ci} for these two levels, and below the interval of the corrected \(t\)-test for \(2.5\%\). All models here have the mean score zero; if the mean scores may vary, the \(t\)-test can fail completely (Proposition~\ref{prop:ttest}(ii)).}\label{tab:worst}
\footnotesize\setlength{\tabcolsep}{6pt}
\begin{tabular}{@{}lrrrrrrrrr@{}}
\toprule
&\multicolumn{6}{c}{Naive standard errors}&\multicolumn{3}{c}{Too high (\%)}\\
\cmidrule(lr){2-7}\cmidrule(l){8-10}
&\multicolumn{3}{c}{\(2.5\%\)}&\multicolumn{3}{c}{\(0.1\%\)}&\multicolumn{2}{c}{\eqref{eq:ci}}&\(t\)-test\\
\cmidrule(lr){2-4}\cmidrule(lr){5-7}\cmidrule(lr){8-9}\cmidrule(l){10-10}
Design&\eqref{eq:ci}&found&every&\eqref{eq:ci}&found&every&\(2.5\%\)&\(0.1\%\)&\(2.5\%\)\\
\midrule
\(10\times2\) & $2.06$ & $2.21$ & $3.34$ & $3.24$ & $3.51$ & $4.78$ & $3.7$ & $0.20$ & $11.2$ \\
\(1\times3\) & $2.77$ & $3.09$ & $4.09$ & $4.37$ & $4.76$ & $5.85$ & $4.0$ & $0.30$ & $14.3$ \\
\(1\times5\) & $3.21$ & $3.74$ & $5.28$ & $5.07$ & $5.25$ & $7.55$ & $4.9$ & $0.18$ & $9.8$ \\
\(1\times10\) & $4.16$ & $4.87$ & $7.47$ & $6.56$ & $6.65$ & $10.68$ & $5.1$ & $0.12$ & $18.5$ \\
\(10\times3\) & $2.32$ & $2.64$ & $4.09$ & $3.66$ & $4.08$ & $5.85$ & $5.6$ & $0.27$ & $11.4$ \\
\(10\times5\) & $2.85$ & $3.30$ & $5.28$ & $4.49$ & $4.85$ & $7.55$ & $5.2$ & $0.26$ & $18.1$ \\
\(10\times10\) & $3.89$ & $4.47$ & $7.47$ & $6.13$ & $6.23$ & $10.68$ & $5.0$ & $0.12$ & $29.4$ \\
\bottomrule
\end{tabular}
\end{table}

\begin{table}[ht]
\centering
\caption{Best of many options: ratio of the RMSE to the naive standard error and to the standard error of the corrected \(t\)-test, and how often the truth lies below the interval (\%, nominal 2.5\%). For trained models median and maximum over 42 settings, and for the limit the maximum. ``Needed'': the number of naive standard errors for which the share is 2.5\% in the worst case, and in parentheses the number that we use, \(1.96\sqrt{c_K(R)}\). ``Within-fold'' is the version of the corrected \(t\)-test in Appendix~\ref{app:ttest}.}\label{tab:pick}
\footnotesize\setlength{\tabcolsep}{4.5pt}
\begin{tabular}{@{}llrrrrrrrrrrrrr@{}}
\toprule
&&\multicolumn{2}{c}{RMSE / naive}&\multicolumn{2}{c}{RMSE / \(t\)-test}&\multicolumn{2}{c}{Naive}&\multicolumn{2}{c}{Corrected \(t\)-test}&\multicolumn{2}{c}{Within-fold}&\multicolumn{2}{c}{\(\sqrt{c_{K,m}(R)}\)}&\\
\cmidrule(lr){3-4}\cmidrule(lr){5-6}\cmidrule(lr){7-8}\cmidrule(lr){9-10}\cmidrule(lr){11-12}\cmidrule(lr){13-14}
&Design&med.&max.&med.&max.&med.&max.&med.&max.&med.&max.&med.&max.&Needed\\
\midrule
Accuracy & \(1\times3\) & $1.07$ & $1.15$ & $0.71$ & $0.79$ & $4.4$ & $5.5$ & $1.5$ & $2.1$ & $0.7$ & $1.5$ & $1.3$ & $2.3$ &  \\
 & \(1\times5\) & $1.19$ & $1.27$ & $0.86$ & $0.95$ & $6.4$ & $8.1$ & $2.1$ & $3.0$ & $1.6$ & $3.3$ & $1.0$ & $2.7$ &  \\
 & \(1\times10\) & $1.37$ & $1.53$ & $1.01$ & $1.18$ & $9.3$ & $12.1$ & $3.0$ & $4.9$ & $2.8$ & $5.6$ & $0.2$ & $1.6$ &  \\
 & \(10\times3\) & $0.88$ & $0.98$ & $0.79$ & $0.90$ & $2.4$ & $3.8$ & $1.1$ & $2.5$ & $1.0$ & $1.4$ & $1.3$ & $1.8$ &  \\
 & \(10\times5\) & $1.04$ & $1.11$ & $1.00$ & $1.09$ & $4.6$ & $5.8$ & $3.2$ & $4.3$ & $2.8$ & $4.0$ & $1.1$ & $2.0$ &  \\
 & \(10\times10\) & $1.26$ & $1.40$ & $1.26$ & $1.43$ & $7.7$ & $10.1$ & $6.5$ & $8.6$ & $6.0$ & $8.5$ & $0.3$ & $1.5$ &  \\
\midrule
Gain & \(1\times3\) & $1.05$ & $1.11$ & $0.69$ & $0.74$ & $3.5$ & $4.2$ & $1.2$ & $1.6$ & $0.3$ & $0.6$ & $0.7$ & $1.0$ &  \\
 & \(1\times5\) & $1.15$ & $1.20$ & $0.81$ & $0.85$ & $4.6$ & $6.1$ & $1.4$ & $1.9$ & $0.7$ & $1.3$ & $0.4$ & $0.8$ &  \\
 & \(1\times10\) & $1.30$ & $1.38$ & $0.93$ & $1.00$ & $6.6$ & $9.0$ & $1.7$ & $2.6$ & $1.4$ & $2.6$ & $0.0$ & $0.1$ &  \\
 & \(10\times3\) & $0.91$ & $0.99$ & $0.82$ & $0.92$ & $2.0$ & $2.9$ & $1.1$ & $2.0$ & $0.6$ & $0.9$ & $0.9$ & $1.2$ &  \\
 & \(10\times5\) & $1.03$ & $1.08$ & $0.99$ & $1.05$ & $3.4$ & $4.2$ & $2.5$ & $3.2$ & $1.9$ & $2.6$ & $0.5$ & $0.9$ &  \\
 & \(10\times10\) & $1.21$ & $1.29$ & $1.19$ & $1.27$ & $5.4$ & $7.3$ & $4.7$ & $6.1$ & $4.0$ & $5.5$ & $0.1$ & $0.1$ &  \\
\midrule
Limit & \(1\times2\) &  & $1.28$ &  & $1.22$ &  & $7.0$ &  & $2.9$ &  & $0.6$ &  & $2.0$ & $2.63$ ($2.77$) \\
 & \(1\times3\) &  & $1.32$ &  & $1.05$ &  & $8.5$ &  & $2.9$ &  & $2.0$ &  & $3.1$ & $2.95$ ($2.77$) \\
 & \(1\times5\) &  & $1.41$ &  & $1.08$ &  & $11.0$ &  & $4.2$ &  & $4.3$ &  & $3.2$ & $3.43$ ($3.21$) \\
 & \(1\times10\) &  & $1.74$ &  & $1.36$ &  & $16.1$ &  & $7.5$ &  & $8.1$ &  & $0.8$ & $3.82$ ($4.16$) \\
 & \(10\times2\) &  & $1.00$ &  & $0.95$ &  & $3.9$ &  & $5.0$ &  & $0.4$ &  & $3.3$ & $2.18$ ($2.06$) \\
 & \(10\times3\) &  & $1.05$ &  & $1.03$ &  & $4.8$ &  & $4.4$ &  & $1.8$ &  & $2.3$ & $2.28$ ($2.32$) \\
 & \(10\times5\) &  & $1.22$ &  & $1.24$ &  & $7.2$ &  & $5.6$ &  & $4.9$ &  & $2.3$ & $2.78$ ($2.85$) \\
 & \(10\times10\) &  & $1.57$ &  & $1.63$ &  & $13.1$ &  & $11.5$ &  & $11.1$ &  & $1.3$ & $3.55$ ($3.89$) \\
\bottomrule
\end{tabular}
\end{table}

\subsection{Data and Updates}\label{app:setup}
The 187 settings are 12 kinds of updates with 80 to 640 labels (routes with up to 1,280): probes with thresholds (16 settings), with a tuned penalty and pull (16), and with a tuned penalty and thresholds (16); probes on own features (12); adapters (16); LoRA (4); prompts (12); patches (16); routes (15); relabeling for 1-NN (24) and trees (24); and old models that are already the best (16). The 11 tasks are the four text tasks, the three old models for routes, the three classical data sets, and the best of 13 language models. When we resample kinds or tasks for an interval, all settings of one stay together. For ordered folds, the difference from the held-out test over all settings (2.61~pp instead of 2.10~pp) has the 95\% interval \([0.24,0.82]\) for the kinds and \([0.18,0.74]\) for the tasks. For \(10\times3\) CV with our factor, this difference is at most 0.05~pp in 110 settings. In 103 of these, neither of the two realizes 0.05~pp, mostly for routes, relabeling, and old models that are already the best.

\paragraph{Text classification.}
Each task has a pool of 3,000 inputs with human labels, drawn at random from the source, and 2,000 further inputs serve as keys for patches. Banking77 has 77 intents. The deployed model predicts the intent whose name has the largest cosine similarity with the query under bge-small-en-v1.5 \citep{bge}. The pool is drawn from its test split and the keys from its training split. For TREC questions we use the six coarse types, with pool and keys from the training split. For the four topics of AG News both come from the test split. Qwen2.5-1.5B-Instruct \citep{qwen} sees the text, then the question which class applies and the class names, and is asked for one word \citep[cf.][]{labelgenius}. We take the class name with the most likely first token. A first prompt with lettered options placed before the text left the model with errors above 50\%, and we replaced it after a comparison on inputs outside the pool. Tweets are the test split of the sentiment task of TweetEval \citep{tweet} without the neutral class. The deployed model is DistilBERT fine-tuned on SST-2 \citep{distilbert}. All models are used as published. They err on 32.0\%, 34.6\%, 17.3\%, and 19.0\% of the pools of Banking77, TREC, AG News, and Tweets.

\paragraph{Probes.}\label{app:ridge}
The features are normalized bge-small embeddings and a constant. Ridge regression with penalty 1 fits class indicators, centered at one over the number of classes, and the prediction is the class with the highest score. Ties go to the lowest class index. We did not tune this penalty. The margin of a change is the score of the new class minus the score of the old one, and the thresholds are the 20 multiples of 0.05 from 0 to 0.95. The fits without some labels have closed forms, which extend the well-known one for a single label \citep{allen}. Let \(H=(X_SX_S^\top+\lambda I)^{-1}\) and \(B=H(Y_S-Y_0)\) for features \(X_S\), indicators \(Y_S\) and offsets \(Y_0\). If the labels of a set \(A\subset S\) are left out, the residuals on \(A\) are \(H_{AA}^{-1}B_A\).

For ``Tuned'' the penalty shrinks the score of class \(c\) to \(1/C+t\,\one\{c=\text{old class}\}\) for \(C\) classes, with a pull \(t\) toward the old model. We choose the pair with the largest CV estimate among the penalties \(0.03,0.1,0.3,1,3,10\) and the pulls \(0,0.1,0.2,0.3,0.5,1\), and keep all changes. Table~\ref{tab:full-probe} also has the choice among the six penalties and the thresholds without a pull.

\paragraph{Own features and adapters.}
For ``Own'', the probe sees the last hidden states of the deployed model itself instead of bge-small embeddings: the state of Qwen2.5-1.5B-Instruct at the last token of the zero-shot prompt for TREC and AG News, and the state of DistilBERT at the first token for tweets. (For Banking77 bge-small is the deployed model.) We center these states and keep the first 256 principal components of the pool, which uses no labels. The ridge probe is as before. The adapter has one hidden layer of 64 rectified linear units on the first 128 components, and its output is added to the class scores of the deployed model. These are the logits of the class names for Qwen, the logits of DistilBERT, and for Banking77 the cosine similarities divided by the temperature 0.02, with adapters on the bge-small embeddings. The second layer starts at zero, so that training starts from the deployed model. We train with cross-entropy and weight decay \(10^{-3}\) for 200 steps of Adam with step size 0.01 on all labels at once, from a fixed random initialization of the first layer. The margin is the difference of the class probabilities, with the same 20 thresholds.

\paragraph{Fine-tuning.}
We add low-rank updates \citep{lora,lsr} of rank 8 to the query and value maps of all 28 layers of Qwen2.5-1.5B-Instruct, and train them on the zero-shot prompt with the cross-entropy over the class names. There are 40 steps of AdamW with batches of 16 labeled inputs, a step size of \(3\cdot10^{-4}\) that is reached after 5 steps and then decreases linearly, and weight decay 0.01. We chose this step size among \(10^{-4}\), \(3\cdot10^{-4}\), \(10^{-3}\), and \(3\cdot10^{-3}\) on inputs outside the pools. The margin is the difference of the class probabilities, with the same 20 thresholds. There are five folds instead of ten, also for the inner folds with \(\sqrt{c_{K,m}(R)}\). The test on held-out labels uses two of them, and the choice for it is made by CV with the other three. Shared folds only need the fits to all 31 unions of folds. Every partition into three folds with its own inner folds needs 18 more, and we make three repetitions. One fit takes about three seconds for TREC and five for AG News on one A100 GPU. We use 160 and 320 labels and 100 samples. The gains of the mixtures from ordered folds are measured on 500 unlabeled inputs, and all others on all of them.

\paragraph{Prompts.}
For TREC, AG News, and tweets, Qwen2.5-1.5B-Instruct answers all pool inputs with 60 prompts. They combine ten questions, such as ``Which topic does this news item belong to?'' or ``Pick the right section for this story.'', with six orders in which the classes are listed. For tweets, these are the two orders of each of the pairs negative/positive, bad/good, and unhappy/happy. The deployed model uses the first question and the first order, also for tweets. These predictions were computed with lower precision than above, which changes 2.1\% of them for TREC and 0.3\% for AG News. The deployed prompt is correct on 65.2\%, 82.9\%, and 80.1\% of the pools of TREC, AG News, and tweets, and the other prompts on 49.9\% to 69.6\%, 81.7\% to 87.2\%, and 62.9\% to 94.4\%. An update replaces the prompt for all inputs, or keeps the old one if no estimated gain is positive.

\paragraph{Patches.}
A patch stores a key and a class. The radius is set so that a key covers 10 pool inputs on average. Every input follows its nearest key if this lies within the radius. The patch takes the class that corrects most of the labeled inputs within its radius, ties going to the lowest class index. The margin is the number of these labels minus the number of labeled inputs within the radius that the old model classifies correctly, with thresholds from 1 to 5.

\paragraph{Routes.}
SPROUT \citep{carrot} contains the answers of 13 language models to prompts from general instructions, multiple-choice questions, mathematics, and reading tasks, scored by a judge model. We count an answer as correct if its score is at least 0.5. The pool is the test split of 6,633 different prompts. Topics are the 100 clusters of a spherical \(k\)-means on the bge-small embeddings of the validation split, whose scores we do not use. We take three default models. Llama-3.3-70B (84.3\% correct) is the best of the ten cheaper models, and GPT-4o-mini (82.2\%) is one of them. For these two defaults the alternatives are the other nine. For GPT-4o (86.4\%), the best of the 13 models, the alternatives are all other 12. For each topic we take the alternative with the largest net gain on the labels of this topic. Margins are as for patches.

\paragraph{Relabeling.}
We use Optdigits \citep{optdigits}, Landsat \citep{sat}, and Letter \citep{letter} with their standard training files and pools of 1,797, 2,000, and 4,000 inputs. For Letter, the first 16,000 rows are training data. An edit changes the class of a training point of a 1-nearest-neighbor (1-NN) classifier, which affects the cell of inputs nearest to it, or the class of a leaf of a fully grown decision tree. We use unscaled Euclidean distances. There are 1,159, 1,479, and 3,322 nonempty cells, with at most 8, 6, and 6 pool inputs. The trees use Gini impurity, axis-parallel midpoint splits, and no depth limit. We train on the original labels, where there is little to repair, and after replacing the labels of a random 10\% of the training inputs by uniform classes. The noisy 1-NN classifiers err on 10.9\%, 18.8\%, and 13.5\% of the pools, and the noisy trees on 24.6\%, 24.0\%, and 23.8\%.

\paragraph{Best of the pool.}
To see how often a model is confirmed without reason, we take the best of the 60 prompts of each task as the deployed one, and the best of the 13 language models for all prompts of the routing data. Then every other option loses accuracy, and the right choice is to keep the old model (Table~\ref{tab:full-rest}).

\subsection{Procedures}\label{app:procedures}
\paragraph{Sampling from a pool.}
In every sample \(n\) labeled inputs are drawn without replacement from a pool of \(N\) inputs, and gains are measured on all others. So the mean score \(G'\) of the cross-fitted model on the unlabeled inputs replaces its expectation \(G\) in \eqref{eq:cv}. We therefore divide \(\widehat V\), \(\widehat V_t\), \(\widehat V_+\) and in \eqref{eq:vf} also every \(L_{qr}\) by \(1-n/N\). Then Theorem~\ref{th:factor} and Proposition~\ref{prop:folds} still hold, where the means are also over the pool, which is a random sample from its source. Indeed, given the labeled inputs, \(G'-G\) has mean zero and a variance of \(\frac1{N-n}\) times the mean variance of the scores given the models, if every model is evaluated on its own share of the inputs. So \(\EE(\widehat G-G')^2=\EE(\widehat G-G)^2+\EE(G'-G)^2\), and the last term is \(\frac n{N-n}\EE\widehat V\), or less for repeated CV. A bound \(\EE(\widehat G-G)^2\le\EE\widehat V_\bullet\) with \(\EE\widehat V_\bullet\ge\EE\widehat V\) therefore gives \(\EE(\widehat G-G')^2\le(1+\frac n{N-n})\EE\widehat V_\bullet=\EE\widehat V_\bullet/(1-n/N)\). We assign every unlabeled input to a random fold. This adds \(\frac1{N-n}\) times the variance between the mean scores of the \(K\) models, which is small compared with the variance of the scores. The cross-fitted model predicts every unlabeled input with the update made without its fold. Theorem~\ref{th:tail}(i) holds with the same division: given a model, the difference of its mean scores in its fold and on its share of the unlabeled inputs is asymptotically normal with the variance \(\sigma^2/(m(1-n/N))\), where \(\sigma^2\) is the variance of its scores, and the rest of the proof is the same.

\paragraph{Folds.}
Unless separate inner folds are stated, nested \(1\times10\) CV has shared folds: the nine outer folds other than \(q\) are the inner folds that choose the update for fold \(q\). This takes 55 fits, those without one or two folds, and 175 fits together with those without three folds for \(\widehat V_F\) and \(\widehat V_+\). For the factor \(\sqrt{c_{K,m}(R)}\) the inner folds come from a separate random partition into ten folds, which does not depend on the outer folds, and is drawn anew for every repetition. Then the update for fold \(q\) is a function of the examples outside this fold and of independent random numbers, as Theorem~\ref{th:factor} requires. If no version has a positive estimate, the old model is kept.

\paragraph{Tests on held-out labels.}
We fit and choose on one half of the labels, by ten-fold CV within this half, and compare the numbers of corrections and new errors on the other half with an exact sign test at the level 2.5\%. Tests on one third or two thirds of the labels, on the same samples, realize 3.41 and 3.13~pp on average over the six kinds, compared with 3.50 for one half. The larger share is best for prompts (4.12~pp), and the smaller one for probes, tuned probes, adapters, and patches, by at most 0.08~pp. The exact sign test is conservative if few scores are nonzero. A \(z\)-test on the same half, which rejects if the number of corrections minus that of new errors exceeds \(1.96\) times the square root of their sum, realizes 3.77~pp and is valid only in the limit. ``Too high'' in Table~\ref{tab:confirm} refers to the interval \eqref{eq:ci} with the naive standard error of this half. For ``Final'' in Table~\ref{tab:confirm-all} the update that is made in the same way from all labels is used if this test succeeds.

\paragraph{Given options.}
For the 60 prompts and the same samples of labels we also compute lower limits for the gains of all prompts over the deployed one that hold together: the estimate from all \(n\) labels minus a multiple of its standard error, with the term \(z^2/n^2\) and the division by \(1-n/N\) as above. The multiple is the \(97.5\%\) quantile of the largest standardized error over all prompts, from 1,000 samples of a bootstrap with normal multipliers. The prompt with the highest limit is used if this limit is above zero. At least one limit is too high in 1.4\% to 3.9\% of the samples. The joint test realizes 4.94~pp, and \(10\times3\) CV 4.44~pp. Exact sign tests at the level \(2.5\%/59\) for the prompt with the largest estimate realize 4.21~pp. Such tests do not apply to updates that are fitted or tuned with the labels.

\paragraph{Ordered folds.}
For an order of the ten folds, every fold from the third on tests an update that is fitted to the folds before it, with the version that is best in CV among these. Let \(x_j\) be the scores of this version in that CV. The bets follow \eqref{eq:rate}, and the fold is skipped if no version has a positive gain in this CV. For \(v\), which we take to be at least one, we multiply the mean of the \(x_j^2\) (with one more value \(\frac12\) added) by the number of labels from \(i\) on, where a label in a later fold counts \((d/b)^4\) times if \(d\) folds come before that fold and \(b\) before the current one. So the models from more labels, which are better, get more of the bets. We use the ten rotations of one random order, in a random sequence. All ten need 335 different fits, and on average over the 187 settings 7.7 orders are used, over the six kinds 6.2. With five folds, two folds of the ten form one, and the five rotations need at most 30 fits and use 4.1 and 3.5 orders on average. For LoRA there are only five folds. A single order of five folds needs 10 fits, one of ten folds 45, and they realize 3.39 and 3.48~pp for the six kinds. The model in use is the mixture of Theorem~\ref{th:ordered}, without the models that have less than 0.001 of the largest weight. We chose the exponent \(4\) and the aim \(r/\alpha\) with ten orders on some of the samples for own features and patches. For the other four of the six kinds, the realized gain is 4.68~pp on average (4.51~pp with five folds), 4.79~pp for \(10\times3\) CV with our factor, and 3.72~pp for the held-out test.

The same test applies to random halves of the labels: an ``order'' is then a random choice of five of the ten folds, drawn independently of the labels, from which one update is made with five-fold CV, and the other five folds test it. Theorem~\ref{th:ordered} covers this as well, since every test comes after its fit and the choices are exchangeable. Five, ten, and 30 halves take at most 30, 60, and 180 fits and realize 3.95, 4.05, and 4.13~pp for the six kinds (not run for LoRA). So most of the advantage over the held-out test comes from the repetition, and the rest from the growing sets of labels within an order. Over the 183 settings without LoRA, ten ordered folds realize 0.13~pp more than 30 halves (95\% interval \([0.03,0.24]\) over the tasks). In return, the halves confirm a simpler mixture: one divided by the sum of the squared weights, the effective number of models, is 1.1 on average over the confirmed samples of the six kinds, and 6.3 for ten ordered folds.

\subsection{Further Results}\label{app:further}
\paragraph{Other intervals.}
Table~\ref{tab:intervals} compares intervals for the final model, which is fitted to all labels. It is slightly better than the cross-fitted one, so the reports are too low for it on average, and two-sided coverage suffers. With three folds this effect is stronger: for \(10\times3\) CV with our factor, the coverage for the final model is below 90\% in 19 of 187 settings, and 47.5\% in the worst one, a probe for Banking77 with 640 labels. The gain still lies below the intervals with one partition and \(\sqrt{c_{K,m}(1)}\), \(\widehat V_F\) and \(\widehat V_+\) in few samples. Over all settings with an RMSE above 0.3~pp the root of the mean of \(\widehat V_+\) is \(1.09\) to \(2.22\) times the RMSE, never below one, as Proposition~\ref{prop:folds} states. \citet{bbc} correct the estimate that made the choice by the bootstrap: they choose on a bootstrap sample of the out-of-fold scores, evaluate the choice on the labels that this sample misses, and take the quantiles over the samples, here 500. This needs no further fits, but confirms fewer gains than \(\widehat V_F\). \citet{bht} estimate the error of CV from nested folds, and correct its bias toward smaller samples. We apply their procedure to the first 200 samples of each setting, with 50 random partitions into ten folds. Since the choice of the threshold belongs to the learner that is evaluated, this needs 8,750 fits. The gain lies below their interval in up to 17.5\% of the samples, for Banking77 with 80 labels. There, few scores are nonzero, and the term \(z^2/n^2\) protects our intervals. With the same term in their interval the share is at most 3.0\%.
\begin{table}[ht]
\centering
\caption{Intervals for the gain of the final model: how often it lies above zero (``confirmed''), how often the gain lies below it (nominal 2.5\%), and coverage (nominal 95\%), in percent. All nested rows use \(1\times10\) CV. Means over the settings and the worst one.}\label{tab:intervals}
\footnotesize\setlength{\tabcolsep}{4pt}
\begin{tabular}{@{}lrrrrrrrrrr@{}}
\toprule
&\multicolumn{5}{c}{Probe with chosen changes}&\multicolumn{5}{c}{Prompts}\\
\cmidrule(lr){2-6}\cmidrule(l){7-11}
&&\multicolumn{2}{c}{Too high}&\multicolumn{2}{c}{Coverage}&&\multicolumn{2}{c}{Too high}&\multicolumn{2}{c}{Coverage}\\
\cmidrule(lr){3-4}\cmidrule(lr){5-6}\cmidrule(lr){8-9}\cmidrule(l){10-11}
Interval&Confirmed&mean&worst&mean&worst&Confirmed&mean&worst&mean&worst\\
\midrule
Estimate that chose, naive & $63.0$ & $3.1$ & $4.7$ & $95.5$ & $90.1$ & $71.6$ & $6.8$ & $14.9$ & $92.9$ & $85.1$ \\
Nested, naive, \(z^2/n^2\) omitted & $58.7$ & $3.0$ & $7.8$ & $88.8$ & $74.1$ & $56.7$ & $3.8$ & $7.9$ & $89.9$ & $83.2$ \\
Nested, naive & $56.0$ & $1.9$ & $3.3$ & $92.7$ & $78.4$ & $53.3$ & $3.0$ & $5.6$ & $92.2$ & $88.2$ \\
Nested, corrected \(t\)-test & $40.8$ & $0.4$ & $0.9$ & $98.0$ & $92.1$ & $34.0$ & $0.6$ & $1.1$ & $98.0$ & $96.3$ \\
Nested, \(\widehat V_F\) & $51.8$ & $1.0$ & $1.4$ & $95.7$ & $88.3$ & $44.3$ & $1.6$ & $2.5$ & $94.7$ & $92.8$ \\
Nested, \(\widehat V_+\) & $38.4$ & $0.1$ & $0.6$ & $99.7$ & $98.9$ & $41.4$ & $1.7$ & $3.0$ & $97.9$ & $97.0$ \\
Nested, \(\sqrt{c_{K,m}(1)}\) & $27.9$ & $0.0$ & $0.3$ & $99.7$ & $97.2$ & $20.6$ & $0.0$ & $0.0$ & $100.0$ & $99.8$ \\
Bootstrap bias correction & $45.6$ & $0.8$ & $2.2$ & $94.5$ & $88.3$ & $34.5$ & $0.3$ & $0.6$ & $97.8$ & $96.9$ \\
\citet{bht} & $56.5$ & $2.8$ & $17.5$ & $93.3$ & $82.5$ & --- & --- & --- & --- & --- \\
\quad with \(z^2/n^2\) & $53.7$ & $1.2$ & $3.0$ & $95.8$ & $90.0$ & --- & --- & --- & --- & --- \\
\bottomrule
\end{tabular}
\end{table}

\paragraph{The cost of choosing.}
Nested CV also shows whether there was too much to choose from. CV is unbiased, and the largest estimate \(\widehat G_{\max}\) of all versions, which makes the choice, is on average at least the gain of the best fixed version. So on average the choice has cost at most the difference between \(\widehat G_{\max}\) and the report of nested CV, for any update. In our experiments this difference is 1.11~pp on average. The actual loss against the best fixed version is \(-0.22\)~pp, because the choice adapts to the labels.

\subsection{Complete Results}\label{app:complete}
Table~\ref{tab:confirm-all} is Table~\ref{tab:confirm} with more methods; \(\widehat V_+\) is from Proposition~\ref{prop:folds}. For \(10\times3\) CV with our factor, the interval is too high in \(0.29\%\) of all 137,800 samples. Table~\ref{tab:labels} has the means for each number of labels. With 80 labels only large gains can be confirmed, because the term \(z^2/n^2\) in \eqref{eq:ci} makes the half-width at least \(3.8/n\), or 4.8~pp.
\begin{table}[t!]
\centering
\caption{Table~\ref{tab:confirm} with all methods. The model in use is the tested one (for CV, the cross-fitted model), and in the column ``Final'' the one that is fitted to all labels. ``Mean'' and ``Final'' are over the six kinds of updates without LoRA.}\label{tab:confirm-all}
\footnotesize\setlength{\tabcolsep}{2pt}
\begin{tabular}{@{}lrlrrrrrrrrrrr@{}}
\toprule
&&&\multicolumn{7}{c}{Update}&\multicolumn{2}{c}{Six kinds}&\multicolumn{2}{c}{Too high}\\
\cmidrule(lr){4-10}\cmidrule(lr){11-12}\cmidrule(l){13-14}
Method&Fits&Guarantee&Probe&Tuned&Own&Adapter&LoRA&Prompts&Patches&Mean&Final&worst (\%)&too often\\
\midrule
\multicolumn{14}{@{}l}{\emph{Exact in finite samples}}\\
\enspace Held-out test & 11 & exact & $3.20$ & $3.40$ & $5.64$ & $4.54$ & $10.39$ & $3.76$ & $0.43$ & $3.50$ & $4.13$ & $2.5$ & 0 of 187 \\
\enspace Ordered folds, five & 30 & exact & $4.07$ & $4.32$ & $6.56$ & $5.45$ & $10.96$ & $4.19$ & $0.58$ & $4.19$ & $4.88$ & $2.0$ & 0 of 187 \\
\enspace Ordered folds, ten & 335 & exact & $4.23$ & $4.49$ & $6.76$ & $5.64$ & $10.96$ & $4.34$ & $0.63$ & $4.35$ & $5.04$ & $2.0$ & 0 of 187 \\
\enspace One order of five folds & 10 & exact & $3.22$ & $3.42$ & $5.55$ & $4.49$ & $9.61$ & $3.22$ & $0.46$ & $3.39$ & $3.98$ & $1.0$ & 0 of 187 \\
\enspace Five random halves & 30 & exact & $3.70$ & $4.02$ & $6.22$ & $5.08$ & --- & $4.20$ & $0.49$ & $3.95$ & $4.71$ & $1.5$ & 0 of 183 \\
\enspace Thirty random halves & 180 & exact & $3.92$ & $4.22$ & $6.43$ & $5.35$ & --- & $4.33$ & $0.52$ & $4.13$ & $4.95$ & $2.0$ & 0 of 183 \\
\addlinespace[2pt]\multicolumn{14}{@{}l}{\emph{CV without a choice, all changes are kept}}\\
\enspace \(1\times10\), naive & 10 & --- & $4.12$ & --- & $8.43$ & $7.03$ & $12.31$ & --- & $0.99$ & --- & --- & $7.0$ & 20 of 127 \\
\enspace \(10\times3\), \(\sqrt{c}\) & 30 & MSE & $3.23$ & --- & $7.19$ & $5.70$ & $11.50$ & --- & $0.66$ & --- & --- & $1.5$ & 0 of 127 \\
\addlinespace[2pt]\multicolumn{14}{@{}l}{\emph{Nested CV, \(1\times10\)}}\\
\enspace Always used, no test & 55 & --- & $6.69$ & $7.22$ & $9.83$ & $8.67$ & $13.27$ & $6.57$ & $1.54$ & $6.75$ & $7.01$ & --- & --- \\
\enspace Estimate that chose, naive & 10 & --- & $6.08$ & $6.69$ & $8.90$ & $7.87$ & $12.81$ & $5.79$ & $1.14$ & $6.08$ & $6.08$ & $17.4$ & 58 of 187 \\
\enspace Naive & 55 & --- & $5.43$ & $5.86$ & $8.37$ & $7.19$ & $12.25$ & $4.99$ & $1.01$ & $5.48$ & $5.63$ & $6.4$ & 22 of 187 \\
\enspace Corrected \(t\)-test & 55 & --- & $4.32$ & $4.67$ & $6.94$ & $5.85$ & $10.14$ & $3.77$ & $0.78$ & $4.39$ & $4.50$ & $2.4$ & 0 of 187 \\
\enspace \(\widehat V_+\) & 175 & MSE & $4.19$ & $4.35$ & $7.13$ & $5.55$ & $11.00$ & $4.42$ & $0.81$ & $4.41$ & $4.51$ & $3.0$ & 0 of 187 \\
\enspace \(\sqrt{c}\), separate inner folds & 110 & MSE & $3.29$ & $3.61$ & $5.58$ & $4.62$ & --- & $2.74$ & $0.60$ & $3.41$ & $3.49$ & $0.5$ & 0 of 183 \\
\addlinespace[2pt]\multicolumn{14}{@{}l}{\emph{Nested CV with separate inner folds and few folds}}\\
\enspace \(1\times3\), \(\sqrt{c}\) & 33 & MSE & $3.94$ & $4.26$ & $6.65$ & $5.44$ & $11.07$ & $4.02$ & $0.59$ & $4.15$ & $4.58$ & $1.5$ & 0 of 187 \\
\enspace \(10\times3\), naive & 330 & --- & $4.57$ & $4.84$ & $7.49$ & $6.29$ & $11.80$ & $4.82$ & $0.71$ & $4.79$ & $5.33$ & $2.6$ & 0 of 187 \\
\enspace \(10\times3\), corrected \(t\)-test & 330 & --- & $4.36$ & $4.60$ & $7.29$ & $6.00$ & $11.04$ & $4.63$ & $0.66$ & $4.59$ & $5.09$ & $2.5$ & 0 of 187 \\
\enspace \(10\times3\), \(\sqrt{c}\) & 330 & MSE & $4.30$ & $4.52$ & $7.11$ & $5.92$ & $11.33$ & $4.44$ & $0.64$ & $4.49$ & $4.98$ & $1.6$ & 0 of 187 \\
\enspace \(10\times3\), for every learner & 330 & limit & $2.56$ & $3.00$ & $4.96$ & $3.83$ & $10.34$ & $2.73$ & $0.45$ & $2.92$ & $3.19$ & $0.1$ & 0 of 187 \\
\enspace \(10\times5\), corrected \(t\)-test & 550 & --- & $4.95$ & $5.21$ & $7.88$ & $6.65$ & --- & $4.80$ & $0.86$ & $5.06$ & $5.36$ & $3.3$ & 0 of 183 \\
\enspace \(10\times5\), \(\sqrt{c}\) & 550 & MSE & $4.31$ & $4.56$ & $7.03$ & $5.89$ & --- & $3.96$ & $0.70$ & $4.41$ & $4.66$ & $1.0$ & 0 of 183 \\
\bottomrule
\end{tabular}
\end{table}

\begin{table}[t!]
\centering
\caption{Realized gain (pp) of the tested model and of the final model, which is fitted to all labels, and the share of samples in which a gain is confirmed (\%), for \(n=80\) to 640 labels. Means over the six updates other than LoRA in Table~\ref{tab:confirm} and their tasks. The first three rows are exact tests, the others use nested CV.}\label{tab:labels}
\footnotesize\setlength{\tabcolsep}{4.5pt}
\begin{tabular}{@{}lrrrrrrrrrrrr@{}}
\toprule
&\multicolumn{4}{c}{Tested model}&\multicolumn{4}{c}{Final model}&\multicolumn{4}{c}{Gain confirmed (\%)}\\
\cmidrule(lr){2-5}\cmidrule(lr){6-9}\cmidrule(l){10-13}
Method&80&160&320&640&80&160&320&640&80&160&320&640\\
\midrule
Held-out test & $0.44$ & $1.89$ & $4.43$ & $7.22$ & $0.50$ & $2.24$ & $5.24$ & $8.54$ & $4.3$ & $18.1$ & $43.5$ & $73.4$ \\
Ordered folds, five & $0.69$ & $2.78$ & $5.50$ & $7.81$ & $0.77$ & $3.19$ & $6.39$ & $9.16$ & $6.5$ & $26.2$ & $57.5$ & $83.2$ \\
Ordered folds, ten & $0.84$ & $3.02$ & $5.68$ & $7.85$ & $0.94$ & $3.45$ & $6.55$ & $9.22$ & $8.0$ & $29.0$ & $60.0$ & $84.3$ \\
\(1\times10\), corrected \(t\)-test & $0.65$ & $2.69$ & $5.66$ & $8.57$ & $0.66$ & $2.75$ & $5.80$ & $8.78$ & $5.9$ & $22.3$ & $49.3$ & $75.1$ \\
\(10\times3\), corrected \(t\)-test & $1.07$ & $3.18$ & $5.84$ & $8.27$ & $1.18$ & $3.54$ & $6.51$ & $9.14$ & $10.3$ & $30.1$ & $59.4$ & $82.7$ \\
\(10\times3\), \(\sqrt{c}\) & $0.89$ & $3.04$ & $5.76$ & $8.27$ & $0.98$ & $3.38$ & $6.41$ & $9.15$ & $8.1$ & $27.7$ & $57.3$ & $82.2$ \\
\(10\times5\), corrected \(t\)-test & $1.34$ & $3.69$ & $6.42$ & $8.78$ & $1.42$ & $3.92$ & $6.82$ & $9.27$ & $12.6$ & $35.6$ & $64.8$ & $85.5$ \\
\(10\times5\), within-fold version & $1.16$ & $3.50$ & $6.31$ & $8.73$ & $1.22$ & $3.71$ & $6.70$ & $9.21$ & $10.5$ & $32.1$ & $62.2$ & $83.8$ \\
\(10\times5\), \(\sqrt{c}\) & $0.61$ & $2.76$ & $5.73$ & $8.53$ & $0.65$ & $2.91$ & $6.07$ & $9.00$ & $5.1$ & $21.9$ & $50.9$ & $78.4$ \\
\bottomrule
\end{tabular}
\end{table}

Tables~\ref{tab:full-probe} to~\ref{tab:full-rest} have one row for each setting. The columns ``Always used'' give the mean real gains of keeping all changes, of the cross-fitted model of nested \(1\times10\) CV, and of the final model with the chosen changes. Then follows the RMSE divided by the naive standard error for nested CV with one partition into ten folds, and with ten repetitions of three and of five folds, if the RMSE is above 0.3~pp. The ratio is at most \(1.74\) with shared folds and \(1.68\) with separate inner folds. For the latter, the medians are \(1.04\) to \(1.09\) for probes and adapters, \(1.16\) for prompts, \(1.20\) for patches, and \(1.35\) to \(1.43\) for the other kinds. Below 0.3~pp, errors are too rare to estimate the ratio. The same threshold applies to Figure~\ref{fig:main}a and all ratios in the text, whose standard errors are at most 0.14. A setting counts as ``too often'' if the share is above 3.6\%, 4.3\%, 5.1\%, and 6.1\% for 1,000, 400, 200, and 100 samples. The other columns are as in Table~\ref{tab:confirm}, with the held-out test (``half''), ten ordered folds (``ord.''), the naive standard error (``naive''), the corrected \(t\)-test (``\(t\)''), and the factor \(\sqrt{c_{K,m}(R)}\) (``\(c\)'').
\makeatletter\setlength{\@fptop}{0pt}\makeatother
\newcommand{\conhead}{%
\toprule
&&&\multicolumn{3}{c}{Always used}&\multicolumn{3}{c}{RMSE/naive}&\multicolumn{8}{c}{Used if confirmed}&\multicolumn{4}{c}{Too high (\%)}\\
\cmidrule(lr){4-6}\cmidrule(lr){7-9}\cmidrule(lr){10-17}\cmidrule(l){18-21}
&&&&&&&&&&&\multicolumn{2}{c}{\(1{\times}10\)}&\multicolumn{2}{c}{\(10{\times}3\)}&\multicolumn{2}{c}{\(10{\times}5\)}&\multicolumn{2}{c}{\(1{\times}10\)}&\(10{\times}3\)&\(10{\times}5\)\\
Update&Task&\(n\)&all&cross&final&\(1{\times}10\)&\(10{\times}3\)&\(10{\times}5\)&half&ord.&naive&\(t\)&\(t\)&\(c\)&\(t\)&\(c\)&naive&\(t\)&\(c\)&\(c\)\\
\midrule}
\newcommand{\contab}[3]{\begin{table}[p]
\centering
\caption{#1}\label{tab:#2}
\fontsize{7.6}{8.7}\selectfont\setlength{\tabcolsep}{2pt}
\begin{tabular}{@{}ll@{\hspace{5pt}}lrrr@{\hspace{5pt}}rrr@{\hspace{5pt}}rrrrrrrr@{\hspace{5pt}}rrrr@{}}
\conhead
#3\bottomrule
\end{tabular}
\end{table}}
\contab{Complete results for probes: with thresholds (``Probe'', 1,000 samples), with a tuned penalty and pull (``Tuned'', 200), with a tuned penalty and thresholds but no pull (``Penalty'', 200), and on the last hidden states of the deployed models (``Own'', 400).}{full-probe}{Probe & Banking77 & 80 & $-33.9$ & $-0.4$ & $-0.3$ & $1.37$ & $0.63$ & $0.82$ & $0.0$ & $0.0$ & $0.0$ & $0.0$ & $0.0$ & $0.0$ & $0.0$ & $0.0$ & $1.0$ & $0.2$ & $0.0$ & $0.0$ \\
 &  & 160 & $-22.1$ & $-0.2$ & $-0.1$ & $1.37$ & $0.64$ & $0.85$ & $0.0$ & $0.0$ & $0.0$ & $0.0$ & $0.0$ & $0.0$ & $0.0$ & $0.0$ & $2.0$ & $0.7$ & $0.0$ & $0.0$ \\
 &  & 320 & $-8.2$ & $2.0$ & $2.8$ & $1.26$ & $0.78$ & $0.94$ & $0.0$ & $0.1$ & $0.5$ & $0.2$ & $0.0$ & $0.0$ & $0.1$ & $0.0$ & $4.1$ & $1.5$ & $0.1$ & $0.1$ \\
 &  & 640 & $4.0$ & $7.8$ & $8.7$ & $1.12$ & $0.87$ & $0.95$ & $1.6$ & $4.9$ & $7.8$ & $7.1$ & $4.4$ & $4.9$ & $6.8$ & $6.6$ & $3.3$ & $0.6$ & $0.4$ & $0.3$ \\
 & TREC & 80 & $-0.8$ & $3.6$ & $4.4$ & $1.18$ & $0.83$ & $0.95$ & $0.0$ & $0.0$ & $0.4$ & $0.1$ & $0.0$ & $0.0$ & $0.0$ & $0.0$ & $2.4$ & $0.3$ & $0.3$ & $0.1$ \\
 &  & 160 & $7.0$ & $8.8$ & $9.5$ & $1.08$ & $0.87$ & $0.94$ & $0.7$ & $2.7$ & $5.8$ & $2.5$ & $2.0$ & $1.8$ & $4.0$ & $1.6$ & $2.7$ & $0.5$ & $0.4$ & $0.2$ \\
 &  & 320 & $12.0$ & $13.0$ & $13.6$ & $1.10$ & $0.97$ & $1.01$ & $6.9$ & $10.5$ & $13.0$ & $11.5$ & $11.0$ & $11.2$ & $12.4$ & $11.9$ & $3.8$ & $0.6$ & $0.8$ & $0.1$ \\
 &  & 640 & $15.3$ & $16.2$ & $16.6$ & $1.05$ & $0.95$ & $0.98$ & $13.5$ & $13.7$ & $16.2$ & $16.2$ & $15.0$ & $15.0$ & $15.8$ & $15.8$ & $2.6$ & $0.6$ & $0.9$ & $0.0$ \\
 & AG News & 80 & $0.3$ & $1.7$ & $2.0$ & $1.13$ & $0.79$ & $0.89$ & $0.0$ & $0.0$ & $0.1$ & $0.0$ & $0.0$ & $0.0$ & $0.0$ & $0.0$ & $1.2$ & $0.2$ & $0.1$ & $0.1$ \\
 &  & 160 & $3.2$ & $3.5$ & $3.7$ & $1.08$ & $0.88$ & $0.93$ & $0.1$ & $0.3$ & $0.8$ & $0.2$ & $0.2$ & $0.1$ & $0.4$ & $0.0$ & $1.3$ & $0.2$ & $0.3$ & $0.0$ \\
 &  & 320 & $4.6$ & $4.6$ & $4.7$ & $1.05$ & $0.89$ & $0.93$ & $1.0$ & $1.9$ & $3.0$ & $1.1$ & $1.9$ & $1.6$ & $2.5$ & $0.9$ & $1.7$ & $0.3$ & $0.0$ & $0.0$ \\
 &  & 640 & $5.3$ & $5.3$ & $5.4$ & $1.02$ & $0.93$ & $0.94$ & $3.4$ & $4.7$ & $5.1$ & $3.6$ & $4.7$ & $4.7$ & $5.0$ & $4.2$ & $1.9$ & $0.5$ & $0.2$ & $0.0$ \\
 & Tweets & 80 & $8.7$ & $8.4$ & $8.8$ & $1.09$ & $0.94$ & $0.99$ & $0.6$ & $1.0$ & $2.8$ & $0.8$ & $1.3$ & $0.8$ & $1.8$ & $0.5$ & $1.9$ & $0.4$ & $0.3$ & $0.1$ \\
 &  & 160 & $10.0$ & $10.1$ & $10.3$ & $1.05$ & $0.96$ & $0.99$ & $3.7$ & $6.4$ & $8.7$ & $4.7$ & $7.2$ & $6.8$ & $7.9$ & $5.2$ & $2.4$ & $0.2$ & $0.7$ & $0.1$ \\
 &  & 320 & $10.8$ & $11.0$ & $11.1$ & $1.02$ & $0.95$ & $0.96$ & $8.7$ & $10.4$ & $11.0$ & $9.6$ & $10.7$ & $10.6$ & $10.9$ & $10.7$ & $1.6$ & $0.2$ & $0.3$ & $0.0$ \\
 &  & 640 & $11.3$ & $11.6$ & $11.7$ & $1.01$ & $0.96$ & $0.97$ & $11.1$ & $11.2$ & $11.6$ & $11.6$ & $11.4$ & $11.4$ & $11.5$ & $11.5$ & $2.6$ & $0.6$ & $0.9$ & $0.0$ \\
\midrule
Tuned & Banking77 & 80 & --- & $-0.2$ & $-0.1$ & $1.26$ & $0.65$ & $0.84$ & $0.0$ & $0.0$ & $0.0$ & $0.0$ & $0.0$ & $0.0$ & $0.0$ & $0.0$ & $1.0$ & $0.0$ & $0.0$ & $0.0$ \\
 &  & 160 & --- & $1.4$ & $1.7$ & $1.43$ & $1.02$ & $1.18$ & $0.0$ & $0.0$ & $0.1$ & $0.0$ & $0.0$ & $0.0$ & $0.0$ & $0.0$ & $4.0$ & $0.5$ & $0.5$ & $0.5$ \\
 &  & 320 & --- & $5.6$ & $6.5$ & $1.19$ & $0.87$ & $0.98$ & $0.3$ & $1.7$ & $4.4$ & $2.3$ & $0.8$ & $1.0$ & $2.4$ & $1.2$ & $3.0$ & $1.0$ & $0.0$ & $0.5$ \\
 &  & 640 & --- & $11.2$ & $12.0$ & $1.13$ & $0.87$ & $0.92$ & $5.5$ & $7.5$ & $11.2$ & $11.2$ & $8.8$ & $8.8$ & $10.3$ & $10.3$ & $2.5$ & $1.5$ & $0.5$ & $0.0$ \\
 & TREC & 80 & --- & $4.4$ & $5.3$ & $1.16$ & $0.84$ & $0.94$ & $0.0$ & $0.1$ & $0.6$ & $0.1$ & $0.0$ & $0.0$ & $0.1$ & $0.0$ & $2.0$ & $1.0$ & $0.0$ & $0.0$ \\
 &  & 160 & --- & $9.2$ & $9.8$ & $1.09$ & $0.82$ & $0.87$ & $0.7$ & $2.9$ & $6.3$ & $2.6$ & $1.9$ & $1.9$ & $3.9$ & $1.6$ & $2.5$ & $1.0$ & $0.0$ & $0.0$ \\
 &  & 320 & --- & $13.5$ & $14.0$ & $1.09$ & $0.97$ & $1.01$ & $7.0$ & $11.0$ & $13.4$ & $12.3$ & $11.4$ & $11.5$ & $12.7$ & $12.5$ & $3.5$ & $1.0$ & $0.5$ & $0.0$ \\
 &  & 640 & --- & $16.6$ & $16.9$ & $1.05$ & $0.94$ & $0.97$ & $14.0$ & $14.1$ & $16.6$ & $16.6$ & $15.3$ & $15.3$ & $16.1$ & $16.1$ & $3.0$ & $1.0$ & $1.0$ & $0.0$ \\
 & AG News & 80 & --- & $1.4$ & $1.7$ & $1.22$ & $0.88$ & $0.96$ & $0.0$ & $0.0$ & $0.1$ & $0.0$ & $0.0$ & $0.0$ & $0.0$ & $0.0$ & $2.0$ & $0.5$ & $0.0$ & $0.0$ \\
 &  & 160 & --- & $2.9$ & $3.2$ & $1.10$ & $0.92$ & $0.97$ & $0.1$ & $0.2$ & $0.5$ & $0.1$ & $0.1$ & $0.1$ & $0.2$ & $0.0$ & $2.0$ & $0.0$ & $0.0$ & $0.0$ \\
 &  & 320 & --- & $4.4$ & $4.6$ & $1.06$ & $0.89$ & $0.92$ & $0.8$ & $1.9$ & $2.8$ & $1.0$ & $1.6$ & $1.2$ & $2.1$ & $0.7$ & $1.0$ & $0.0$ & $0.0$ & $0.0$ \\
 &  & 640 & --- & $5.3$ & $5.4$ & $0.99$ & $0.89$ & $0.92$ & $3.1$ & $4.6$ & $5.1$ & $3.5$ & $4.5$ & $4.6$ & $5.0$ & $4.3$ & $0.0$ & $0.5$ & $0.0$ & $0.0$ \\
 & Tweets & 80 & --- & $8.2$ & $8.4$ & $1.13$ & $0.99$ & $1.04$ & $0.6$ & $1.1$ & $2.5$ & $0.9$ & $1.5$ & $1.0$ & $1.8$ & $0.5$ & $1.0$ & $1.0$ & $0.5$ & $0.5$ \\
 &  & 160 & --- & $9.6$ & $9.6$ & $1.12$ & $1.00$ & $1.04$ & $3.3$ & $5.8$ & $8.3$ & $3.8$ & $6.1$ & $5.7$ & $7.0$ & $4.3$ & $4.0$ & $0.0$ & $0.5$ & $0.0$ \\
 &  & 320 & --- & $10.7$ & $10.7$ & $0.91$ & $0.81$ & $0.85$ & $8.0$ & $10.2$ & $10.6$ & $9.0$ & $10.3$ & $10.2$ & $10.5$ & $10.3$ & $0.5$ & $1.0$ & $0.0$ & $0.0$ \\
 &  & 640 & --- & $11.4$ & $11.5$ & $0.91$ & $0.89$ & $0.91$ & $10.9$ & $10.9$ & $11.4$ & $11.3$ & $11.1$ & $11.1$ & $11.3$ & $11.3$ & $1.0$ & $0.0$ & $0.0$ & $0.0$ \\
\midrule
Penalty & Banking77 & 80 & --- & $-0.6$ & $-0.5$ & $1.44$ & $0.79$ & $1.03$ & $0.0$ & $0.0$ & $0.0$ & $0.0$ & $0.0$ & $0.0$ & $0.0$ & $0.0$ & $3.0$ & $1.0$ & $0.0$ & $0.0$ \\
 &  & 160 & --- & $0.8$ & $1.3$ & $1.40$ & $0.81$ & $1.04$ & $0.0$ & $0.0$ & $0.0$ & $0.0$ & $0.0$ & $0.0$ & $0.0$ & $0.0$ & $2.0$ & $0.0$ & $0.5$ & $1.0$ \\
 &  & 320 & --- & $4.8$ & $5.7$ & $1.23$ & $0.81$ & $0.94$ & $0.1$ & $1.2$ & $3.5$ & $1.6$ & $0.3$ & $0.3$ & $1.5$ & $0.6$ & $4.0$ & $0.5$ & $0.0$ & $0.0$ \\
 &  & 640 & --- & $10.6$ & $11.4$ & $1.12$ & $0.83$ & $0.90$ & $4.7$ & $6.9$ & $10.6$ & $10.4$ & $8.1$ & $8.1$ & $9.7$ & $9.7$ & $2.5$ & $0.5$ & $0.0$ & $0.0$ \\
 & TREC & 80 & --- & $4.6$ & $5.2$ & $1.13$ & $0.84$ & $0.93$ & $0.0$ & $0.1$ & $0.5$ & $0.1$ & $0.0$ & $0.0$ & $0.1$ & $0.0$ & $2.0$ & $1.0$ & $0.0$ & $0.5$ \\
 &  & 160 & --- & $8.7$ & $9.6$ & $1.04$ & $0.81$ & $0.87$ & $0.8$ & $2.4$ & $5.6$ & $2.0$ & $2.0$ & $1.7$ & $3.7$ & $1.4$ & $1.5$ & $0.0$ & $0.0$ & $0.0$ \\
 &  & 320 & --- & $12.9$ & $13.5$ & $1.10$ & $0.96$ & $0.99$ & $6.4$ & $10.4$ & $12.8$ & $11.1$ & $10.7$ & $11.0$ & $12.2$ & $11.7$ & $2.5$ & $1.0$ & $0.0$ & $0.0$ \\
 &  & 640 & --- & $16.1$ & $16.5$ & $1.02$ & $0.92$ & $0.94$ & $13.4$ & $13.6$ & $16.1$ & $16.1$ & $14.8$ & $14.8$ & $15.6$ & $15.6$ & $2.0$ & $0.0$ & $1.0$ & $0.0$ \\
 & AG News & 80 & --- & $1.7$ & $1.8$ & $1.20$ & $0.87$ & $0.92$ & $0.0$ & $0.0$ & $0.1$ & $0.1$ & $0.0$ & $0.0$ & $0.0$ & $0.0$ & $1.0$ & $0.5$ & $0.0$ & $0.0$ \\
 &  & 160 & --- & $2.8$ & $3.0$ & $1.08$ & $0.89$ & $0.96$ & $0.1$ & $0.1$ & $0.4$ & $0.1$ & $0.2$ & $0.1$ & $0.3$ & $0.0$ & $1.5$ & $0.5$ & $0.0$ & $0.0$ \\
 &  & 320 & --- & $4.3$ & $4.5$ & $1.05$ & $0.87$ & $0.90$ & $0.7$ & $1.6$ & $2.6$ & $0.9$ & $1.5$ & $1.1$ & $2.0$ & $0.7$ & $1.5$ & $0.0$ & $0.0$ & $0.0$ \\
 &  & 640 & --- & $5.2$ & $5.3$ & $1.01$ & $0.88$ & $0.93$ & $2.9$ & $4.5$ & $5.0$ & $3.6$ & $4.5$ & $4.6$ & $4.9$ & $4.0$ & $1.0$ & $0.0$ & $0.5$ & $0.0$ \\
 & Tweets & 80 & --- & $8.2$ & $8.4$ & $1.09$ & $0.99$ & $1.01$ & $0.5$ & $1.2$ & $2.5$ & $1.0$ & $1.7$ & $1.2$ & $1.9$ & $0.5$ & $1.5$ & $0.0$ & $0.5$ & $0.0$ \\
 &  & 160 & --- & $9.5$ & $9.6$ & $1.12$ & $0.99$ & $1.02$ & $4.0$ & $6.0$ & $7.8$ & $4.0$ & $6.5$ & $6.0$ & $7.3$ & $4.4$ & $4.0$ & $0.0$ & $0.5$ & $0.0$ \\
 &  & 320 & --- & $10.7$ & $10.8$ & $0.93$ & $0.83$ & $0.86$ & $8.3$ & $10.1$ & $10.7$ & $9.0$ & $10.3$ & $10.3$ & $10.6$ & $10.4$ & $0.5$ & $0.0$ & $0.0$ & $0.0$ \\
 &  & 640 & --- & $11.4$ & $11.5$ & $0.94$ & $0.89$ & $0.91$ & $10.9$ & $10.9$ & $11.4$ & $11.4$ & $11.2$ & $11.2$ & $11.3$ & $11.3$ & $1.0$ & $0.0$ & $0.0$ & $0.0$ \\
\midrule
Own & TREC & 80 & $14.2$ & $12.9$ & $13.6$ & $1.10$ & $0.95$ & $1.00$ & $1.1$ & $3.5$ & $8.0$ & $2.8$ & $3.8$ & $3.2$ & $6.1$ & $3.0$ & $2.0$ & $0.2$ & $0.2$ & $0.0$ \\
 &  & 160 & $18.2$ & $17.4$ & $17.9$ & $1.00$ & $0.93$ & $0.95$ & $9.2$ & $14.3$ & $17.4$ & $15.5$ & $15.3$ & $15.3$ & $16.5$ & $16.0$ & $1.5$ & $0.5$ & $0.5$ & $0.2$ \\
 &  & 320 & $21.2$ & $20.6$ & $21.0$ & $1.08$ & $1.01$ & $1.04$ & $17.6$ & $18.2$ & $20.6$ & $20.6$ & $19.3$ & $19.3$ & $20.1$ & $20.1$ & $1.5$ & $0.5$ & $0.5$ & $0.0$ \\
 &  & 640 & $23.2$ & $22.9$ & $23.1$ & $1.08$ & $1.04$ & $1.04$ & $21.0$ & $20.6$ & $22.9$ & $22.9$ & $22.0$ & $22.0$ & $22.5$ & $22.5$ & $2.2$ & $0.5$ & $1.0$ & $0.0$ \\
 & AG News & 80 & $5.5$ & $5.0$ & $5.1$ & $1.01$ & $0.90$ & $0.92$ & $0.1$ & $0.2$ & $0.9$ & $0.2$ & $0.5$ & $0.2$ & $0.6$ & $0.0$ & $0.2$ & $0.0$ & $0.0$ & $0.0$ \\
 &  & 160 & $6.1$ & $5.8$ & $5.8$ & $1.03$ & $0.94$ & $0.96$ & $1.0$ & $1.7$ & $3.1$ & $1.0$ & $2.0$ & $1.7$ & $2.5$ & $0.8$ & $0.5$ & $0.2$ & $0.2$ & $0.0$ \\
 &  & 320 & $6.6$ & $6.4$ & $6.5$ & $1.00$ & $0.93$ & $0.95$ & $3.5$ & $5.1$ & $5.9$ & $3.3$ & $5.4$ & $5.2$ & $5.7$ & $4.3$ & $1.0$ & $0.0$ & $0.0$ & $0.0$ \\
 &  & 640 & $7.1$ & $6.9$ & $7.0$ & $1.03$ & $0.96$ & $0.98$ & $6.1$ & $6.6$ & $6.9$ & $6.5$ & $6.7$ & $6.7$ & $6.8$ & $6.8$ & $3.8$ & $0.2$ & $0.5$ & $0.0$ \\
 & Tweets & 80 & $3.5$ & $2.6$ & $2.9$ & $1.10$ & $0.91$ & $0.96$ & $0.0$ & $0.0$ & $0.3$ & $0.1$ & $0.1$ & $0.1$ & $0.2$ & $0.0$ & $0.2$ & $0.0$ & $0.0$ & $0.0$ \\
 &  & 160 & $5.0$ & $4.5$ & $4.7$ & $1.04$ & $0.89$ & $0.94$ & $0.3$ & $0.7$ & $2.1$ & $0.7$ & $1.2$ & $0.9$ & $1.7$ & $0.5$ & $1.5$ & $0.0$ & $0.2$ & $0.0$ \\
 &  & 320 & $6.3$ & $5.9$ & $6.1$ & $1.06$ & $0.94$ & $0.99$ & $2.1$ & $3.7$ & $5.3$ & $3.1$ & $4.5$ & $4.1$ & $4.9$ & $3.4$ & $2.5$ & $0.8$ & $0.5$ & $0.0$ \\
 &  & 640 & $7.4$ & $7.1$ & $7.3$ & $1.00$ & $0.90$ & $0.93$ & $5.8$ & $6.3$ & $7.1$ & $6.6$ & $6.6$ & $6.6$ & $6.9$ & $6.9$ & $1.0$ & $0.2$ & $0.2$ & $0.0$ \\
}
\contab{Complete results for adapters (200 samples), fine-tuning (LoRA, five folds instead of ten and three repetitions instead of ten, 100 samples), prompts, patches, and routes (1,000 samples).}{full-other}{Adapter & Banking77 & 80 & $0.2$ & $1.5$ & $1.9$ & $1.28$ & $0.88$ & $1.01$ & $0.0$ & $0.0$ & $0.1$ & $0.0$ & $0.0$ & $0.0$ & $0.0$ & $0.0$ & $2.5$ & $0.0$ & $0.5$ & $0.0$ \\
 &  & 160 & $4.9$ & $5.0$ & $5.6$ & $1.22$ & $0.95$ & $1.02$ & $0.1$ & $0.5$ & $1.7$ & $0.5$ & $0.3$ & $0.2$ & $0.8$ & $0.2$ & $5.5$ & $1.0$ & $1.0$ & $0.5$ \\
 &  & 320 & $10.9$ & $10.1$ & $10.9$ & $1.12$ & $0.92$ & $0.98$ & $3.1$ & $7.1$ & $10.0$ & $8.2$ & $7.2$ & $7.2$ & $9.2$ & $8.5$ & $3.0$ & $0.5$ & $0.5$ & $0.0$ \\
 &  & 640 & $15.4$ & $14.7$ & $15.3$ & $1.07$ & $0.91$ & $0.97$ & $10.5$ & $11.0$ & $14.7$ & $14.7$ & $12.8$ & $12.8$ & $14.0$ & $14.0$ & $2.0$ & $0.0$ & $0.0$ & $0.0$ \\
 & TREC & 80 & $13.5$ & $12.5$ & $13.2$ & $1.11$ & $0.95$ & $0.99$ & $1.8$ & $3.5$ & $7.8$ & $3.0$ & $4.4$ & $3.9$ & $6.0$ & $2.7$ & $1.5$ & $0.0$ & $0.0$ & $0.0$ \\
 &  & 160 & $17.1$ & $16.3$ & $16.9$ & $1.05$ & $0.93$ & $0.96$ & $8.6$ & $13.5$ & $16.3$ & $12.6$ & $14.1$ & $14.0$ & $15.4$ & $14.2$ & $1.0$ & $1.0$ & $0.5$ & $0.0$ \\
 &  & 320 & $19.8$ & $19.3$ & $19.6$ & $1.09$ & $0.99$ & $1.03$ & $16.7$ & $17.2$ & $19.3$ & $19.3$ & $18.1$ & $18.1$ & $18.8$ & $18.8$ & $2.5$ & $0.0$ & $0.0$ & $0.0$ \\
 &  & 640 & $22.0$ & $21.6$ & $21.9$ & $1.09$ & $1.00$ & $1.03$ & $19.7$ & $19.4$ & $21.6$ & $21.6$ & $20.7$ & $20.7$ & $21.3$ & $21.3$ & $3.5$ & $1.5$ & $1.5$ & $0.5$ \\
 & AG News & 80 & $3.6$ & $3.2$ & $3.4$ & $1.07$ & $0.91$ & $0.94$ & $0.1$ & $0.1$ & $0.4$ & $0.1$ & $0.2$ & $0.1$ & $0.3$ & $0.0$ & $1.0$ & $0.0$ & $0.5$ & $0.0$ \\
 &  & 160 & $3.8$ & $3.7$ & $3.8$ & $1.04$ & $0.86$ & $0.90$ & $0.3$ & $0.5$ & $1.1$ & $0.3$ & $0.5$ & $0.4$ & $0.8$ & $0.1$ & $1.0$ & $0.0$ & $0.0$ & $0.0$ \\
 &  & 320 & $4.6$ & $4.7$ & $4.8$ & $1.01$ & $0.86$ & $0.92$ & $1.3$ & $2.2$ & $3.3$ & $1.1$ & $2.1$ & $2.0$ & $2.6$ & $1.2$ & $1.5$ & $0.0$ & $0.5$ & $0.0$ \\
 &  & 640 & $5.4$ & $5.5$ & $5.7$ & $1.11$ & $0.96$ & $1.00$ & $3.4$ & $4.9$ & $5.4$ & $4.0$ & $5.0$ & $5.0$ & $5.3$ & $4.8$ & $3.5$ & $2.0$ & $0.5$ & $0.0$ \\
 & Tweets & 80 & $4.0$ & $3.4$ & $3.7$ & $1.17$ & $0.92$ & $0.99$ & $0.0$ & $0.1$ & $0.4$ & $0.0$ & $0.2$ & $0.0$ & $0.2$ & $0.0$ & $1.5$ & $0.0$ & $0.0$ & $0.0$ \\
 &  & 160 & $4.9$ & $4.8$ & $5.0$ & $1.14$ & $0.97$ & $0.98$ & $0.5$ & $0.7$ & $1.7$ & $0.6$ & $1.2$ & $0.9$ & $1.5$ & $0.3$ & $2.5$ & $1.5$ & $0.5$ & $0.0$ \\
 &  & 320 & $5.9$ & $5.8$ & $6.0$ & $0.99$ & $0.88$ & $0.90$ & $1.8$ & $3.4$ & $4.7$ & $2.1$ & $3.1$ & $3.1$ & $3.8$ & $1.9$ & $2.5$ & $0.5$ & $0.0$ & $0.0$ \\
 &  & 640 & $6.8$ & $6.7$ & $6.9$ & $1.00$ & $0.83$ & $0.86$ & $4.8$ & $6.2$ & $6.7$ & $5.5$ & $6.2$ & $6.3$ & $6.5$ & $6.2$ & $1.0$ & $0.0$ & $0.0$ & $0.0$ \\
\midrule
LoRA & TREC & 160 & $21.7$ & $21.2$ & $21.4$ & $1.01$ & $0.93$ & --- & $17.5$ & $19.7$ & $21.2$ & $17.2$ & $19.5$ & $20.3$ & --- & --- & $1.0$ & $1.0$ & $0.0$ & --- \\
 &  & 320 & $23.2$ & $22.5$ & $23.1$ & $0.99$ & $0.92$ & --- & $22.1$ & $21.7$ & $22.5$ & $21.8$ & $22.3$ & $22.3$ & --- & --- & $5.0$ & $1.0$ & $1.0$ & --- \\
 & AG News & 160 & $4.8$ & $4.4$ & $4.6$ & $0.97$ & $0.86$ & --- & $0.3$ & $0.4$ & $1.3$ & $0.4$ & $0.4$ & $0.4$ & --- & --- & $0.0$ & $0.0$ & $0.0$ & --- \\
 &  & 320 & $5.3$ & $5.1$ & $5.1$ & $0.96$ & $0.85$ & --- & $1.6$ & $2.0$ & $4.1$ & $1.2$ & $1.9$ & $2.3$ & --- & --- & $1.0$ & $1.0$ & $0.0$ & --- \\
\midrule
Prompts & TREC & 80 & --- & $1.6$ & $1.8$ & $1.32$ & $0.95$ & $1.07$ & $0.0$ & $0.0$ & $0.2$ & $0.1$ & $0.0$ & $0.0$ & $0.1$ & $0.0$ & $5.5$ & $1.0$ & $0.6$ & $0.3$ \\
 &  & 160 & --- & $2.5$ & $2.6$ & $1.26$ & $0.94$ & $1.06$ & $0.1$ & $0.1$ & $0.5$ & $0.1$ & $0.1$ & $0.1$ & $0.3$ & $0.1$ & $4.4$ & $0.9$ & $1.1$ & $0.5$ \\
 &  & 320 & --- & $3.1$ & $3.2$ & $1.25$ & $1.00$ & $1.08$ & $0.3$ & $0.3$ & $0.9$ & $0.2$ & $0.4$ & $0.3$ & $0.6$ & $0.2$ & $3.6$ & $1.1$ & $0.8$ & $0.4$ \\
 &  & 640 & --- & $3.6$ & $3.6$ & $1.20$ & $1.00$ & $1.05$ & $0.7$ & $0.9$ & $1.7$ & $0.6$ & $1.0$ & $0.8$ & $1.3$ & $0.5$ & $4.1$ & $0.8$ & $1.1$ & $0.1$ \\
 & AG News & 80 & --- & $3.1$ & $3.2$ & $1.14$ & $0.95$ & $1.02$ & $0.0$ & $0.0$ & $0.2$ & $0.0$ & $0.1$ & $0.1$ & $0.2$ & $0.0$ & $1.1$ & $0.1$ & $0.1$ & $0.0$ \\
 &  & 160 & --- & $3.3$ & $3.4$ & $1.21$ & $1.01$ & $1.08$ & $0.3$ & $0.4$ & $0.9$ & $0.3$ & $0.5$ & $0.4$ & $0.7$ & $0.1$ & $2.4$ & $0.5$ & $0.5$ & $0.1$ \\
 &  & 320 & --- & $3.6$ & $3.7$ & $1.17$ & $0.98$ & $1.04$ & $0.8$ & $1.2$ & $1.9$ & $0.7$ & $1.4$ & $1.1$ & $1.5$ & $0.5$ & $3.3$ & $0.6$ & $0.5$ & $0.2$ \\
 &  & 640 & --- & $3.9$ & $3.9$ & $1.13$ & $0.96$ & $1.02$ & $2.0$ & $2.8$ & $3.2$ & $1.6$ & $3.0$ & $2.8$ & $3.1$ & $1.9$ & $2.8$ & $0.6$ & $0.4$ & $0.0$ \\
 & Tweets & 80 & --- & $13.0$ & $13.1$ & $1.03$ & $0.96$ & $0.98$ & $4.3$ & $6.9$ & $9.9$ & $4.7$ & $9.0$ & $7.9$ & $9.4$ & $5.2$ & $1.1$ & $0.3$ & $0.4$ & $0.0$ \\
 &  & 160 & --- & $13.4$ & $13.5$ & $1.11$ & $1.05$ & $1.07$ & $9.6$ & $12.1$ & $12.9$ & $9.7$ & $12.7$ & $12.5$ & $13.0$ & $11.5$ & $2.8$ & $0.5$ & $0.5$ & $0.1$ \\
 &  & 320 & --- & $13.7$ & $13.7$ & $1.03$ & $1.00$ & $1.01$ & $13.1$ & $13.5$ & $13.7$ & $13.3$ & $13.5$ & $13.5$ & $13.6$ & $13.6$ & $1.9$ & $0.2$ & $0.6$ & $0.2$ \\
 &  & 640 & --- & $13.9$ & $13.9$ & $1.00$ & $0.96$ & $0.97$ & $13.7$ & $13.7$ & $13.9$ & $13.9$ & $13.8$ & $13.8$ & $13.9$ & $13.9$ & $1.8$ & $0.6$ & $0.8$ & $0.1$ \\
\midrule
Patches & Banking77 & 80 & $1.4$ & $0.6$ & $0.8$ & $1.36$ & $0.83$ & $1.03$ & $0.0$ & $0.0$ & $0.0$ & $0.0$ & $0.0$ & $0.0$ & $0.0$ & $0.0$ & $0.1$ & $0.0$ & $0.0$ & $0.0$ \\
 &  & 160 & $3.1$ & $2.2$ & $2.6$ & $1.30$ & $0.96$ & $1.09$ & $0.0$ & $0.1$ & $0.5$ & $0.1$ & $0.1$ & $0.1$ & $0.3$ & $0.0$ & $2.6$ & $0.2$ & $0.3$ & $0.1$ \\
 &  & 320 & $5.9$ & $5.3$ & $5.8$ & $1.17$ & $0.97$ & $1.05$ & $0.8$ & $2.4$ & $4.8$ & $3.0$ & $2.5$ & $2.4$ & $3.9$ & $2.7$ & $2.6$ & $0.4$ & $0.4$ & $0.2$ \\
 &  & 640 & $9.3$ & $8.8$ & $9.3$ & $1.09$ & $0.94$ & $1.00$ & $5.6$ & $6.5$ & $8.8$ & $8.8$ & $7.2$ & $7.2$ & $8.2$ & $8.2$ & $2.7$ & $0.6$ & $0.2$ & $0.0$ \\
 & TREC & 80 & $-0.2$ & $0.0$ & $0.0$ & $1.34$ & $0.81$ & $0.96$ & $0.0$ & $0.0$ & $0.0$ & $0.0$ & $0.0$ & $0.0$ & $0.0$ & $0.0$ & $0.5$ & $0.1$ & $0.0$ & $0.0$ \\
 &  & 160 & $-0.1$ & $0.3$ & $0.4$ & $1.24$ & $0.78$ & $0.88$ & $0.0$ & $0.0$ & $0.0$ & $0.0$ & $0.0$ & $0.0$ & $0.0$ & $0.0$ & $1.0$ & $0.3$ & $0.1$ & $0.1$ \\
 &  & 320 & $0.4$ & $1.0$ & $1.1$ & $1.20$ & $0.82$ & $0.93$ & $0.0$ & $0.0$ & $0.1$ & $0.0$ & $0.0$ & $0.0$ & $0.0$ & $0.0$ & $2.6$ & $0.8$ & $0.0$ & $0.0$ \\
 &  & 640 & $1.5$ & $1.8$ & $1.8$ & $1.14$ & $0.83$ & $0.90$ & $0.2$ & $0.4$ & $0.5$ & $0.2$ & $0.1$ & $0.1$ & $0.2$ & $0.0$ & $2.9$ & $0.6$ & $0.2$ & $0.0$ \\
 & AG News & 80 & $-0.3$ & $0.0$ & $0.0$ & $1.29$ & $0.77$ & $0.92$ & $0.0$ & $0.0$ & $0.0$ & $0.0$ & $0.0$ & $0.0$ & $0.0$ & $0.0$ & $0.0$ & $0.0$ & $0.0$ & $0.0$ \\
 &  & 160 & $0.0$ & $0.0$ & $0.0$ & $1.25$ & $0.78$ & $0.94$ & $0.0$ & $0.0$ & $0.0$ & $0.0$ & $0.0$ & $0.0$ & $0.0$ & $0.0$ & $0.4$ & $0.0$ & $0.0$ & $0.0$ \\
 &  & 320 & $0.5$ & $0.3$ & $0.3$ & $1.25$ & $0.78$ & $0.91$ & $0.0$ & $0.0$ & $0.0$ & $0.0$ & $0.0$ & $0.0$ & $0.0$ & $0.0$ & $1.4$ & $0.3$ & $0.1$ & $0.0$ \\
 &  & 640 & $1.3$ & $0.9$ & $1.1$ & $1.14$ & $0.85$ & $0.92$ & $0.0$ & $0.1$ & $0.2$ & $0.0$ & $0.0$ & $0.0$ & $0.1$ & $0.0$ & $2.5$ & $0.2$ & $0.4$ & $0.1$ \\
 & Tweets & 80 & $0.3$ & $0.1$ & $0.1$ & $1.25$ & $0.79$ & $0.96$ & $0.0$ & $0.0$ & $0.0$ & $0.0$ & $0.0$ & $0.0$ & $0.0$ & $0.0$ & $0.0$ & $0.0$ & $0.0$ & $0.0$ \\
 &  & 160 & $0.8$ & $0.4$ & $0.5$ & $1.35$ & $0.91$ & $1.03$ & $0.0$ & $0.0$ & $0.0$ & $0.0$ & $0.0$ & $0.0$ & $0.0$ & $0.0$ & $0.4$ & $0.2$ & $0.0$ & $0.0$ \\
 &  & 320 & $1.3$ & $1.0$ & $1.1$ & $1.19$ & $0.91$ & $1.00$ & $0.0$ & $0.0$ & $0.2$ & $0.1$ & $0.1$ & $0.0$ & $0.1$ & $0.0$ & $0.9$ & $0.1$ & $0.2$ & $0.0$ \\
 &  & 640 & $1.9$ & $1.8$ & $1.9$ & $1.07$ & $0.92$ & $0.99$ & $0.2$ & $0.5$ & $1.0$ & $0.3$ & $0.6$ & $0.4$ & $0.8$ & $0.3$ & $1.6$ & $0.3$ & $0.3$ & $0.1$ \\
\midrule
Routes & Llama-3.3-70B & 80 & $-0.9$ & $-0.2$ & $-0.2$ & $1.30$ & $0.79$ & $0.98$ & $0.0$ & $0.0$ & $0.0$ & $0.0$ & $0.0$ & $0.0$ & $0.0$ & $0.0$ & $0.1$ & $0.0$ & $0.0$ & $0.0$ \\
 &  & 160 & $-1.3$ & $-0.2$ & $-0.2$ & $1.42$ & $0.71$ & $0.89$ & $0.0$ & $0.0$ & $0.0$ & $0.0$ & $0.0$ & $0.0$ & $0.0$ & $0.0$ & $1.0$ & $0.1$ & $0.0$ & $0.0$ \\
 &  & 320 & $-1.4$ & $-0.2$ & $-0.2$ & $1.44$ & $0.75$ & $0.92$ & $0.0$ & $0.0$ & $0.0$ & $0.0$ & $0.0$ & $0.0$ & $0.0$ & $0.0$ & $1.5$ & $0.6$ & $0.4$ & $0.4$ \\
 &  & 640 & $-1.1$ & $-0.2$ & $-0.2$ & $1.50$ & $0.80$ & $1.00$ & $0.0$ & $0.0$ & $0.0$ & $0.0$ & $0.0$ & $0.0$ & $0.0$ & $0.0$ & $4.2$ & $2.0$ & $0.5$ & $0.2$ \\
 &  & 1280 & $-0.6$ & $-0.1$ & $-0.1$ & $1.45$ & --- & $0.97$ & $0.0$ & $0.0$ & $0.0$ & $0.0$ & $0.0$ & $0.0$ & $0.0$ & $0.0$ & $5.4$ & $2.4$ & $0.4$ & $0.4$ \\
 & GPT-4o-mini & 80 & $0.0$ & $0.0$ & $0.0$ & $1.46$ & $0.91$ & $1.08$ & $0.0$ & $0.0$ & $0.0$ & $0.0$ & $0.0$ & $0.0$ & $0.0$ & $0.0$ & $0.3$ & $0.2$ & $0.0$ & $0.0$ \\
 &  & 160 & $0.1$ & $0.1$ & $0.1$ & $1.39$ & $0.88$ & $1.03$ & $0.0$ & $0.0$ & $0.0$ & $0.0$ & $0.0$ & $0.0$ & $0.0$ & $0.0$ & $1.6$ & $0.1$ & $0.0$ & $0.0$ \\
 &  & 320 & $0.4$ & $0.2$ & $0.3$ & $1.37$ & $0.86$ & $1.00$ & $0.0$ & $0.0$ & $0.0$ & $0.0$ & $0.0$ & $0.0$ & $0.0$ & $0.0$ & $3.4$ & $0.7$ & $0.3$ & $0.3$ \\
 &  & 640 & $0.9$ & $0.6$ & $0.7$ & $1.35$ & $0.90$ & $1.01$ & $0.0$ & $0.0$ & $0.1$ & $0.0$ & $0.0$ & $0.0$ & $0.1$ & $0.0$ & $4.4$ & $1.1$ & $0.2$ & $0.1$ \\
 &  & 1280 & $1.5$ & $1.2$ & $1.3$ & $1.20$ & $0.88$ & $0.98$ & $0.1$ & $0.1$ & $0.4$ & $0.1$ & $0.1$ & $0.1$ & $0.2$ & $0.1$ & $4.0$ & $0.9$ & $0.6$ & $0.3$ \\
 & GPT-4o & 80 & $-0.5$ & $-0.1$ & $-0.1$ & $1.33$ & $0.81$ & $0.98$ & $0.0$ & $0.0$ & $0.0$ & $0.0$ & $0.0$ & $0.0$ & $0.0$ & $0.0$ & $0.1$ & $0.0$ & $0.0$ & $0.0$ \\
 &  & 160 & $-0.7$ & $-0.2$ & $-0.2$ & $1.39$ & $0.82$ & $0.99$ & $0.0$ & $0.0$ & $0.0$ & $0.0$ & $0.0$ & $0.0$ & $0.0$ & $0.0$ & $0.7$ & $0.2$ & $0.0$ & $0.0$ \\
 &  & 320 & $-0.7$ & $-0.2$ & $-0.2$ & $1.46$ & $0.82$ & $1.02$ & $0.0$ & $0.0$ & $0.0$ & $0.0$ & $0.0$ & $0.0$ & $0.0$ & $0.0$ & $2.8$ & $0.8$ & $0.2$ & $0.1$ \\
 &  & 640 & $-0.4$ & $-0.1$ & $0.0$ & $1.41$ & $0.83$ & $0.98$ & $0.0$ & $0.0$ & $0.0$ & $0.0$ & $0.0$ & $0.0$ & $0.0$ & $0.0$ & $3.2$ & $1.2$ & $0.5$ & $0.3$ \\
 &  & 1280 & $0.1$ & $0.3$ & $0.3$ & $1.24$ & $0.78$ & $0.93$ & $0.0$ & $0.0$ & $0.0$ & $0.0$ & $0.0$ & $0.0$ & $0.0$ & $0.0$ & $3.8$ & $0.7$ & $0.2$ & $0.2$ \\
}
\contab{Complete results for relabeling with noisy and clean training labels, and for prompts and language models if the deployed one is the best of the pool (1,000 samples).}{full-rest}{1-NN, noisy & Optdigits & 80 & $0.4$ & $0.0$ & $0.1$ & $1.74$ & --- & --- & $0.0$ & $0.0$ & $0.0$ & $0.0$ & $0.0$ & $0.0$ & $0.0$ & $0.0$ & $0.0$ & $0.0$ & $0.0$ & $0.0$ \\
 &  & 160 & $0.8$ & $0.3$ & $0.4$ & $1.64$ & $1.07$ & $1.28$ & $0.0$ & $0.0$ & $0.0$ & $0.0$ & $0.0$ & $0.0$ & $0.0$ & $0.0$ & $0.2$ & $0.0$ & $0.0$ & $0.0$ \\
 &  & 320 & $1.5$ & $1.2$ & $1.3$ & $1.35$ & $0.97$ & $1.12$ & $0.0$ & $0.0$ & $0.2$ & $0.0$ & $0.0$ & $0.0$ & $0.1$ & $0.0$ & $0.7$ & $0.0$ & $0.0$ & $0.0$ \\
 &  & 640 & $2.7$ & $2.5$ & $2.7$ & $1.24$ & $1.04$ & $1.12$ & $0.5$ & $1.2$ & $2.3$ & $1.1$ & $1.3$ & $1.1$ & $1.9$ & $1.0$ & $2.0$ & $0.6$ & $0.3$ & $0.2$ \\
 & Landsat & 80 & $0.2$ & $0.0$ & $0.0$ & $1.68$ & --- & --- & $0.0$ & $0.0$ & $0.0$ & $0.0$ & $0.0$ & $0.0$ & $0.0$ & $0.0$ & $0.0$ & $0.0$ & $0.0$ & $0.0$ \\
 &  & 160 & $0.4$ & $0.1$ & $0.1$ & $1.58$ & --- & $1.18$ & $0.0$ & $0.0$ & $0.0$ & $0.0$ & $0.0$ & $0.0$ & $0.0$ & $0.0$ & $0.0$ & $0.0$ & $0.0$ & $0.0$ \\
 &  & 320 & $0.7$ & $0.4$ & $0.5$ & $1.40$ & $0.94$ & $1.11$ & $0.0$ & $0.0$ & $0.0$ & $0.0$ & $0.0$ & $0.0$ & $0.0$ & $0.0$ & $1.2$ & $0.3$ & $0.0$ & $0.0$ \\
 &  & 640 & $1.3$ & $1.0$ & $1.2$ & $1.25$ & $0.99$ & $1.09$ & $0.0$ & $0.1$ & $0.3$ & $0.1$ & $0.1$ & $0.0$ & $0.2$ & $0.0$ & $3.6$ & $0.6$ & $0.7$ & $0.3$ \\
 & Letter & 80 & $0.1$ & $0.0$ & $0.0$ & --- & --- & --- & $0.0$ & $0.0$ & $0.0$ & $0.0$ & $0.0$ & $0.0$ & $0.0$ & $0.0$ & $0.0$ & $0.0$ & $0.0$ & $0.0$ \\
 &  & 160 & $0.2$ & $0.0$ & $0.0$ & --- & --- & --- & $0.0$ & $0.0$ & $0.0$ & $0.0$ & $0.0$ & $0.0$ & $0.0$ & $0.0$ & $0.0$ & $0.0$ & $0.0$ & $0.0$ \\
 &  & 320 & $0.3$ & $0.1$ & $0.1$ & $1.64$ & --- & --- & $0.0$ & $0.0$ & $0.0$ & $0.0$ & $0.0$ & $0.0$ & $0.0$ & $0.0$ & $0.0$ & $0.0$ & $0.0$ & $0.0$ \\
 &  & 640 & $0.6$ & $0.4$ & $0.5$ & $1.42$ & --- & $1.16$ & $0.0$ & $0.0$ & $0.1$ & $0.0$ & $0.0$ & $0.0$ & $0.0$ & $0.0$ & $1.3$ & $0.2$ & $0.0$ & $0.0$ \\
\midrule
1-NN, clean & Optdigits & 80 & $0.0$ & $0.0$ & $0.0$ & --- & --- & --- & $0.0$ & $0.0$ & $0.0$ & $0.0$ & $0.0$ & $0.0$ & $0.0$ & $0.0$ & $0.0$ & $0.0$ & $0.0$ & $0.0$ \\
 &  & 160 & $0.0$ & $0.0$ & $0.0$ & --- & --- & --- & $0.0$ & $0.0$ & $0.0$ & $0.0$ & $0.0$ & $0.0$ & $0.0$ & $0.0$ & $0.0$ & $0.0$ & $0.0$ & $0.0$ \\
 &  & 320 & $-0.1$ & $0.0$ & $0.0$ & --- & --- & --- & $0.0$ & $0.0$ & $0.0$ & $0.0$ & $0.0$ & $0.0$ & $0.0$ & $0.0$ & $0.0$ & $0.0$ & $0.0$ & $0.0$ \\
 &  & 640 & $-0.2$ & $0.0$ & $0.0$ & --- & --- & --- & $0.0$ & $0.0$ & $0.0$ & $0.0$ & $0.0$ & $0.0$ & $0.0$ & $0.0$ & $0.1$ & $0.1$ & $0.0$ & $0.0$ \\
 & Landsat & 80 & $0.0$ & $0.0$ & $0.0$ & --- & --- & --- & $0.0$ & $0.0$ & $0.0$ & $0.0$ & $0.0$ & $0.0$ & $0.0$ & $0.0$ & $0.0$ & $0.0$ & $0.0$ & $0.0$ \\
 &  & 160 & $-0.1$ & $0.0$ & $0.0$ & --- & --- & --- & $0.0$ & $0.0$ & $0.0$ & $0.0$ & $0.0$ & $0.0$ & $0.0$ & $0.0$ & $0.0$ & $0.0$ & $0.0$ & $0.0$ \\
 &  & 320 & $-0.2$ & $0.0$ & $-0.1$ & $1.46$ & --- & --- & $0.0$ & $0.0$ & $0.0$ & $0.0$ & $0.0$ & $0.0$ & $0.0$ & $0.0$ & $0.7$ & $0.2$ & $0.1$ & $0.1$ \\
 &  & 640 & $-0.3$ & $-0.1$ & $-0.1$ & $1.42$ & --- & --- & $0.0$ & $0.0$ & $0.0$ & $0.0$ & $0.0$ & $0.0$ & $0.0$ & $0.0$ & $2.3$ & $1.2$ & $0.2$ & $0.3$ \\
 & Letter & 80 & $0.0$ & $0.0$ & $0.0$ & --- & --- & --- & $0.0$ & $0.0$ & $0.0$ & $0.0$ & $0.0$ & $0.0$ & $0.0$ & $0.0$ & $0.0$ & $0.0$ & $0.0$ & $0.0$ \\
 &  & 160 & $0.0$ & $0.0$ & $0.0$ & --- & --- & --- & $0.0$ & $0.0$ & $0.0$ & $0.0$ & $0.0$ & $0.0$ & $0.0$ & $0.0$ & $0.0$ & $0.0$ & $0.0$ & $0.0$ \\
 &  & 320 & $-0.1$ & $0.0$ & $0.0$ & --- & --- & --- & $0.0$ & $0.0$ & $0.0$ & $0.0$ & $0.0$ & $0.0$ & $0.0$ & $0.0$ & $0.0$ & $0.0$ & $0.0$ & $0.0$ \\
 &  & 640 & $-0.1$ & $0.0$ & $0.0$ & --- & --- & --- & $0.0$ & $0.0$ & $0.0$ & $0.0$ & $0.0$ & $0.0$ & $0.0$ & $0.0$ & $0.0$ & $0.0$ & $0.0$ & $0.0$ \\
\midrule
Tree, noisy & Optdigits & 80 & $-0.3$ & $-0.1$ & $-0.1$ & $1.48$ & $0.88$ & $1.06$ & $0.0$ & $0.0$ & $0.0$ & $0.0$ & $0.0$ & $0.0$ & $0.0$ & $0.0$ & $0.3$ & $0.0$ & $0.0$ & $0.0$ \\
 &  & 160 & $0.3$ & $0.1$ & $0.1$ & $1.42$ & $0.86$ & $1.02$ & $0.0$ & $0.0$ & $0.0$ & $0.0$ & $0.0$ & $0.0$ & $0.0$ & $0.0$ & $1.8$ & $0.6$ & $0.2$ & $0.1$ \\
 &  & 320 & $1.7$ & $1.0$ & $1.2$ & $1.36$ & $0.88$ & $1.04$ & $0.0$ & $0.0$ & $0.2$ & $0.0$ & $0.0$ & $0.0$ & $0.1$ & $0.0$ & $3.7$ & $0.8$ & $0.3$ & $0.2$ \\
 &  & 640 & $4.0$ & $3.5$ & $3.9$ & $1.19$ & $0.93$ & $1.03$ & $0.3$ & $1.2$ & $2.7$ & $1.1$ & $0.7$ & $0.7$ & $1.8$ & $0.8$ & $2.9$ & $0.3$ & $0.6$ & $0.2$ \\
 & Landsat & 80 & $-0.6$ & $-0.1$ & $-0.2$ & $1.27$ & $0.71$ & $0.94$ & $0.0$ & $0.0$ & $0.0$ & $0.0$ & $0.0$ & $0.0$ & $0.0$ & $0.0$ & $0.1$ & $0.0$ & $0.0$ & $0.0$ \\
 &  & 160 & $-0.3$ & $-0.1$ & $-0.1$ & $1.40$ & $0.77$ & $0.94$ & $0.0$ & $0.0$ & $0.0$ & $0.0$ & $0.0$ & $0.0$ & $0.0$ & $0.0$ & $0.7$ & $0.1$ & $0.0$ & $0.0$ \\
 &  & 320 & $0.4$ & $0.1$ & $0.2$ & $1.45$ & $0.81$ & $0.99$ & $0.0$ & $0.0$ & $0.0$ & $0.0$ & $0.0$ & $0.0$ & $0.0$ & $0.0$ & $3.5$ & $1.1$ & $0.1$ & $0.1$ \\
 &  & 640 & $1.9$ & $1.3$ & $1.7$ & $1.30$ & $0.89$ & $1.03$ & $0.0$ & $0.1$ & $0.4$ & $0.1$ & $0.0$ & $0.0$ & $0.1$ & $0.0$ & $5.9$ & $1.0$ & $0.3$ & $0.2$ \\
 & Letter & 80 & $-0.1$ & $0.0$ & $0.0$ & --- & --- & --- & $0.0$ & $0.0$ & $0.0$ & $0.0$ & $0.0$ & $0.0$ & $0.0$ & $0.0$ & $0.0$ & $0.0$ & $0.0$ & $0.0$ \\
 &  & 160 & $-0.1$ & $0.0$ & $0.0$ & $1.34$ & --- & $1.14$ & $0.0$ & $0.0$ & $0.0$ & $0.0$ & $0.0$ & $0.0$ & $0.0$ & $0.0$ & $0.0$ & $0.0$ & $0.0$ & $0.0$ \\
 &  & 320 & $-0.1$ & $-0.1$ & $-0.1$ & $1.39$ & --- & $1.00$ & $0.0$ & $0.0$ & $0.0$ & $0.0$ & $0.0$ & $0.0$ & $0.0$ & $0.0$ & $0.6$ & $0.0$ & $0.0$ & $0.0$ \\
 &  & 640 & $0.1$ & $0.0$ & $0.0$ & $1.38$ & --- & $0.97$ & $0.0$ & $0.0$ & $0.0$ & $0.0$ & $0.0$ & $0.0$ & $0.0$ & $0.0$ & $2.8$ & $0.6$ & $0.1$ & $0.1$ \\
\midrule
Tree, clean & Optdigits & 80 & $-0.6$ & $-0.1$ & $-0.1$ & $1.39$ & $0.76$ & $0.99$ & $0.0$ & $0.0$ & $0.0$ & $0.0$ & $0.0$ & $0.0$ & $0.0$ & $0.0$ & $0.1$ & $0.0$ & $0.0$ & $0.0$ \\
 &  & 160 & $-0.4$ & $-0.1$ & $-0.1$ & $1.40$ & $0.83$ & $1.03$ & $0.0$ & $0.0$ & $0.0$ & $0.0$ & $0.0$ & $0.0$ & $0.0$ & $0.0$ & $0.8$ & $0.3$ & $0.1$ & $0.2$ \\
 &  & 320 & $-0.2$ & $0.0$ & $0.0$ & $1.41$ & $0.85$ & $1.01$ & $0.0$ & $0.0$ & $0.0$ & $0.0$ & $0.0$ & $0.0$ & $0.0$ & $0.0$ & $2.4$ & $0.6$ & $0.4$ & $0.1$ \\
 &  & 640 & $0.1$ & $0.2$ & $0.2$ & $1.25$ & $0.84$ & $0.96$ & $0.0$ & $0.0$ & $0.0$ & $0.0$ & $0.0$ & $0.0$ & $0.0$ & $0.0$ & $2.9$ & $1.0$ & $0.4$ & $0.1$ \\
 & Landsat & 80 & $-1.0$ & $-0.1$ & $-0.2$ & $1.55$ & $0.82$ & $1.10$ & $0.0$ & $0.0$ & $0.0$ & $0.0$ & $0.0$ & $0.0$ & $0.0$ & $0.0$ & $0.4$ & $0.1$ & $0.0$ & $0.0$ \\
 &  & 160 & $-1.1$ & $-0.2$ & $-0.2$ & $1.42$ & $0.79$ & $1.02$ & $0.0$ & $0.0$ & $0.0$ & $0.0$ & $0.0$ & $0.0$ & $0.0$ & $0.0$ & $0.8$ & $0.3$ & $0.0$ & $0.0$ \\
 &  & 320 & $-0.9$ & $-0.1$ & $-0.1$ & $1.37$ & --- & $0.83$ & $0.0$ & $0.0$ & $0.0$ & $0.0$ & $0.0$ & $0.0$ & $0.0$ & $0.0$ & $1.3$ & $0.7$ & $0.0$ & $0.0$ \\
 &  & 640 & $-0.5$ & $-0.1$ & $-0.1$ & $1.36$ & --- & $0.89$ & $0.0$ & $0.0$ & $0.0$ & $0.0$ & $0.0$ & $0.0$ & $0.0$ & $0.0$ & $2.6$ & $1.1$ & $0.1$ & $0.1$ \\
 & Letter & 80 & $-0.4$ & $0.0$ & $0.0$ & --- & --- & --- & $0.0$ & $0.0$ & $0.0$ & $0.0$ & $0.0$ & $0.0$ & $0.0$ & $0.0$ & $0.0$ & $0.0$ & $0.0$ & $0.0$ \\
 &  & 160 & $-0.7$ & $0.0$ & $0.0$ & --- & --- & --- & $0.0$ & $0.0$ & $0.0$ & $0.0$ & $0.0$ & $0.0$ & $0.0$ & $0.0$ & $0.0$ & $0.0$ & $0.0$ & $0.0$ \\
 &  & 320 & $-0.9$ & $0.0$ & $0.0$ & --- & --- & --- & $0.0$ & $0.0$ & $0.0$ & $0.0$ & $0.0$ & $0.0$ & $0.0$ & $0.0$ & $0.2$ & $0.1$ & $0.1$ & $0.1$ \\
 &  & 640 & $-1.2$ & $0.0$ & $0.0$ & --- & --- & --- & $0.0$ & $0.0$ & $0.0$ & $0.0$ & $0.0$ & $0.0$ & $0.0$ & $0.0$ & $0.0$ & $0.0$ & $0.0$ & $0.0$ \\
\midrule
Best & TREC & 80 & --- & $-2.5$ & $-2.4$ & $1.43$ & $0.98$ & $1.13$ & $0.0$ & $0.0$ & $0.0$ & $0.0$ & $0.0$ & $0.0$ & $0.0$ & $0.0$ & $6.4$ & $1.2$ & $0.6$ & $0.2$ \\
 &  & 160 & --- & $-1.8$ & $-1.7$ & $1.37$ & $0.98$ & $1.12$ & $0.0$ & $0.0$ & $0.0$ & $0.0$ & $0.0$ & $0.0$ & $0.0$ & $0.0$ & $5.0$ & $1.6$ & $1.4$ & $0.4$ \\
 &  & 320 & --- & $-1.2$ & $-1.1$ & $1.44$ & $1.01$ & $1.15$ & $0.0$ & $0.0$ & $0.0$ & $0.0$ & $0.0$ & $0.0$ & $0.0$ & $0.0$ & $5.4$ & $1.2$ & $1.3$ & $0.6$ \\
 &  & 640 & --- & $-0.8$ & $-0.8$ & $1.38$ & $0.94$ & $1.08$ & $0.0$ & $0.0$ & $0.0$ & $0.0$ & $0.0$ & $0.0$ & $0.0$ & $0.0$ & $4.6$ & $0.8$ & $1.0$ & $0.4$ \\
 & AG News & 80 & --- & $-1.1$ & $-1.0$ & $1.30$ & $0.92$ & $1.07$ & $0.0$ & $0.0$ & $0.0$ & $0.0$ & $0.0$ & $0.0$ & $0.0$ & $0.0$ & $1.2$ & $0.2$ & $0.2$ & $0.1$ \\
 &  & 160 & --- & $-0.9$ & $-0.8$ & $1.37$ & $0.96$ & $1.10$ & $0.0$ & $0.0$ & $0.0$ & $0.0$ & $0.0$ & $0.0$ & $0.0$ & $0.0$ & $3.2$ & $0.7$ & $0.5$ & $0.3$ \\
 &  & 320 & --- & $-0.6$ & $-0.6$ & $1.46$ & $0.97$ & $1.12$ & $0.0$ & $0.0$ & $0.0$ & $0.0$ & $0.0$ & $0.0$ & $0.0$ & $0.0$ & $5.7$ & $1.8$ & $1.6$ & $0.5$ \\
 &  & 640 & --- & $-0.4$ & $-0.4$ & $1.36$ & $0.91$ & $1.06$ & $0.0$ & $0.0$ & $0.0$ & $0.0$ & $0.0$ & $0.0$ & $0.0$ & $0.0$ & $5.6$ & $1.2$ & $0.7$ & $0.4$ \\
 & Tweets & 80 & --- & $-1.0$ & $-1.0$ & $1.43$ & $0.93$ & $1.11$ & $0.0$ & $0.0$ & $0.0$ & $0.0$ & $0.0$ & $0.0$ & $0.0$ & $0.0$ & $1.0$ & $0.0$ & $0.0$ & $0.0$ \\
 &  & 160 & --- & $-0.7$ & $-0.7$ & $1.38$ & $0.88$ & $1.06$ & $0.0$ & $0.0$ & $0.0$ & $0.0$ & $0.0$ & $0.0$ & $0.0$ & $0.0$ & $2.5$ & $0.7$ & $0.3$ & $0.2$ \\
 &  & 320 & --- & $-0.5$ & $-0.5$ & $1.44$ & $0.92$ & $1.09$ & $0.0$ & $0.0$ & $0.0$ & $0.0$ & $0.0$ & $0.0$ & $0.0$ & $0.0$ & $3.7$ & $0.9$ & $0.4$ & $0.2$ \\
 &  & 640 & --- & $-0.3$ & $-0.3$ & $1.48$ & $0.95$ & $1.12$ & $0.0$ & $0.0$ & $0.0$ & $0.0$ & $0.0$ & $0.0$ & $0.0$ & $0.0$ & $4.4$ & $1.3$ & $0.8$ & $0.6$ \\
 & Models & 80 & --- & $-1.2$ & $-1.1$ & $1.47$ & $1.03$ & $1.18$ & $0.0$ & $0.0$ & $0.0$ & $0.0$ & $0.0$ & $0.0$ & $0.0$ & $0.0$ & $2.8$ & $0.7$ & $1.0$ & $0.3$ \\
 &  & 160 & --- & $-1.0$ & $-0.9$ & $1.44$ & $1.03$ & $1.18$ & $0.0$ & $0.0$ & $0.0$ & $0.0$ & $0.0$ & $0.0$ & $0.0$ & $0.0$ & $4.5$ & $0.7$ & $1.1$ & $0.4$ \\
 &  & 320 & --- & $-0.6$ & $-0.6$ & $1.43$ & $0.99$ & $1.13$ & $0.0$ & $0.0$ & $0.0$ & $0.0$ & $0.0$ & $0.0$ & $0.0$ & $0.0$ & $3.6$ & $1.0$ & $1.3$ & $0.6$ \\
 &  & 640 & --- & $-0.4$ & $-0.3$ & $1.50$ & $0.92$ & $1.12$ & $0.0$ & $0.0$ & $0.0$ & $0.0$ & $0.0$ & $0.0$ & $0.0$ & $0.0$ & $3.1$ & $0.5$ & $0.7$ & $0.3$ \\
}

\end{document}